\documentclass[11pt,a4paper]{article}
\usepackage[a4paper,left=27mm,right=27mm,top=27mm,bottom=28mm,headheight=15pt,headsep=7mm]{geometry}
\usepackage{amsmath,booktabs,graphicx,xcolor,caption,fancyhdr,titlesec,placeins,array,needspace}
\usepackage[authoryear,round]{natbib}
\usepackage{fontspec,unicode-math}
\definecolor{link}{HTML}{204861}
\newcounter{takeaway}
\newsavebox{\notecontent}
\definecolor{guideInk}{HTML}{244D73}
\definecolor{resultInk}{HTML}{095D58}
\definecolor{noteText}{HTML}{192F40}
\ExplSyntaxOn
\cs_new:Npn \notebp #1 { \dim_to_decimal_in_bp:n {#1} }
\ExplSyntaxOff
\newcommand{\notepanel}[2]{%
  \begingroup
  \def\w{\notebp{#1}}\def\h{\notebp{#2}}%
  \def\wr{\notebp{#1-8bp}}\def\hr{\notebp{#2-8bp}}%
  \def\wc{\notebp{#1-3.582bp}}\def\hc{\notebp{#2-3.582bp}}%
  \endgroup}
\newcommand{\takeaway}[3][result]{%
    \par\addvspace{.78\baselineskip}%
    \begingroup
    \def\notestyle{#1}\def\guidestyle{guide}%
    \ifx\notestyle\guidestyle
      \def\noteFill{0.928 0.952 0.980}\def\noteEdge{0.712 0.794 0.877}%
      \def\noteBar{0.253 0.435 0.628}%
    \else
      \def\noteFill{0.910 0.965 0.954}\def\noteEdge{0.630 0.819 0.786}%
      \def\noteBar{0.085 0.475 0.432}%
    \fi
    \setbox\notecontent=\vbox{\hsize=\dimexpr\linewidth-32pt\relax
       \parindent=0pt \parskip=0pt \raggedright
       \vskip 7.5pt
       {\color{#1Ink}\fontsize{11.4}{13.0}\selectfont\bfseries\strut #2\strut\par}%
       \vskip 1.5pt
       {\color{noteText}\fontsize{10.25}{12.0}\selectfont\strut #3\strut\par}%
       \vskip 7.5pt}%
    \noindent\hbox to \linewidth{%
      \raisebox{\ht\notecontent}[0pt][0pt]{\stepcounter{takeaway}%
        \edef\paneldepth{\ifnum\value{subsection}=0 2\else 3\fi}%
        \pdfbookmark[\paneldepth]{#2}{takeaway-\arabic{takeaway}}}%
      \notepanel{\linewidth}{\ht\notecontent}%
      \hskip 19pt\box\notecontent\hfil}%
    \par\endgroup}
\usepackage{hyperref}
\newcommand{\GDPFirst}{\texorpdfstring{GDPLive\raisebox{.55ex}{\scriptsize v1}}{GDPLive v1}}
\newcommand{\GDPSecond}{\texorpdfstring{GDPLive\raisebox{.55ex}{\scriptsize v2}}{GDPLive v2}}
\hypersetup{colorlinks=true,urlcolor=link,linkcolor=link,citecolor=link,bookmarksnumbered=true,bookmarksdepth=3,
 pdfauthor={Teo Susnjak},
 pdftitle={Eight Years of GDP Nowcasting in New Zealand — Benchmarking GDPLive and testing high-frequency indicators},
 pdfsubject={Technical report. Benchmarking GDPLive and testing high-frequency indicators},
 pdfkeywords={GDP nowcasting, forecast evaluation, GDP revisions, real-time data, high-frequency indicators, electronic payments, GDPLive, New Zealand}}
\titleformat{\section}{\Large\bfseries}{\thesection}{.7em}{}
\titleformat{\subsection}{\large\bfseries}{\thesubsection}{.7em}{}
\titlespacing*{\section}{0pt}{16pt plus 2pt minus 3pt}{6pt}
\titlespacing*{\subsection}{0pt}{11pt plus 2pt minus 2pt}{4pt}
\newcommand{\topic}[1]{\par\smallskip\noindent\textit{#1.}\enspace}
\renewcommand{\arraystretch}{1.13}
\newcommand{\tnote}[1]{\par\smallskip\begin{minipage}{\linewidth}\footnotesize\raggedright\color{secondary}\textit{Notes.}\enspace #1\end{minipage}}
\newcommand{\dataref}[2]{\hyperlink{data-#1}{#2}}

\definecolor{secondary}{HTML}{3E4952}
\newcommand{\focus}[1]{\textbf{#1}}
\newcommand{\band}[2]{\mbox{\color{secondary}$[#1,\,#2]$}}
\newcommand{\tabfigs}{\addfontfeatures{Numbers={Lining,Monospaced}}}
\newcommand{\tabsize}{\small}
\newcommand{\tighttable}{\renewcommand{\tabsize}{\footnotesize}}
\newcommand{\MatchedBand}{\band{-0.154}{+0.587}}
\newcommand{\DailyBand}{\band{-0.014}{+0.026}}
\newcommand{\PaymentBand}{\band{-0.120}{+0.385}}
\newcommand{\OmitShock}{$-0.040$}
\newcommand{\TypicalGain}{0.004}
\newcommand{\TradeFileBand}{\band{-0.507}{-0.082}}
\newcommand{\TradeNameBand}{\band{-0.190}{+0.125}}
\newcommand{\exhibit}[6]{\begin{table}[!htbp]\centering\tabsize\tabfigs
\setlength{\tabcolsep}{2.7pt}
\caption{#2}\label{tab:#1}
\begin{tabular*}{\linewidth}{@{\extracolsep{\fill}}#3@{}}
\toprule #4\\\midrule
#6\bottomrule
\end{tabular*}
\tnote{#5}\end{table}}
\newcommand{\appendsection}[1]{\FloatBarrier\setcounter{table}{0}\setcounter{figure}{0}\section{#1}}

\begin{document}
\thispagestyle{plain}
\begingroup
\setlength{\topsep}{4pt}
\begin{center}
{\fontsize{20}{24}\selectfont\bfseries Eight Years of GDP Nowcasting in New Zealand\par}
\vspace{6pt}
{\fontsize{12.5}{15}\selectfont\itshape Benchmarking GDPLive and testing high-frequency indicators\par}
\vspace{8pt}
{\fontsize{13}{15}\selectfont\bfseries Teo Susnjak\par}
\vspace{1pt}
{\small School of Mathematical and Computational Sciences, Massey University, Auckland, New Zealand\par}
\vspace{6pt}
{\small\scshape Technical report}\quad\textperiodcentered\quad 20 December 2026
\end{center}
\endgroup
\begingroup
\setlength{\topsep}{3pt}
\begin{abstract}
\noindent We assessed eight years of GDPLive forecasts against Stats NZ's first estimates of quarterly growth in New Zealand's real production GDP. In 18 of 33 quarters the archive contained a forecast dated the day before quarter end. Historical \GDPFirst{} had a mean absolute error of 0.828 percentage points on those dates, above that of a zero-growth forecast. Using estimated data arrival times, we reconstructed forecasts for the proposed \GDPSecond{}, an experimental model that has never been deployed. On 13 matched quarter ends, the redesign reduced mean absolute error from 0.698 to 0.465 points, largely through the quarterly regression. Three quarters accounted for the net gain, and the original model was closer on average over the last four. BNZ led by mean rank on the five quarters common to all seven domestic forecasts. \GDPFirst{} tied Kiwi-GDP for second and had the lowest mean absolute error, although that lead depended on a single contraction. The comparisons established neither superiority nor statistical equivalence. Over ten quarters, the Reserve Bank's projections were closer on average than \GDPSecond{} at first release, but GDP revisions reversed their ranking four releases later. A single quarter accounted for the gain from adding daily payments to public data. In a separate retrospective test, adding recent growth in the ANZ Heavy Traffic Index to \GDPSecond{} reduced mean absolute error by 35\% across 14 quarters, mostly in the first nine. GDPLive remains a credible, publicly accessible alternative to institutional forecasts, offering a useful daily second opinion as new data arrive.
\end{abstract}
\endgroup
\vspace{3pt}
\noindent{\small\raggedright\textit{Keywords}\quad GDP nowcasting, forecast evaluation, GDP revisions, real-time data, high-frequency indicators, electronic payments, GDPLive, New Zealand\par\vspace{3pt}
\par}
\section{Introduction}
Massey University launched GDPLive in 2018 as a public-good service, making it New Zealand's first publicly available tool to update national GDP nowcasts daily \citep{launch,gdpl}. To take stock after eight years of forecasts, we quantified GDPLive's errors against Stats NZ's first estimates of quarterly growth, compared them with those of other forecasters and tested a proposed redesign.

\takeaway[result]{The proposed model reduced average error by a third}{On 13 matched quarter ends, mean absolute error was 0.698 percentage points for historical \GDPFirst{} and 0.465 for experimental \GDPSecond{}. Three quarters accounted for the gain. Neither version showed a sustained advantage over institutional forecasts.}

Domestically, the Reserve Bank of New Zealand (RBNZ) combines evidence from its weekly Kiwi-GDP model with expert judgement in its Monetary Policy Statement (MPS) projections \citep{bayar,kiwigdp}, so we compared GDPLive with each separately. Internationally, other central banks publish nowcasts \citep{degiannakis2026}; the Atlanta Fed launched \href{https://www.atlantafed.org/research-and-data/2025/07/02/gdpnow-and-the-gold-factor}{GDPNow in 2014} and the New York Fed began publishing \href{https://www.newyorkfed.org/newsevents/mediaadvisory/2016/0412-2016}{weekly nowcasts in 2016}, and we interpreted published international results against each study’s own benchmark in Table~\ref{tab:scorecard}.

Alongside benchmarking, we examined what high-frequency indicators actually contributed. At quarter end, public retail card data cover only two months. What did daily payments reveal about the third? Did container flows, traffic and the New Zealand Activity Index (NZAC) add information once spending was known?

Our historical archive covers all 33 quarters from 2018Q3 to 2026Q3. In 18 quarters, starting in 2018Q4, a \GDPFirst{} forecast used inputs dated the day before quarter end, making those estimates the closest proxy to what users could have seen then. By contrast, we scored the retrospective averages for all 33 quarters separately because they included later information.

We scored forecasts against Stats NZ's first estimate of quarterly growth in seasonally adjusted real production GDP. On those 18 dates, \GDPFirst{} had a mean absolute error (MAE) of 0.828 percentage points, whereas predicting zero growth would have averaged 0.672 points. Could a simpler model have avoided some of the largest errors?

In the proposed \GDPSecond{}, we related quarterly growth to the latest published GDP growth rate and four weeks of daily spending, while container flows helped determine how strongly the model responded to a new spending figure. With 2019Q1--2023Q1 as the first quarter-end training sample, we reconstructed 14 quarter-end forecasts from 2023Q2 to 2026Q3, all except 2025Q4 having a matching \GDPFirst{} observation. On those 13 quarters the reduction in MAE was 0.233 percentage points, with a 95\% interval from $-0.154$ to $+0.587$ (Table~\ref{tab:rankpairs}), although \GDPFirst{} was closer over the last four matches. Across all 14, smoothing spending and amplifying persistent forecasts saved just 0.008 points over a simpler correction for recent errors (Table~\ref{tab:steps}).

How much did a quarter-end update add to an earlier institutional forecast? Over 14 quarters, MAE was 0.440 points for \GDPSecond{}, 0.443 for the MPS and 0.393 for ANZ. Kiwi-GDP also had a smaller average error than \GDPSecond{} on their six shared quarters. On the five quarters common to all seven domestic forecasts, \GDPFirst{} led, though omitting either 2025Q2 or 2026Q2 changed the leader. In 2025Q2, when \GDPFirst{} alone signalled a contraction, the episode showed how a late change in the daily estimate can give analysts a reason to revisit an earlier projection (Section~\ref{sec:scorecard}).

Beyond sample composition, subsequent GDP revisions can also change which forecast looks more accurate. For 2024Q4, the MPS projected growth of 0.30\% and \GDPSecond{} estimated 0.08\% at quarter end. Stats NZ first reported 0.7\%, favouring the MPS, then zero four releases later, favouring \GDPSecond{}. The ranking also reversed across the ten quarters with four subsequent releases (Table~\ref{tab:vintages}). We isolated this effect on scoring \citep{ranchhod} by keeping the training data fixed \citep{koenig}.

To isolate the contribution of daily spending, we compared forecasts at successive deadlines with a model using only published GDP and monthly card data \citep{payments}. Over 2022Q1--2025Q2, payments lowered quarter-end MAE by 0.116 points, but the expansion in 2022Q3 accounted for that gain; across the remaining 13 quarters, payments raised MAE at first release and lowered it four releases later.

Within the quarter, the latest week of spending helped on day 60 but hurt at quarter end, while trade activity, annual growth in road traffic and NZAC showed little consistent benefit once spending was known (across studies that shared nine quarters and required approximated release dates for some series). By contrast, the three-month change in ANZ's Heavy Traffic Index gave a different result; adding it to \GDPSecond{} lowered MAE from 0.440 to 0.288 points over 2023Q2--2026Q3, although that gain weakened in the last five quarters, all expansions (Appendix~\ref{app:truck}).
\clearpage
\section{Related literature}\label{sec:lit}
\subsection{From daily GDP estimates to daily forecasts of quarterly GDP}
When we developed \GDPFirst{}, we had daily payments data but only one observation of GDP growth per quarter. To train the original models, we smoothed the payments series and used a spline to interpolate daily growth targets between quarterly observations. We identified a risk of bias near the last observed quarter, where the next GDP figure was still unknown \citep[Sections~4 and 7--8]{gdpl}.

We trained three types of model on these targets. Linear-kernel ridge regression shrinks the coefficients on correlated payment indicators \citep{ridge}. XGBoost and LightGBM fit successive decision trees, allowing the same increase in spending to predict different growth rates at high and low transaction volumes. XGBoost penalises tree complexity \citep{xgboost}. LightGBM grows each tree by splitting the leaf offering the largest reduction in loss \citep{lightgbm}.

At launch we retrained 15--50 models per component daily, varying predictors, lags, training periods and model settings. We excluded outliers and averaged the remaining predictions \citep[Sections~4.3--5]{gdpl}. Although the launch models excluded shipping, rail and road traffic, we later added container flows and road traffic (Section~\ref{sec:vone}), so a change in the forecast could reflect new data, a different fit or a change in the models themselves.

Because quarterly GDP tells us which forecast came closer at quarter end but cannot identify the true daily path between two observations, we trained \GDPSecond{} on one observation per released quarter, while still allowing new payments to update the forecast each morning.

\subsection{How daily observations enter a quarterly model}
A quarterly model needs a rule for combining releases that arrive at different times. In dynamic factor models, each release updates an estimate of shared economic conditions \citep{grs,bok}. For instance, Kiwi-GDP draws on 36 monthly and quarterly variables \citep[Section~2.2]{bayar}, whereas daily financial data have not consistently improved US forecasts \citep{flow}. Drawing on \citet{flow} and \citet{bayar} for the timing of releases when developing \GDPSecond{}, we reconstructed the information available at each deadline and tested how to summarise spending (Appendix~\ref{app:design}).

An alternative to a joint factor model is unrestricted mixed data sampling (MIDAS) regression, which can give recent weeks more influence by estimating a coefficient for each lag \citep{midas}. A related approach shrinks groups of coefficients together \citep{babii}. With only 17 quarterly observations available for the first quarter-end fit of \GDPSecond{}, we gave the four weeks equal weight and updated the average daily. In a separate experiment with the earlier indicator model, we estimated a coefficient for each of three successive 28-day spending windows (Appendix~\ref{app:lags}).

\takeaway[guide]{Which indicators entered the proposed model?}{The regression used the latest published GDP growth, four weeks of daily card spending and a flag for missing spending in the training data. Import and export container flows helped determine how quickly it reacted to new spending. We tested NZ Transport Agency (NZTA) counts, the ANZ Truckometer and NZAC separately. None of the three was an input to the proposed \GDPSecond{} model used in the main benchmark.}

\clearpage
\subsection{What spending, traffic and trade indicators can measure}\label{sec:trafficlogic}
The value of a payment series depends on what else a forecaster already knows \citep{grs}. To examine how that value varies with the forecast date, \citet{payments} evaluated Canadian debit and cheque data at seven deadlines before the monthly GDP and retail sales releases. The contribution of payments also varied between crisis and ordinary periods in Canada \citep{chapman}. That study and the US consumption analysis of \citet{cards} motivated comparisons of transaction counts, dollar values and coverage.

That distinction matters because higher recorded spending can mean either that existing customers spent more or that the series now covers more merchants. In our original work we considered deflating payments and adjusting for terminal numbers \citep{gdpl}. In the proposed model we used nominal spending and compared the same weekdays a year apart, as in the Danish application of \citet[Section~5.1]{weekday}. A 364-day lag preserves weekday composition but leaves price changes, movable holidays and shifts in coverage. Its contribution to forecasting real growth must be assessed alongside other information \citep{theodorakopoulos2026}.

Physical flows offer a second view of activity. Road tolls track German production \citep{toll}, and satellite images of ports inform European trade and GDP estimates \citep{ports}. In New Zealand, \citet[Chapter~5]{fan} combines payments and highway traffic, while ANZ constructs its Truckometer indices from NZTA counts on selected roads. Heavy traffic tends to track current production, while light traffic can lead activity by about six months \citep{truckometer}. Both indices and public card spending enter NZAC \citep{nzactech,nzac}.

A change in freight volumes can have a narrow cause. In 2019, for example, ANZ warned that a slowdown in logging might explain the weak signal from heavy traffic; although its model combining heavy traffic with lagged light traffic gave a stronger numerical prediction for GDP growth, ANZ said it would consider other indicators before finalising its forecast \citep[p.~2, Fig.~3]{truck2019}. The index itself can also shift over time; after substantial GDP revisions, ANZ recalibrated the weights assigned to individual roads \citep[p.~1]{truckweights}. We therefore calculated recent traffic growth from each issue as published and compared it with annual growth across NZTA sites.

\subsection{How much should a new reading move the forecast?}
Beyond entering a regression as a direct predictor, an indicator can also help determine how far to revise a forecast; for example, if activity strengthens in both directions of trade alongside a rise in spending, the increase may be more persistent. By contrast, using container visits directly to predict GDP is harder to justify, because they measure neither value nor tonnage, and imports can rise with domestic demand even though they enter expenditure GDP with a negative sign.

To test this idea we smoothed spending with a local-level model, which separates changes in underlying growth from measurement noise. Allowing more variation in underlying growth gives the latest reading more weight \citep[Ch.~2]{durbin}. Adaptive smoothing can vary that weight with prediction errors \citep{trigg}. \citet[Eq.~3 and Section~3]{hartigan} use a filtered Australian activity indicator in a quarterly regression. In our model, the weight on new spending data increased when the spending surprise and weekly changes in spending, imports and exports agreed in sign, although a common reporting disruption could also produce agreement.

\takeaway[guide]{Two ways an indicator can help}{We tested whether road counts added information beyond spending and whether container flows helped determine when to give new spending more weight.}

\clearpage\begingroup\linespread{1.03}\selectfont
\subsection{Estimating growth with few outcomes and exceptional quarters}
Daily inputs expand the choice of predictors much faster than quarterly GDP expands the training sample. Reviews document a wide range of responses to this constraint \citep{stundziene2024,sharma2025}. \citet[Sections~2 and~4]{degiannakis2026} survey 343 papers from the top two Scopus journal quartiles, including 254 on GDP or aggregate activity.\footnote{The survey covered publications through 8 September 2026.} Dynamic factor models appear in 37.9\%, machine learning in 27.0\% and mixed data sampling (MIDAS) in 26.7\% (with some papers using several approaches), and of 195 studies comparing models, 24\% report no clear winner.

Only 35.7\% of the surveyed studies use alternative predictors, and of that subset, just 14.6\% use payment or transaction data. Evaluation practices also vary; across the full survey, 42.7\% reconstructed past information sets and 29.7\% used the data vintages (the historical series published at a particular release) available at the time \citep[Section~4 and Figure~5]{degiannakis2026}. Even with these records, a reconstruction cannot establish what users saw.

The small quarterly sample limited the complexity we could assess \citep{akepan}. When predictors overlap, ridge regression stabilises the estimated slopes at the cost of some bias \citep{ridge}. In a Swiss GDP comparison it achieved lower root mean squared error than a principal-component benchmark, although elastic net did better still \citep[Table~2]{swiss}. We also tested whether to shrink the intercept; omitting an intercept implies zero expected growth whenever all predictors are zero, whereas a penalised intercept allows the sample mean to influence that prediction while limiting its effect.

Shrinkage alone may leave a small sample sensitive to a collapse or rebound. To handle those episodes, we drew on \citet{lenza}, who model exceptional innovation variances in a vector autoregression and explain why deleting observations can understate uncertainty. Adapting that principle, we retained the quarters but reduced their weight in a predictive regression. Weighting by observed growth placed less emphasis on predicting extreme outcomes, which could impair forecasts of rebounds. We evaluated this choice separately from the intercept.

The pandemic also disrupted publication. Slovakia's central bank temporarily withheld its GDP nowcast because lagged monthly indicators missed the emerging contraction \citep[pp.~33--34]{nbs}. The New York Fed suspended its Staff Nowcast when inputs became unusually volatile and later relaunched it with a model that allowed volatility to vary over time \citep{nyreturn}. The Atlanta Fed published GDPNow estimates during the disruption and modified its model within the quarter \citep{atlerrors,atlchange}.

\subsection{When to correct a forecast and when to enlarge it}
When a model repeatedly underpredicts growth after a structural shift, recent errors can suggest a correction \citep{hendry}. For example, \citet[p.~6 and n.~25]{clark} add the mean of four fitted residuals to vector autoregressive equations and report disappointing results for GDP growth and the output gap. By contrast, \GDPSecond{} used the last four errors from forecasts made with expanding training samples, with each error entering only after GDP was released. Halving and capping the correction limit the effect of a transitory miss but can delay adjustment to a lasting shift.

A model can also get the direction right while understating both expansions and contractions. This is a question of calibration \citep{mincer}. Individual forecasters can overreact even when consensus forecasts underreact \citep{bordalo}. We therefore tested a narrower rule that moved an estimate further from zero after seven consecutive forecasts of the same sign. The seven forecasts draw on overlapping data, so they provide limited independent confirmation of the direction of growth. If the sign is wrong, the adjustment magnifies the error.

\clearpage\linespread{1.01}\selectfont
\subsection{Release order and forecast updates}
Interpreting a large forecast revision requires identifying what changed. The value of an observation depends on what earlier releases have revealed \citep{grs}. Even moving measured activity data earlier in a simulated euro area calendar leaves surveys with substantial influence \citep{calendar}. The surprise in a release is its departure from the expectation given prior information \citep{news}. For payments, we approximated expected growth with an average available a week earlier, so the estimated value of the latest week depended on that choice.

A forecast can change even when the newest reading matches expectations, for example when an old observation leaves a rolling window or the model is refitted. Accordingly, \citet{turkey} distinguish news from parameter revisions in Turkish nowcasts, while \citet{oecd} compare bridge forecasts under fixed and newly estimated parameters. In a reconstruction, a change in assumed availability can affect both the current predictor and the training matrix. Varying these separately helps identify the source of an apparent gain from faster data.

\subsection{GDP revisions and what the model can learn}\label{sec:nzvintages}
Even if the forecast stays fixed, the GDP figure used to judge it can change. For current-quarter production GDP over 1994Q4--2002Q1, \citet[Tables~2.1--2.3]{ranchhod} reported mean absolute errors of 0.57 percentage points against first estimates, 0.61 against estimates from the middle of the following year and 0.71 against the 2002Q1 vintage, even though the Reserve Bank's forecasts themselves never changed.

Two routine sources of revisions are more complete source data and re-estimated seasonal factors. Annual reconciliation aligns the quarterly series with fuller industry and expenditure accounts (a process Stats NZ calls benchmarking), whereas changes in methods can reach further back \citep{statsnzpreview2026}. In practice, in the \dataref{nzdata}{revisions workbook}, growth for 2024Q4 fell from 0.7\% at first release to 0.5\% at the next and zero four releases after the first. The last vintage in our sample put it at 0.1\%.\footnote{Stats NZ first reported 2024Q4 growth on 20 March 2025. The fourth subsequent release was on 19 March 2026 and the final vintage used here was published on 17 December 2026.} Growth for 2026Q2 fell from 0.2\% to zero at the next release \citep{statsnzdec2024,statsnzjun2026,statsnzsep2026}.

A revision can change two rows when a forecaster rebuilds a model's training data from a later GDP release. It changes the outcome for one quarter and, in a model with lagged growth, the predictor for the following quarter. For instance, Stats NZ initially reported a 0.6\% contraction for 2022Q4, whereas the last vintage in the study showed growth of 0.3\%. A refit could thus associate the same spending observations with an expansion instead of a contraction. Using today's history to reconstruct an earlier fit would also introduce information unavailable at the time \citep{koenig}; to avoid that look-ahead, \GDPSecond{} retained the first release as each training outcome and the latest first release known at each historical cutoff as its GDP predictor.

Beyond model fitting, choosing which GDP vintage to score against raises a separate question. In Finland, a central bank model was closer than the official flash estimate to the latest GDP series in the study, but further from the first regular release \citep[Table~2]{juvonen2025}. Some revisions reflect measurement changes that forecasters could not anticipate \citep{abiry2026}. In Section~\ref{sec:rescore}, we rescored the same predictions after one and four subsequent releases, keeping fitted coefficients and recent-error corrections fixed so that this test isolated scoring effects rather than the effect of training on revised GDP.

\takeaway[result]{GDP revisions reversed the ranking}{The Reserve Bank’s projections were closer on average to the first GDP releases. Four releases later, \GDPSecond{} was closer for the same ten quarters (Table~\ref{tab:vintages}).}

\clearpage\endgroup

\subsection{What an institutional comparison can establish}
A user has two opportunities to compare forecasts. On the day an institution publishes a projection, how close is the model estimate using information available that morning? By quarter end, is the updated estimate more accurate than the projection still available to users? Studies in Brazil and the United States motivate both comparisons \citep{brazil,liebermann,spf}. Each additional release offers a chance to improve the forecast, although errors need not fall at every update \citep{mono}.

Earlier New Zealand studies illustrate why each comparison needs its own benchmark. \citet{nz18} report root mean squared errors (RMSEs) of 0.471 percentage points (pp) for the Reserve Bank's statistical suite and 0.427 pp for a least-squares combination over 37 quarters from 2009Q1. In their later study using historical vintages of roughly 600 predictors, \citet{nz21} report 0.3673 pp for official projections and 0.3571 pp for a boosted regression model (LSBoost) over 41 quarters. Although these overlapping studies offer useful context, their errors cannot set a fixed threshold for a different period.

The Reserve Bank uses Kiwi-GDP alongside other models and expert judgement when preparing the MPS \citep{bayar,kiwigdp}. We compared GDPLive with each separately to distinguish the statistical estimate from the broader assessment. However, the two may share sources of error.

\subsection{Where GDPLive fits among operational nowcasters}
Table~\ref{tab:worldsystems} compares the targets, schedules, methods and accessible forecast histories of operational systems. Atlanta's GDPNow estimates expenditure components as source data arrive, whereas the New York Fed and Kiwi-GDP summarise broad panels with a common factor, and the Swiss KOF Nowcasting Lab combines models daily. Australia's Westpac-Now uses internal card and transaction data, and the Tokyo Foundation previously used card spending as a proxy for a delayed services indicator. These precedents motivate testing what a daily observation adds to information already available.

Published New Zealand comparisons also distinguish statistical models from house forecasts (Table~\ref{tab:publishedaccuracy}). Westpac reported an RMSE of 0.34 pp for its model using 26 public indicators and 0.32 pp for its house forecast. The RBNZ model study reports 0.40 pp for the factor model and 0.33 pp for the MPS outside 2020--22, with a larger full-sample gap. The evaluation period ended before the weekly public series began \citep{conway}, so it cannot establish Kiwi-GDP's accuracy since launch. The two studies cover different deadlines and samples.

Even when deadlines match, the sample and forecast record can differ. At quarter end, the Bank of Finland model's RMSE against the first regular GDP release was 0.8 percentage points (pp) over 2017Q4--2023Q4 and 0.6 pp excluding 2020 \citep[Table~2]{juvonen2025}. At that horizon on 13 matched New Zealand quarters, RMSE was 0.857 pp for \GDPFirst{} and 0.567 pp for \GDPSecond{} (Table~\ref{tab:oldnew}). Because the Finnish forecasts were archived in real time, whereas we compared a historical proxy with a reconstruction on matched dates from 2023, these errors convey scale but cannot establish which country's model performed better. The Finnish comparison with the flash estimate in Table~\ref{tab:scorecard} uses a later deadline.

Within this landscape, GDPLive began publishing estimates in 2018 \citep{launch,gdpl}. Its historical records identify input dates, while the proposed model can only be reconstructed. Comparing the two forecasts measures their relative accuracy. To isolate the contribution of an indicator, we also compared forecasts from the same model with and without that indicator.
\clearpage
\section{Forecast design and evaluation}\label{sec:scope}
\subsection{Target, information set and loss}
We fixed the deadline and targeted the first published percentage change $y_t$ in seasonally adjusted, chain-volume production GDP from quarter $t-1$ to $t$ (Table~2 of the \dataref{nzdata}{Stats NZ revisions workbook}). Let $f_{j,t}(d)$ be the forecast from method $j$ at deadline $d$. For a set $S$ of quarters, mean absolute error in percentage points is
\[
  \mathrm{MAE}_j(S)=|S|^{-1}\sum_{t\in S}\left|y_t-f_{j,t}(d_t)\right|.
\]
For instance, a forecast of 0.7\% against a release of 0.2\% contributes 0.5 pp. Alongside MAE, we reported median absolute error and the MAE of a zero-growth forecast, defining gain as reference MAE less candidate MAE on common quarters (so positive values favour the candidate). To assess sensitivity, we omitted one quarter at a time and, where coverage permitted, resampled four-quarter blocks of paired error differences (Appendix~\ref{app:uncertainty}).

\subsection{How \GDPFirst{} produced a quarter-end forecast}\label{sec:vone}
\topic{Estimating the daily path}
In one documented national configuration, 100 models estimated daily growth using a shared spline through quarterly GDP growth. Linear-kernel ridge models sampled predictors from pools covering payments, NZAC, container flows and traffic, whereas XGBoost and LightGBM used their full assigned pools. We scored archived forecasts because the mix of algorithms on each date is unknown. Section~\ref{sec:choices} describes a separate experiment that varied the spline.

\topic{Forecasting quarter end}
To map that daily path to the end of the quarter, with $h$ days left, the second stage paired past inputs with estimated growth $h$ days later. Five linear-kernel ridge models each drew four payment features and used one lag of the shifted target. The forecast was the mean of the retained predictions.

\topic{Reading the archive}
For quarter-end evaluation, we used the \emph{Current Quarter End GDP Percent Change} entry dated one day before quarter end, assuming spending ended on this last transaction date and allowing one day for delivery (so an entry dated on quarter end targeted the next quarter), although actual publication times remain unverified. We also averaged daily \emph{Previous Quarter End} estimates, which can include later information.

\takeaway[guide]{Why 33 quarters yield 18 quarter-end matches}{All 33 have estimates. Only 18 have the exact input date. The first of the 66 observations behind the 2025Q4 mean of 0.302\% came 22 days after quarter end.}

\subsection{Why the experiments began in different years}
We temporarily suspended GDPLive during the COVID-19 pandemic because the indicators used by the models became unusually volatile. The archive contains estimates for every quarter, but it cannot establish continuous public availability.

Although retrospective estimates began in 2018Q3 and quarter-end matches in 2018Q4, each experiment's initial training window determined when scoring began. For the first quarter-end forecasts, we trained the indicator models on 2019Q1--2021Q4 to score 2022Q1--2025Q2, and trained \GDPSecond{} on 2019Q1--2023Q1 to score 2023Q2--2026Q3, with both training samples including pandemic observations. The two 14-quarter tests shared nine quarters, giving 19 distinct outcomes, while only 13 \GDPSecond{} dates matched \GDPFirst{} because 2025Q4 lacked the required entry.
\clearpage
\subsection{How we estimated quarterly growth with the proposed \GDPSecond{}}\label{sec:fit}
The proposed \GDPSecond{} is experimental and has never been deployed. For the final 28 mornings of each of 14 quarters, we used file timestamps to estimate which data were available, assuming the same morning cutoff throughout. On morning $d$, the training set $H_d$ included quarters from 2019Q1 whose first GDP estimates were public, with each row retaining the predictors available at its own quarter end. We fitted the model on the first morning and refitted it after each GDP release, so releases after the cutoff entered the following morning.

\topic{Measuring spending growth}
We compared four weeks of spending with the same weekdays a year earlier. Letting $v_a$ be national nominal spending on settlement date $a$, we formed four disjoint weeks counting back from the latest settlement, where $J_k$ contains the dates in week $k$ with usable pairs 364 days apart. Our spending measure is
\[
  s_d=\frac{100}{4}\sum_{k=1}^{4}
       \log\left(\frac{\sum_{a\in J_k}v_a}{\sum_{a\in J_k}v_{a-364}}\right).
\]
We required six or more pairs and positive sums per week, with the latest settlement at most ten days old, and weighted all four weeks equally. Summing within weeks gave busy days more influence. In the payments experiment in Section~\ref{sec:indicators}, we averaged daily log changes instead (Appendix~\ref{app:original}).

\topic{Fitting the regression}
We used the latest published first estimate of GDP growth $g_i$, spending growth and a missing-spending flag. Although we observed spending growth on all 392 forecast mornings, it was missing for four training quarters, all in 2019. We retained those quarters by imputing the weighted mean of observed spending growth in the training sample. The flag allowed a different level for those quarters \citep{missing} and may also have captured early-period effects. We divided each predictor by its weighted root mean square (floor $10^{-6}$), clipped it to $[-3,3]$ and applied the same transformation to current inputs. Let $z_i$ denote the transformed predictors.

To limit the influence of exceptional quarters we reduced $w_i$ when current or lagged GDP growth exceeded 2 pp in absolute value. We estimated the intercept $c$ and slopes $\beta$ by weighted ridge regression.
\[
 w_i=\left(\frac{2}{\max(2,|y_i|,|g_i|)}\right)^2,\qquad
 (\hat c,\hat\beta)=\arg\min_{c,\beta}
 \left\{\frac{\sum_{i\in H_d}w_i(y_i-c-z_i^\top\beta)^2}{\sum_{i\in H_d}w_i}
        +c^2+\|\beta\|_2^2\right\}.
\]
We used the same weights for imputation, scaling and loss. The threshold caps $w_i y_i^2$ and $w_i g_i^2$ at four each but leaves the fitted residual unbounded. Penalising the intercept makes $\hat c$ half the weighted mean of $y_i-z_i^\top\hat\beta$. Using mean loss keeps the penalty proportional to total weight as the sample grows, though the resulting shrinkage can dampen rebounds (Appendix~\ref{app:stress}).

Write $r_d(s)$ for the fitted equation at the latest GDP lag and spending measure $s$, so that the raw forecast is $r_d(s_d)$. We trained on the previous quarter's growth $y_{i-1}$; however, on 224 of 392 mornings $y_{t-1}$ was unavailable at the cutoff, so we used $y_{t-2}$ under the assumption that the relationship held on those earlier mornings, whereas at every quarter end $y_{t-1}$ was available. Appendices~\ref{app:original} and~\ref{app:count} describe horizon-matched alternatives.

\takeaway[guide]{When we refitted the model}{Within each 28-day period, spending data could move the forecast every morning. We refitted the regression only when a new quarterly GDP release became available.}

\clearpage
\subsection{Daily updates in the proposed model}\label{sec:rule}
We made three adjustments to the raw regression, because recent errors can reveal a persistent bias, daily spending can be noisy and the fitted model may understate the size of a sustained movement.
\topic{Correcting recent errors}
We initialised the correction by reconstructing raw quarter-end forecasts from 2021Q1 with the fit available at each date. At each GDP release we recorded actual growth less that forecast. For the last four such errors $e_j$ the correction is
\[
 b_d=\operatorname{clip}\left(\tfrac{1}{2}\cdot\tfrac{1}{4}\sum_{j=1}^{4}e_j,\,-0.30,\,0.30\right).
\]
We used half the mean error over a year (so a single miss of 1 pp contributes 0.125 pp before capping) and capped the adjustment at 0.30 pp in either direction, setting it to zero with fewer than four errors. We updated the correction when new GDP entered the fit and used raw errors throughout to prevent earlier adjustments feeding back. While the four-quarter window parallels \citet{clark}, the error definition, scaling and cap are specific to this model.

\topic{Filtering spending}
Let $m_d$ be smoothed spending growth. Each morning the filter took a fraction $K_d$ of the surprise $u_d=s_d-m_{d-1}$. The quantity $P_d$ carries the filter's uncertainty from one day to the next, and $q_d$ controls how readily it responds. We set $m_1=s_1$ and $P_1=1$. When the spending window changed, we updated the filter as follows \citep[Ch.~2]{durbin}.
\[
 P_d^-=P_{d-1}+q_d,\qquad K_d=\frac{P_d^-}{P_d^-+4},\qquad
 m_d=m_{d-1}+K_du_d,\qquad P_d=(1-K_d)P_d^- .
\]
When dates and values were unchanged, we set $K_d=0$ and let $P_d^-$ accumulate. We kept the filter running across GDP releases. To assess whether trade flows confirmed the spending signal, we compared quarter-to-date import and export container visits with the corresponding counts a year earlier (Appendix~\ref{app:extended}). Whereas the fixed filter held $q_d=0.25$, the adaptive filter raised $q_d$ to 4 only when $u_d$ and the seven-day changes in spending growth, import growth and export growth all shared the same nonzero sign. If any comparison was missing, we kept $q_d=0.25$.

At $P_{d-1}=1$, confirmation raises the share of the surprise passed through from 0.238 to 0.556. The spending windows overlap and the weight depends on the surprise itself, so $P_d$ cannot serve as a calibrated measure of forecast uncertainty.

\topic{Amplifying a persistent level}
The corrected forecast with smoothed spending is $a_d=r_d(m_d)+b_d$. When the last seven values of $a$ within the quarter's reconstruction were all positive or all negative, we moved the estimate further from zero.
\[
 f_d=a_d+\operatorname{sign}(a_d)\min\bigl(0.15,\;0.25\min_{0\le j\le6}|a_{d-j}|\bigr).
\]
Otherwise $f_d=a_d$. For example, seven positive readings ending at 0.50\% with a minimum of 0.20\% give 0.55\%, whereas a single zero prevents the adjustment. Because we used the unamplified history, a small reading leaving the window could move the forecast even without news. Section~\ref{sec:stages} traces how forecast accuracy changed as we added each adjustment in turn (Table~\ref{tab:steps}).

\takeaway[guide]{Two rules governed the size of a revision}{A spending surprise received more weight when the weekly changes in spending and both trade indicators had the same sign as the surprise. A run of seven positive or seven negative forecasts increased the magnitude of the estimate.}
\clearpage
\subsection{How the two versions handled uncertainty between GDP releases}\label{sec:choices}
\topic{Alternative daily targets in \GDPFirst{}}
In a separate \GDPFirst{} experiment, we kept the original spline and added Gaussian noise to create nine alternative daily paths. Each model drew one complete path at random, with replacement. The noise standard deviation was a random scale times the binary entropy of the fraction elapsed. At a scale of 0.10 pp it rose from 0.081 pp a quarter of the way through to 0.10 pp at the midpoint. At quarter end we reused the previous day's entropy, so the nine paths could differ from reported GDP.

One experimental run used all ten paths across 75 models before screening (71 ridge, one XGBoost and three LightGBM). For example, two ridge models drew different paths; one used four predictors and ten lags, while the other used seven predictors, including container flows, and five lags.

\topic{One quarterly target in \GDPSecond{}}
By contrast, in \GDPSecond{} we used one released outcome per quarter, letting daily information update the predictors and the weight on new spending without requiring a daily GDP path; Table~\ref{tab:antecedents} summarises these design choices alongside their research context.

\begin{table}[!htbp]
\centering\linespread{.97}\small\tabfigs\renewcommand{\arraystretch}{1.02}
\caption{Design choices in the proposed \GDPSecond{} and their research context}\label{tab:antecedents}
\setlength{\tabcolsep}{0pt}
\begin{tabular}{@{}>{\raggedright\arraybackslash}p{.16\linewidth}@{\hspace{.024\linewidth}}>{\raggedright\arraybackslash}p{.35\linewidth}@{\hspace{.024\linewidth}}>{\raggedright\arraybackslash}p{.442\linewidth}@{}}
\toprule
Decision & Related research & How we implemented \GDPSecond{}\\
\midrule
\multicolumn{3}{@{}l}{\textit{A. GDP target and release timing}}\\
\addlinespace[3pt]
GDP target & We identified a risk of bias near the last GDP observation in \GDPFirst{} \citep{gdpl}. & The model predicted the first quarterly GDP release directly.\\
\addlinespace[3pt]
Release timing & \citet{flow} and \citet{bayar} study staggered releases. & Each forecast used only GDP figures available by that morning’s cutoff.\\
\addlinespace[4pt]
\multicolumn{3}{@{}l}{\textit{B. Indicators and estimation}}\\
\addlinespace[3pt]
Spending & \citet{chapman} and \citet{cards} study spending patterns and payment coverage. & We used nominal card spending, which reflects both demand and prices.\\
\addlinespace[3pt]
Weekly growth & \citet{babii} group lags. \citet{weekday}$^{*}$ match weekdays. & The model compared spending with the same weekdays a year earlier.\\
\addlinespace[3pt]
Estimation & We used ridge regression in \GDPFirst{} \citep{gdpl}. \citet{swiss}$^{*}$ used it for Swiss GDP. & We shrank the intercept and slopes towards zero.\\
\addlinespace[3pt]
Large shocks & \citet{lenza} allow volatility to rise in exceptional quarters. & We downweighted quarters with large GDP movements.\\
\addlinespace[4pt]
\multicolumn{3}{@{}l}{\textit{C. Adjusting the forecast}}\\
\addlinespace[3pt]
Recent errors & \citet{clark}$^{*}$ use recent residuals to correct forecasts. & We offset part of the average error in recent forecasts.\\
\addlinespace[3pt]
Trade activity & \citet{durbin}$^{*}$ describe filtering and \citet{trigg}$^{*}$ adaptive smoothing. & The model gave spending news more weight when weekly changes in spending and both trade indicators confirmed its direction.\\
\addlinespace[3pt]
Persistence & \citet{bordalo}$^{*}$ document overreaction and underreaction. & A sustained run of positive or negative estimates moved the forecast further from zero.\\
\bottomrule
\end{tabular}
\tnote{An asterisk marks a parallel identified after model development. Comparing versions cannot isolate the effect of changing the GDP target.}
\end{table}
\clearpage
\section{Average errors across forecast histories}\label{sec:history}
\subsection{How large is a typical miss?}
At the 18 quarter ends with a historical cutoff record (including 2018Q4, 2019Q3 and 2020Q1), \GDPFirst{} had an MAE of \textbf{0.828 pp} and a median absolute error of 0.678 pp, with eight misses within half a point.

{\renewcommand{\arraystretch}{1.00}\tighttable \exhibit{horizon}{Forecast errors on matched quarters and over each available history (pp)}{llrrrrr}{Forecast & First to last & $n$ & MAE $\downarrow$ & Median $\downarrow$ & Zero $\downarrow$ & Recent $\downarrow$}{We scored first releases and allowed gaps. Median is median absolute error. Zero gives zero-growth MAE on each sample. Recent covers 2025Q2--2026Q3 only if all six are available. Bold marks the lowest errors in A. The retrospective mean included later inputs (Section~\ref{sec:vone}). Panel C draws on Section~\ref{sec:indicators} and Appendix~\ref{app:count}.}{%
\multicolumn{7}{@{}l}{\itshape A. Same 18 quarters with a historical cutoff record}\\
\GDPFirst{}, cutoff & 2018Q4--2026Q3 & 18 & 0.828 & 0.678 & 0.672 & ---\\
RBNZ MPS & 2018Q4--2026Q3 & 18 & \focus{0.561} & \focus{0.300} & 0.672 & ---\\
Zero growth & 2018Q4--2026Q3 & 18 & 0.672 & 0.700 & 0.672 & ---\\
\GDPFirst{}, mean & 2018Q4--2026Q3 & 18 & 0.676 & 0.576 & 0.672 & ---\\
\addlinespace[4pt]
\multicolumn{7}{@{}l}{\itshape B. Each series over its available history}\\
\GDPFirst{}, mean & 2018Q3--2026Q3 & 33 & 0.984 & 0.553 & 1.679 & 0.423\\
RBNZ MPS & 2018Q3--2026Q3 & 33 & 1.139 & 0.500 & 1.679 & 0.533\\
\addlinespace[2.5pt]
\GDPSecond{} & 2023Q2--2026Q3 & 14 & 0.440 & 0.355 & 0.550 & 0.437\\
ANZ & 2023Q2--2026Q3 & 14 & 0.393 & 0.350 & 0.550 & 0.417\\
BNZ & 2023Q4--2026Q3 & 12 & 0.375 & 0.400 & 0.542 & 0.417\\
Westpac (house) & 2024Q3--2026Q3 & 9 & 0.533 & 0.400 & 0.667 & 0.533\\
\addlinespace[2.5pt]
Kiwi-GDP & 2025Q2--2026Q3 & 6 & 0.400 & 0.306 & 0.583 & 0.400\\
OECD & 2023Q4--2026Q2 & 6 & 0.437 & 0.431 & 0.383 & ---\\
Treasury Budget & 2025Q2--2026Q2 & 2 & 0.800 & 0.800 & 0.550 & ---\\
\addlinespace[4pt]
\multicolumn{7}{@{}l}{\itshape C. Earlier indicator models}\\
Public model & 2022Q1--2025Q2 & 14 & 0.639 & 0.347 & 0.693 & ---\\
Public + payments & 2022Q1--2025Q2 & 14 & 0.523 & 0.478 & 0.693 & ---\\
Count model & 2023Q2--2025Q2 & 9 & 0.424 & 0.474 & 0.567 & ---\\
}}

On those same 18 quarters, the MPS averaged 0.561 pp and zero growth 0.672 pp (Table~\ref{tab:horizon}). Over the later 14 quarters available for \GDPSecond{}, the proposed model averaged 0.440 pp, yet even the error from predicting zero growth fell to 0.550 pp. Comparing forecasts on common dates separates model performance from sample difficulty.

\subsection{Why a shorter record can look better}
The RBNZ launched Kiwi-GDP in 2025 \citep{conway}.\footnote{The first worksheet is dated March 2025, a month before the public launch in April.} On six subsequent workbook dates with GDP outcomes, Kiwi-GDP averaged 0.400 pp (with five misses within half a point), compared with 0.533 pp for the MPS and 0.437 pp for \GDPSecond{}. For comparison, the OECD’s \emph{Economic Outlook} also supplied six projections, but on different dates.

\takeaway[guide]{Why six quarters can be easier to predict than another six}{Predicting zero growth gave an MAE of 0.383 pp on the OECD dates and 0.583 pp on the Kiwi-GDP dates. The difference reflects the size of GDP movements in each sample.}

\clearpage
\subsection{How the pandemic affected average errors}
\begin{figure}[!htbp]
  \centering
  \includegraphics[width=1\linewidth]{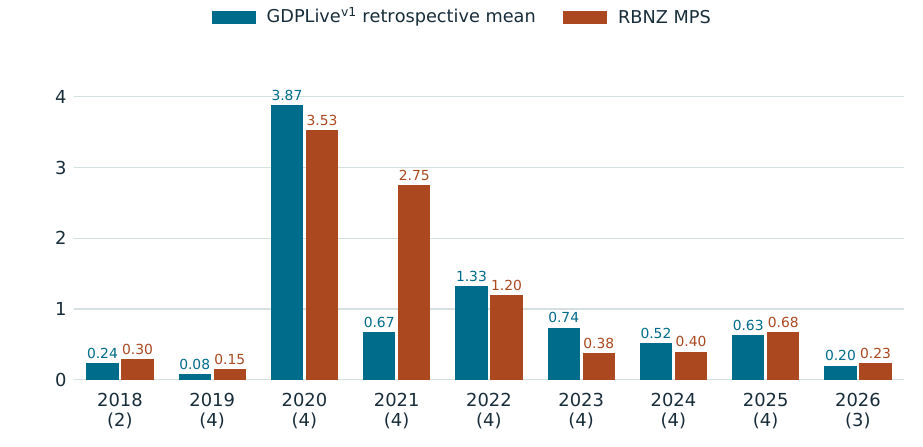}
  \caption{Mean absolute error by target year, in percentage points}\label{fig:annual}
  \tnote{Parentheses give the number of quarters. The first and last years are partial. Bars use the same GDP targets within a year. We weighted quarters equally across years. The GDPLive mean included information received after quarter end.}
\end{figure}

To assess the effect of volatility over the full archive, we compared the 33 retrospective means (which included later information) with the MPS projections issued during each quarter, using the MPS baseline whenever the Bank published scenarios (Figure~\ref{fig:annual}).

In the six quarters through 2019, absolute errors for the GDPLive mean and the MPS averaged 0.135 and 0.200 pp, before rising during 2020--21 to 2.274 and 3.138 pp. Each series incurred about 25\% of its total absolute error in a single quarter; the GDPLive mean was $-9.258\%$ for 2020Q4 against an initial $-1.0\%$, while the \href{https://www.rbnz.govt.nz/-/media/project/sites/rbnz/files/publications/monetary-policy-statements/2020/mpsmay20.pdf\#page=49}{2020Q2 MPS baseline} projected $-21.8\%$ for 2020Q2 against an initial $-12.2\%$.

Over 33 quarters the GDPLive mean had a lower MAE (0.984 versus 1.139 pp) but a larger median absolute error (0.553 versus 0.500 pp). It was closer in 20 quarters (two-sided sign test $p=0.296$), yet excluding 2020--21 reversed the MAE ordering to 0.572 versus 0.500 pp, and from 2022Q1 onwards the averages were 0.710 and 0.595 pp over 19 quarters.
\takeaway[result]{The long-run ranking depends on the pandemic years}{Over 33 quarters the GDPLive retrospective mean had a lower MAE than the MPS. Excluding 2020--21, the MPS had the lower MAE despite its earlier publication.}
\subsection{How sensitive were the scores to the choice of input date?}
Restricting the comparison to the 18 quarters with a historical cutoff record, the retrospective mean averaged 0.676 pp in absolute error and the quarter-end forecast 0.828 pp. The MPS averaged 0.561 pp and was closer than \GDPFirst{} in 13 quarters ($p=0.096$).

Allowing a last input date one to seven days before quarter end added six quarters, including 2019Q1, 2019Q2 and 2019Q4. Across these 24 targets, MAE was 0.818 pp for \GDPFirst{} and 0.754 for the MPS, while across all six quarters from 2018Q4 to 2020Q1 the errors were 0.433 and 0.450 pp, illustrating how widening the window changed both the horizons and the quarters scored.
\clearpage
\section{Historical \GDPFirst{} and proposed \GDPSecond{}}\label{sec:legacy}
\subsection{Where the average gain came from}
\begin{figure}[!htbp]
  \centering
  \includegraphics[width=1\linewidth]{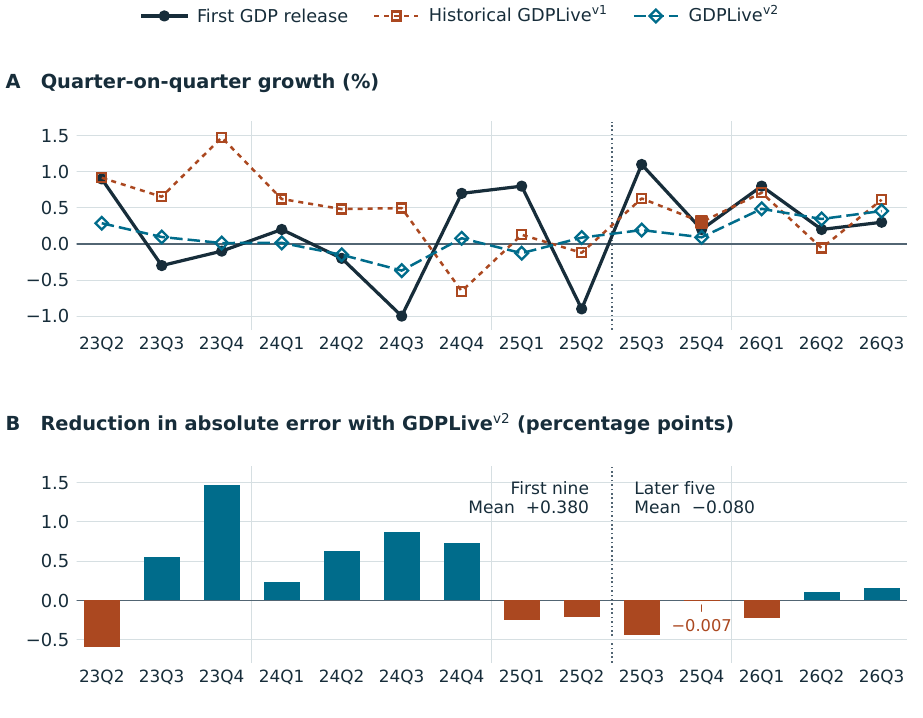}
  \caption{Historical \GDPFirst{}, proposed \GDPSecond{} and first-release GDP}\label{fig:versions}
  \tnote{Open squares show historical forecasts indexed by the input date one day before quarter end, not by a verified publication time. The filled square shows the retrospective mean for 2025Q4, not a quarter-end forecast. Diamonds show \GDPSecond{}. Positive bars favour \GDPSecond{}. The dotted line separates the first nine quarters from the final five. Both panels include this substitution. Table~\ref{tab:oldnew} also reports results at matched deadlines.}
\end{figure}

To remove differences in the target sample, we restricted the comparison to 13 quarter ends with both forecasts. \GDPSecond{} reduced MAE by 0.233 pp and was closer in eight quarters, with a leave-one-out gain of 0.131 to 0.302 pp after omitting any single quarter. To show where that improvement arose, Figure~\ref{fig:versions} separates the first nine quarters used in development from the five later quarters. With the 2025Q4 retrospective mean substituted, MAEs over 14 quarters were 0.656 pp for \GDPFirst{} and 0.440 pp for \GDPSecond{}.

Among the 13 matched forecasts, the three largest reductions in absolute error were 1.462 pp in 2023Q4, 0.866 pp in 2024Q3 and 0.733 pp in 2024Q4. In 2024Q4, for example, \GDPFirst{} predicted a fall of 0.655\% and GDP rose 0.7\%. By staying close to zero, \GDPSecond{} reduced the miss while capturing little of the rebound. The three improvements together slightly exceeded the net gain, leaving \GDPFirst{} closer by 0.003 pp on average across the other ten quarters.

\clearpage\begingroup\linespread{1.01}\selectfont
\subsection{How much of the gain came from the regression?}
{\renewcommand{\arraystretch}{1.00}\exhibit{oldnew}{Proposed \GDPSecond{} versus historical forecasts and simpler models}{lrrrrrrr}{& & \multicolumn{2}{c}{Reference (pp)} & \multicolumn{2}{c}{\GDPSecond{} (pp)} & & \\\cmidrule(lr){3-4}\cmidrule(lr){5-6}Reference & $n$ & MAE $\downarrow$ & RMSE $\downarrow$ & MAE $\downarrow$ & RMSE $\downarrow$ & Gain $\uparrow$ & Wins}{Gain (pp) is reference MAE less \GDPSecond{} MAE. Wins count smaller \GDPSecond{} errors. Bold marks the full and later matched gains. The paired 95\% block interval for the 13-quarter gain, \MatchedBand{} pp, includes zero (Table~\ref{tab:rankpairs}). Panel B starts with weighted ridge and a penalised intercept. Stars substitute the retrospective mean only for 2025Q4. The final row uses means throughout.}{%
\multicolumn{8}{@{}l}{\itshape A. Historical \GDPFirst{} at matched cutoffs}\\
All matched quarters & 13 & 0.698 & 0.857 & 0.465 & 0.567 & \focus{+0.233} & 8\\
Through 2025Q2 & 9 & 0.883 & 1.009 & 0.503 & 0.597 & $+0.380$ & 6\\
After 2025Q2 & 4 & 0.283 & 0.313 & 0.381 & 0.492 & \focus{−0.098} & 2\\
\addlinespace[4pt]
\multicolumn{8}{@{}l}{\itshape B. Components of \GDPSecond{} on the same 13 targets}\\
Ridge with intercept & 13 & 0.488 & 0.584 & 0.465 & 0.567 & $+0.023$ & 6\\
Recent-error correction & 13 & 0.472 & 0.585 & 0.465 & 0.567 & $+0.007$ & 8\\
Adaptive spending filter & 13 & 0.472 & 0.581 & 0.465 & 0.567 & $+0.007$ & 6\\
\addlinespace[4pt]
\multicolumn{8}{@{}l}{\itshape C. Retrospective alternatives to the historical cutoff}\\
With 2025Q4 mean$^{*}$ & 14 & 0.656 & 0.826 & 0.440 & 0.547 & $+0.216$ & 8\\
After 2025Q2$^{*}$ & 5 & 0.247 & 0.284 & 0.326 & 0.443 & $-0.080$ & 2\\
Means throughout & 14 & 0.499 & 0.646 & 0.440 & 0.547 & $+0.059$ & 6\\
}}

Of the 0.233 pp gain on 13 matches, 0.210 pp came from moving to weighted ridge with a penalised intercept, which lowered MAE from 0.698 to 0.488 pp, while the three adjustments saved a further 0.023 pp (Table~\ref{tab:oldnew}). \GDPFirst{} overpredicted by 0.260 pp on average and \GDPSecond{} underpredicted by 0.084 pp. \GDPFirst{} signalled one of the five quarterly contractions and gave two false alarms, whereas \GDPSecond{} signalled two contractions and gave one false alarm.

\subsection{Did the gain persist after 2025Q2?}
Whereas \GDPSecond{} gained 0.380 pp over the first nine quarters used in development, the five later quarters (all expansions) reversed that pattern, with \GDPFirst{} closer by 0.098 pp on the four matches and 0.080 pp including the 2025Q4 mean. In that quarter the mean (0.302\%) was 0.007 pp closer to GDP growth of 0.200\% than \GDPSecond{} (0.091\%). In 2026Q3, against \dataref{latest}{growth of 0.3\%}, \GDPSecond{} (0.456\%) beat \GDPFirst{} (0.612\%) and raw ridge (0.137\%), but simple error correction was closer (0.360\%).

\subsection{Sensitivity to the date and the payment measure}
Using retrospective means (which included later information) for all 14 quarters lowered historical MAE to 0.499 pp; even so, \GDPSecond{} had a lower MAE by 0.059 pp despite being closer just six times.

Moving both forecasts one morning earlier gave MAEs of 0.673 pp for \GDPFirst{} and 0.467 for \GDPSecond{}. Extending the comparison to the final 28 mornings of the 13 matched quarters gave 347 paired readings. With equal weight on each quarter, the MAEs were 0.718 and 0.482 pp. In a separate check, we used the \emph{Previous Quarter End} field for \GDPFirst{} on the eight quarter-end dates with such an entry. The corresponding MAEs were 0.703 and 0.590 pp, although these entries may include information received after the cutoff (Appendix~\ref{app:fields}).

\topic{A different spending measure}
An earlier transaction-count model averaged 0.424 pp against 0.503 for \GDPSecond{} through 2025Q2. Because that earlier model used a longer training history and different GDP vintages (Appendix~\ref{app:count}), Section~\ref{sec:extension} tests counts while holding the regression fixed.

\clearpage\endgroup
\subsection{Which changes accounted for the accuracy of \GDPSecond{}?}\label{sec:stages}
We compared the proposed model with simpler versions on all 14 quarter ends because none required a \GDPFirst{} forecast. Starting with equal weights, lagged GDP, spending and the missing-spending flag, we changed one feature at a time and then compared the full model directly with simple error correction (Table~\ref{tab:steps}).

{\renewcommand{\arraystretch}{1.08}\exhibit{steps}{Quarter-end errors as we added each proposed \GDPSecond{} component}{lrrrrr}{Specification & All 14 $\downarrow$ & First nine $\downarrow$ & Last five $\downarrow$ & Gain $\uparrow$ & W/L/T}{The first three numeric columns give MAE (pp). The first nine end in 2025Q2. Gain is the fall in MAE (pp) before rounding. W/L/T counts smaller, larger and equal absolute errors. Each incremental gain depends on the order of the steps and uses the preceding row as its benchmark. The adaptive filter replaced the fixed filter. Bold marks the two largest gains and the final direct contrast, whose paired 95\% block interval is \DailyBand{} pp (Appendix~\ref{app:uncertainty}).}{%
Spending ridge, no intercept & 0.514 & 0.501 & 0.538 & --- & ---\\
Downweight extremes & 0.517 & 0.519 & 0.515 & $-0.003$ & 6/8/0\\
Add penalised intercept & 0.474 & 0.521 & 0.390 & \focus{+0.043} & 10/4/0\\
\addlinespace[2.5pt]
Correct recent errors & 0.447 & 0.518 & 0.320 & \focus{+0.027} & 7/7/0\\
Fixed spending filter & 0.450 & 0.518 & 0.327 & $-0.002$ & 8/6/0\\
Adaptive spending filter & 0.447 & 0.516 & 0.324 & $+0.003$ & 7/5/2\\
Add persistence (\GDPSecond{}) & 0.440 & 0.503 & 0.326 & $+0.008$ & 7/5/2\\
\addlinespace[4pt]
\multicolumn{4}{@{}l}{\itshape Full model versus recent-error correction alone} & \focus{+0.008} & 9/5/0\\
}}

\topic{The fitted level}
In the 2023Q2 and 2026Q3 training samples, 2020Q2 and 2020Q3 together accounted for 88.4\% and 87.1\% of the sum of squared training outcomes. Even with that concentration, downweighting extremes raised MAE by 0.003 pp overall. The largest reduction came from adding the penalised constant to the weighted regression, which cut MAE by 0.126 pp across the five later expansions (helping in every one) while increasing it by 0.002 pp over the first nine quarters. Because we refitted the slopes, the difference measures the effect of allowing an intercept in this regression.

\topic{What the daily adjustments added}
Correcting recent errors saved 0.027 pp on average and helped in seven quarters. Smoothing spending adaptively then reduced MAE by less than 0.001 pp. Although the filter could adjust its weight on 340 of 392 mornings and trade activity increased the weight on new spending on 57 of them, switching from fixed to adaptive smoothing changed each quarter-end absolute error by at most 0.012 pp. Amplifying persistent readings changed 12 quarter ends, reducing MAE by 0.013 pp over the first nine and raising it by 0.003 pp over the last five.

\topic{The development criterion}
We set a minimum MAE reduction of 0.050 pp against both the unadjusted ridge regression and simple error correction in each of two periods. The full model fell short against simple correction in both periods, gaining 0.015 pp over the first nine quarters and 0.016 pp over the next four. In a separate check for 2026Q3, its error was 0.095 pp higher; because all outcomes, including 2026Q3, were already known, these comparisons were retrospective.

\takeaway[result]{Filtering and persistence together saved less than 0.01 pp}{Correcting for recent errors reduced MAE from 0.474 to 0.447 pp. The full model averaged 0.440 pp over the same 14 quarters. Its gain over correction alone was compatible with zero.}
\clearpage
\section{External forecasts against the same releases}\label{sec:institutions}
\subsection{Which forecasts were available before quarter end?}
For each source we used the latest forecast we could document for the target quarter, dated one to 90 days before quarter end, excluding ASB because we could not verify a dated series meeting these criteria. Using these records, we first compared each source with \GDPSecond{} on shared quarters and then restricted the comparison to quarters common to all forecasts.

BNZ, Westpac and Treasury identify production GDP, whereas the \dataref{bank}{Reserve Bank's MPS} and ANZ do not always specify the measure. For Westpac we used the house forecast because its GDP Nowcast charts did not consistently report numbers for the target (Appendix~\ref{app:fields}). For Kiwi-GDP we used the last eligible entry in a later workbook. Those workbook dates, however, cannot establish when users saw each forecast.

\begin{figure}[!htbp]
  \centering
  \includegraphics[width=.942\linewidth]{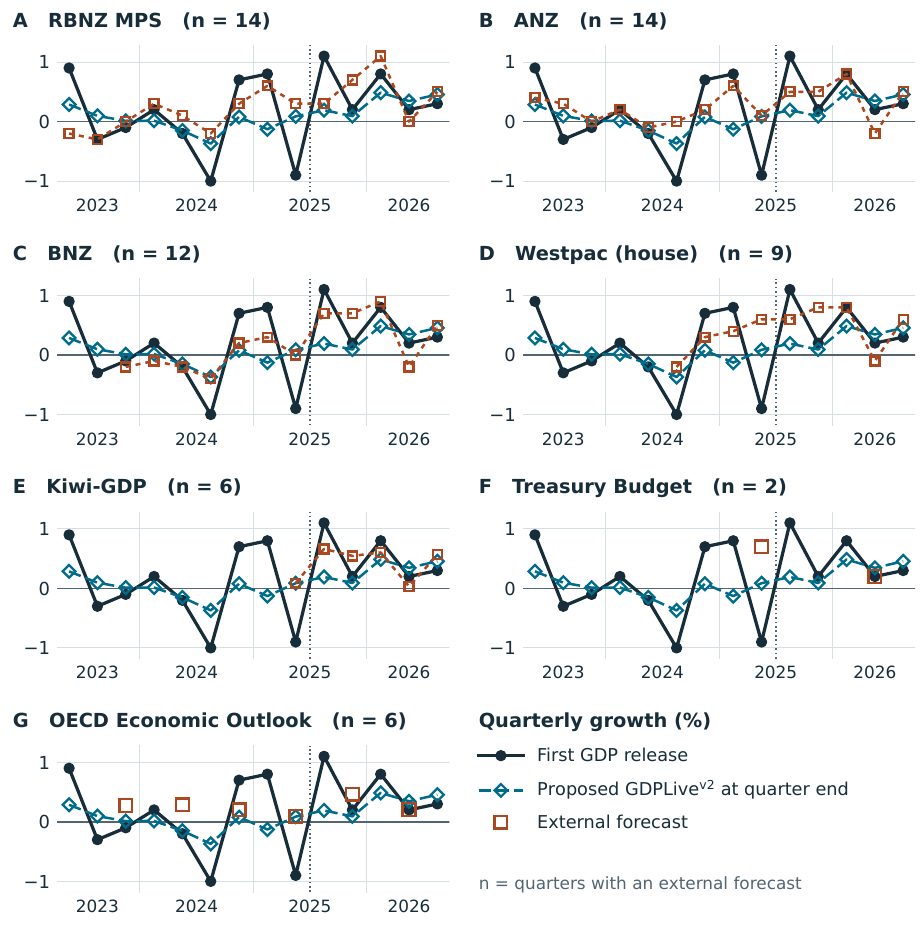}
  \caption{First-release GDP, proposed \GDPSecond{} and external forecasts, 2023Q2--2026Q3}\label{fig:outside}
  \tnote{All panels show quarterly growth in percent. Squares mark the earlier forecasts. Only these quarters entered each comparison. The dotted line follows 2025Q2. Panel G shows growth implied by six OECD \emph{Economic Outlook} editions published 27--59 days before quarter end (Table~\ref{tab:outlook}). We evaluated \GDPSecond{} at quarter end.}
\end{figure}

\clearpage
\subsection{How often did a quarter-end update improve on an earlier forecast?}
{\tighttable \exhibit{external}{Domestic forecasts and proposed \GDPSecond{} on matched quarters}{lrrrrrrrrr}{& & & \multicolumn{2}{c}{External (pp) $\downarrow$} & \multicolumn{2}{c}{\GDPSecond{} (pp) $\downarrow$} & & & \\\cmidrule(lr){4-5}\cmidrule(lr){6-7}Reference & $n$ & Days & MAE & RMSE & MAE & RMSE & Gain $\uparrow$ & Wins & Omission range}{Days run from the issue or workbook entry to quarter end. Gain is external MAE less \GDPSecond{} MAE (pp). Wins count smaller \GDPSecond{} errors. The range drops one target at a time from the gain calculation and measures sensitivity. Table~\ref{tab:rankpairs} gives paired tests. Westpac ties at displayed precision. Treasury illustrates two cases only. Targets overlap across rows.}{%
RBNZ MPS & 14 & 28--47 & 0.443 & 0.577 & 0.440 & 0.547 & $+0.003$ & 7 & \band{-0.034}{+0.059}\\
ANZ & 14 & 1--25 & 0.393 & 0.505 & 0.440 & 0.547 & $-0.047$ & 7 & \band{-0.079}{+0.006}\\
BNZ & 12 & 1--27 & 0.375 & 0.446 & 0.429 & 0.552 & $-0.054$ & 4 & \band{-0.094}{-0.013}\\
Westpac (house) & 9 & 1--16 & 0.533 & 0.667 & 0.533 & 0.633 & 0.000 & 5 & \band{-0.064}{+0.066}\\
Kiwi-GDP & 6 & 3--5 & 0.400 & 0.487 & 0.437 & 0.571 & $-0.037$ & 4 & \band{-0.091}{+0.050}\\
\addlinespace[4pt]
Treasury Budget & 2 & 33--39 & 0.800 & 1.131 & 0.566 & 0.706 & $+0.234$ & 1 & \band{-0.145}{+0.613}\\
}}

The MPS projections were 28--47 days older but almost as accurate as \GDPSecond{} (MAE 0.443 versus 0.440 pp), with each closer seven times (Table~\ref{tab:external}). Dropping one quarter at a time moved the gain from $-0.034$ to $+0.059$ pp. This offers little reason to replace the MPS routinely, although the sample cannot establish equivalence.

ANZ was closer on average over the same 14 quarters, and BNZ led by 0.054 pp over 12 matches, retaining its lead after each single omission, whereas Westpac and \GDPSecond{} were close over nine. By contrast, \GDPSecond{} beat Kiwi-GDP four times in six yet had a higher MAE, because a few large misses outweighed more frequent wins (Figure~\ref{fig:outside}).

\subsection{How did the seven forecasts compare on common quarters?}
Because Table~\ref{tab:external} uses different quarters in different rows, requiring both GDPLive versions, the MPS, Kiwi-GDP, ANZ, BNZ and Westpac left five common quarters, only one a contraction; on those five, \GDPFirst{} had the lowest MAE (0.382 pp), against 0.502 for \GDPSecond{}.

Substituting the retrospective mean for 2025Q4 extended the comparison to six quarters from 2025Q2. MAE was 0.335 pp for \GDPFirst{}, 0.400 for Kiwi-GDP, 0.417 for ANZ and BNZ, 0.437 for \GDPSecond{} and 0.533 for Westpac and the MPS. By contrast, using retrospective means throughout put GDPLive at 0.423 pp, behind Kiwi-GDP and two banks.

Including Treasury would leave just two Budget forecasts. In 2025Q2 Treasury projected growth of 0.7\% before a 0.9\% contraction, whereas in 2026Q2 it anticipated the first estimate of 0.2\% exactly.

\subsection{What publication dates can establish}
Matching quarters still allows one forecaster more time to observe the economy. In particular, a gain at quarter end cannot show whether \GDPSecond{} would have helped the Reserve Bank at its decision deadline. While Kiwi-GDP informs that decision alongside other evidence, the MPS records the official projection. Where possible, we therefore compared forecasts on the same date (Section~\ref{sec:sameday}), and Appendix~\ref{app:count} matches MPS and BNZ dates for the earlier count model.
\clearpage
\subsection{How did the gain vary across benchmarks?}\label{sec:scorecard}
Because the apparent gain shifted sharply with the benchmark (reaching one third against historical \GDPFirst{} but just 0.003 pp against the MPS), Table~\ref{tab:scorecard} expresses each model’s error as a share of its comparator’s error. Although each pair shares the same quarters and GDP releases, benchmarks, forecast dates and error measures vary across rows.

\begin{center}
\small

\addfontfeatures{Numbers={Lining,Monospaced}}
\captionsetup{type=table}\caption{GDP forecast errors relative to each model's benchmark}\label{tab:scorecard}
\begin{minipage}{\linewidth}
\raggedright
\textbf{A}\enspace\textit{New Zealand. Proposed \GDPSecond{} against first-release production GDP, 2023Q2--2026Q3}\par
\smallskip
\begin{tabular*}{\linewidth}{@{\extracolsep{\fill}}lrrrrr@{}}
\toprule
 & \multicolumn{2}{c}{Matched forecasts} & \multicolumn{2}{c}{MAE (pp) $\downarrow$} & \\
\cmidrule(lr){2-3}\cmidrule(lr){4-5}
Comparator & $n$ & Age (days) & \GDPSecond{} & Comparator & Ratio $\downarrow$\\
\midrule
Historical \GDPFirst{} & 13 & --- & 0.465 & 0.698 & 0.67\\
Zero growth            & 14 & --- & 0.440 & 0.550 & 0.80\\
\addlinespace[4pt]
RBNZ MPS                & 14 & 28--47 & 0.440 & 0.443 & 0.99\\
ANZ                     & 14 & 1--25  & 0.440 & 0.393 & 1.12\\
BNZ                     & 12 & 1--27  & 0.429 & 0.375 & 1.14\\
Westpac (house)         &  9 & 1--16  & 0.533 & 0.533 & 1.00\\
Kiwi-GDP                &  6 & 3--5   & 0.437 & 0.400 & 1.09\\
\bottomrule
\end{tabular*}
\tnote{We scored reconstructed quarter-end forecasts against Stats NZ's first release. $n$ counts matched quarters. Age runs from issue (workbook entry for Kiwi-GDP) to quarter end. Dashes mark forecasts without a verified issue date. We used a proxy for the timing of historical \GDPFirst{} and excluded 2025Q4 from that row. The two MAEs in the Westpac (house) row coincide only after rounding. See Appendix~\ref{app:ranks} for New Zealand pairwise tests.}
\par\bigskip
\textbf{B}\enspace\textit{Published comparisons using each study's sample and GDP release}\par
\smallskip
\footnotesize
\setlength{\tabcolsep}{2.8pt}
\renewcommand{\arraystretch}{1.05}
\begin{tabular*}{\linewidth}{@{\extracolsep{\fill}}>{\raggedright\arraybackslash}p{.179\linewidth}>{\raggedright\arraybackslash}p{.135\linewidth}rrr>{\raggedright\arraybackslash}p{.133\linewidth}>{\raggedright\arraybackslash}p{.244\linewidth}@{}}
\toprule
 & & \multicolumn{2}{c}{RMSE (pp) $\downarrow$} & & \multicolumn{2}{l@{}}{Evaluation design}\\
\cmidrule(lr){3-4}\cmidrule(l){6-7}
Model (year) & Comparator & Model & Comparator & Ratio $\downarrow$ & GDP release & Sample and timing\\
\midrule
Westpac NZ model (2024) & Westpac house & 0.34 & 0.32 & 1.06 & First release & 2011--19. Exact model cutoff unverified.\\\addlinespace[4pt]
Danmarks Nationalbank DFM (2021) & Historical mean & --- & --- & $\approx$\,0.38 & Latest in study & 2020. The two forecasts had similar errors in earlier years.\\\addlinespace[4pt]
Danish payments MIDAS (2021) & Industrial production MIDAS & 0.46 & 0.47 & 0.98 & Revised, single vintage & 2016--19. Minimum RMSE in each group.\\\addlinespace[4pt]
KOF Swiss pool (2023) & Random walk & 0.91 & 1.09 & 0.84 & First release & All four quarters of 2021, one day before release. ARIMA had a lower RMSE of 0.85 pp.\\\addlinespace[4pt]
Finnish BVAR (2025) & Official flash & 0.7 & 0.5 & $\approx$\,1.40 & First regular release & 2017Q4--2023Q4. Forecast at flash release.\\
\bottomrule
\end{tabular*}
\tnote{Years indicate publication dates. We used the published Swiss ratio and estimated the Danish DFM ratio from a reported 62\% reduction. Dashes mark omitted absolute errors. We used rounded errors elsewhere. Appendix Table~\ref{tab:publishedaccuracy} gives primary sources, GDP vintages and lead times.}
\par\medskip
\textit{Reading both panels.}\enspace MAE is mean absolute error and RMSE is root mean squared error, in percentage points (pp) of quarter-on-quarter real GDP growth. The ratio is model error divided by comparator error. Lower is better ($\downarrow$). A ratio below one favours the model in that row. Ratios do not test statistical significance. We rounded errors and ratios for display.
\end{minipage}
\end{center}

\clearpage
\topic{Comparisons with historical GDPLive and zero growth}
In panel A of Table~\ref{tab:scorecard}, a ratio of 0.67 means that \GDPSecond{} incurred about two thirds of the absolute error of \GDPFirst{} over 13 matched quarters. The three largest gains accounted for the difference (Figure~\ref{fig:versions}). Against a prediction of zero growth over 14 quarters the ratio was 0.80, a saving of 0.110 pp.

\topic{The cost of a large miss}
The ratio was 0.99 against the MPS and 1.00 against Westpac after rounding, whereas ANZ and BNZ led by 0.047 and 0.054 pp on their respective samples. Different deadlines and uncertainty about the GDP measure in some projections limit what these comparisons can establish about forecasting methods.

The comparison with Kiwi-GDP illustrates how a single large miss can outweigh several small wins. \GDPSecond{} was closer in four of six quarters, yet its MAE was 0.037 pp higher. In 2025Q3, against first-reported growth of 1.10\%, \GDPSecond{} predicted 0.19\% and Kiwi-GDP 0.66\%. That single miss more than accounted for the gap.

\topic{Sensitivity of the five-quarter ranking}
The historical model performed particularly well in the five quarters common to all seven forecasts. Its MAE of 0.382 pp put it ahead of BNZ (0.400) and Kiwi-GDP (0.411). However, \GDPFirst{} beat BNZ only three times in five, and their mean difference of 0.0184 pp provides little evidence of an enduring advantage (two-sided sign-flip $p=0.6875$).

Omitting 2025Q2 put Kiwi-GDP first by MAE, whereas omitting 2026Q2 put BNZ first. Similarly, rounding every forecast to one decimal place before scoring tied \GDPFirst{} and BNZ at 0.400 pp, while moving both GDPLive readings one morning earlier while retaining the institutional forecasts raised the MAE of \GDPFirst{} to 0.418 pp and put BNZ first.

For 2025Q2, the historical estimate changed from growth of 0.155\% on the penultimate morning to a fall of 0.123\% at quarter end, against a first-reported fall of 0.9\% from Stats NZ, while the five institutional readings were three to 33 days older. Although GDPLive got the direction right, the record cannot establish an earlier warning, and across 13 matches it also signalled two contractions when GDP grew.

\topic{What the international evidence adds}
Panel B shows how rankings can shift with the benchmark, sample or GDP vintage. Westpac's house forecast edged out its New Zealand model. The Swiss model pool beat a random walk but trailed an autoregressive integrated moving average (ARIMA) model. In Denmark, payments yielded the lowest error before 2020, whereas industrial production led when the sample included the first half of 2020, although the authors selected specifications separately for each sample. In Finland the Bayesian vector autoregression and official flash estimate changed places after GDP revisions. Section~\ref{sec:rescore} tests whether GDP revisions also changed the ranking of New Zealand forecasts.

\takeaway[result]{\texorpdfstring{The forecast switched to contraction on the final morning}{The forecast switched to contraction on the final morning}}{Of the seven domestic forecasts for 2025Q2, only \GDPFirst{} signalled a contraction. A day earlier it still indicated growth. Across 13 matches it missed four of five contractions.}
\clearpage
\subsection{New Zealand projections in the OECD Economic Outlook}
The OECD \dataref{oecd}{Weekly Tracker} measures activity relative to a year earlier. To obtain quarter-on-quarter growth for New Zealand, we used real GDP volumes (GDPV) from six archived editions of the \dataref{outlook}{Economic Outlook}. With $V_{t,v}$ denoting the volume for quarter $t$ in edition $v$, implied growth is $100(V_{t,v}/V_{t-1,v}-1)$. We used the report date to approximate availability, while noting that the OECD GDP concept can differ from production GDP.

\begin{figure}[!htbp]
  \centering
  \includegraphics[width=.98\linewidth]{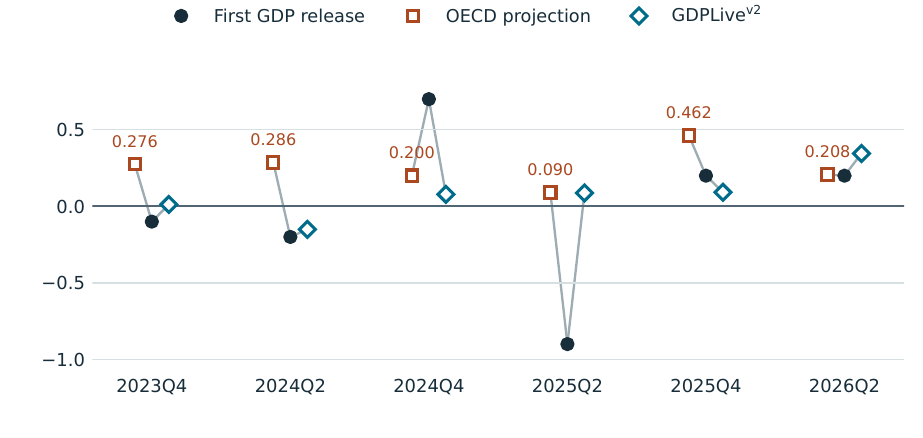}
  \caption{OECD projections, proposed \GDPSecond{} and first-release GDP growth (\%)}\label{fig:outlookplot}
  \tnote{Labels give OECD quarter-on-quarter growth. Segments join each estimate to the first release for the same target. Horizontal offsets distinguish the series. Only June and December targets with an eligible OECD edition appear. We evaluated \GDPSecond{} at quarter end.}
\end{figure}

\exhibit{outlook}{Six OECD projections and matching quarterly GDP growth rates (\%)}{rllrrrrrr}{No. & Published & Target & Days & GDP & OECD & \GDPFirst{} & \GDPSecond{} & MPS}{Days run from the edition date to quarter end. GDP is the first release. The star marks the 2025Q4 retrospective mean. We used unrounded errors for MAE. We found no comparable 2026Q3 projection issued within the preceding 90 days.}{%
114 & 2023-11-29 & 2023Q4 & 32 & $-0.100$ & 0.276 & 1.474 & 0.012 & 0.000\\
115 & 2024-05-02 & 2024Q2 & 59 & $-0.200$ & 0.286 & 0.482 & $-0.151$ & 0.100\\
116 & 2024-12-04 & 2024Q4 & 27 & 0.700 & 0.200 & $-0.655$ & 0.078 & 0.300\\
117 & 2025-06-03 & 2025Q2 & 27 & $-0.900$ & 0.090 & $-0.123$ & 0.087 & 0.300\\
118 & 2025-12-02 & 2025Q4 & 29 & 0.200 & 0.462 & 0.302$^{*}$ & 0.091 & 0.700\\
119 & 2026-06-03 & 2026Q2 & 27 & 0.200 & 0.208 & $-0.058$ & 0.345 & 0.000\\
\addlinespace[4pt]
\multicolumn{5}{@{}l}{\itshape MAE on the six targets (pp) $\downarrow$} & 0.437 & 0.791 & 0.337 & 0.450\\
}

On the six targets in Table~\ref{tab:outlook} \GDPSecond{} averaged 0.337 pp in absolute error, the OECD 0.437 and the MPS 0.450. The OECD came within 0.01 pp in 2026Q2, but both it and \GDPSecond{} missed the 2025Q2 contraction by nearly a point. \GDPFirst{} averaged 0.791 pp with the 2025Q4 substitution and 0.469 with means throughout. Excluding 2025Q4 gave 0.383 pp for \GDPSecond{}, 0.440 for the MPS, 0.472 for the OECD and 0.929 for \GDPFirst{}. The six OECD editions appeared 27--59 days before the quarter-end cutoff for \GDPSecond{}, raising the question of how the forecasts compared on the same date.

\clearpage
\subsection{Comparisons on the same calendar date}\label{sec:sameday}
We compared each external forecast with \GDPSecond{} on its issue date and again at quarter end. Only dates in the final 28 days qualified, so no MPS or Budget release fell within that window.

\exhibit{same_date}{Proposed \GDPSecond{} on external forecast dates and at quarter end}{lrrrrr}{& & & \multicolumn{2}{c}{\GDPSecond{} MAE (pp) $\downarrow$} & \\\cmidrule(lr){4-5}Source & $n$ & External MAE $\downarrow$ & Issue date & Quarter end & Gain $\uparrow$}{Gain (pp) is issue-date minus quarter-end \GDPSecond{} MAE on the same quarters. External MAE is in pp. Kiwi-GDP dates are retrospective workbook entries. The OECD dates (2024Q4, 2025Q2 and 2026Q2) all fell on the first morning of the 28-day reconstruction. Matching dates does not guarantee that forecasters had the same information.}{%
ANZ & 14 & 0.393 & 0.448 & 0.440 & $+0.008$\\
BNZ & 12 & 0.375 & 0.431 & 0.429 & $+0.002$\\
Westpac (house) & 9 & 0.533 & 0.535 & 0.533 & $+0.002$\\
Kiwi-GDP & 6 & 0.400 & 0.444 & 0.437 & $+0.007$\\
\addlinespace[4pt]
OECD Outlook & 3 & 0.499 & 0.594 & 0.585 & $+0.009$\\
}

All four domestic series had lower MAE than \GDPSecond{} on the matched dates, with Westpac holding the smallest advantage (0.533 versus 0.535 pp). Waiting until quarter end reduced the model’s MAE by just 0.002 to 0.008 pp across these comparisons (Table~\ref{tab:same_date}).

The OECD also led on the three eligible dates, even after \GDPSecond{} gained 0.009 pp by quarter end. Restricting the sample removed 2023Q4, for example, when \GDPSecond{} missed by 0.112 pp and the OECD by 0.376 pp. This helps explain the reversal relative to the six-quarter comparison.

On those three mornings the model used unfiltered spending, and the persistence adjustment could first apply on day seven. Starting six days earlier raised the model's MAE on the OECD dates from 0.594 to 0.644 pp. These dates also preceded the update to lagged GDP (Appendix~\ref{app:boundary}), so a continuously running system could behave differently.

\subsection{Why a forecast can rise as its underlying estimate falls}
The rules themselves can move a forecast between an external issue date and quarter end. In 2026Q3, for example, ANZ projected growth of 0.5\% with 12 days left, whereas \GDPSecond{} rose from 0.427\% that morning to 0.456\% at quarter end, further from the first release of 0.3\%. Yet the underlying estimate fell from 0.382\% to 0.364\% while the persistence adjustment rose from 0.045 to 0.091 pp.

Six days after the ANZ projection, a small positive reading dropped out of the seven-day window. The minimum rose, increasing the persistence adjustment even though the underlying estimate barely changed \citep{turkey}.

\takeaway[guide]{A change in the seven-day minimum}{A low reading dropped out of the seven-day window. The persistence adjustment rose by 0.048 pp while the underlying forecast moved by less than 0.001 pp.}
\clearpage
\section{How did the forecasts rank across quarters?}\label{sec:ranks}
\subsection{Average position on common quarters}
\begin{figure}[!htbp]
  \centering
  \includegraphics[width=1\linewidth]{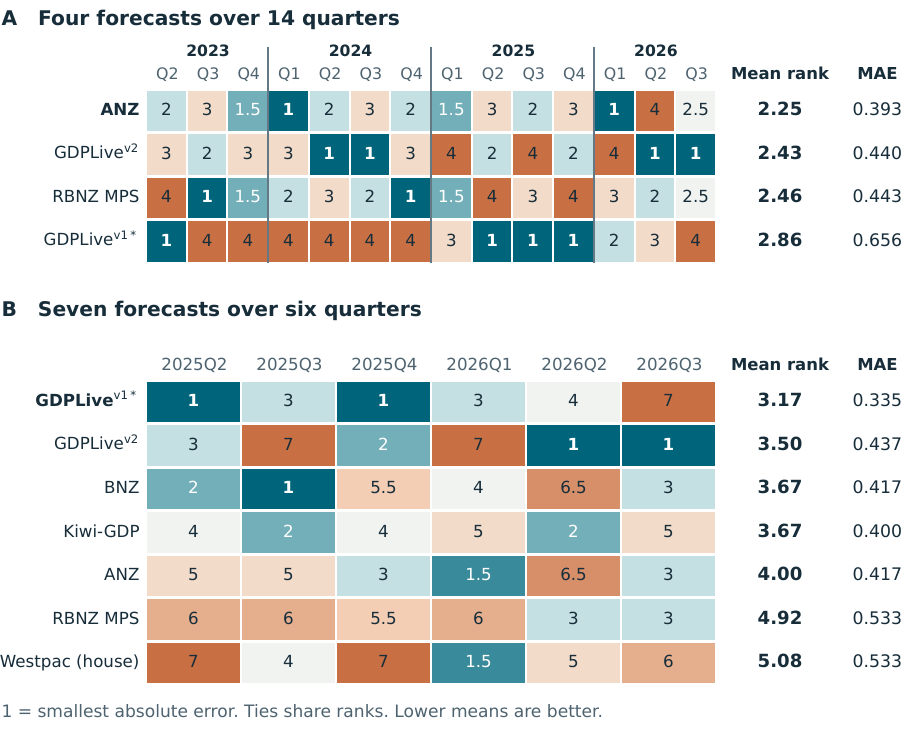}
  \caption{Quarterly ranks including the retrospective \GDPFirst{} estimate for 2025Q4}\label{fig:rankmap}
  \tnote{Teal indicates better ranks and orange worse ranks. The star marks the 2025Q4 mean used in both panels. We scored each forecast, including the reconstructed \GDPSecond{} series, against the first GDP release. MAE is in percentage points. Issue dates varied by source.}
\end{figure}

\GDPSecond{} was closer than Kiwi-GDP in four of six quarters yet had the larger average miss. To see how consistently each forecast placed near the top, we ranked absolute errors within each quarter. We assigned rank~1 to the smallest error and averaged positions for ties. Each quarter carried equal weight. Figure~\ref{fig:rankmap} pairs mean rank with MAE, which retains the size of the errors.

Among four forecasts over 14 quarters, ANZ led on both measures. \GDPSecond{} and ANZ each beat the other seven times. Both GDPLive versions finished outright first four times, but two large misses raised the MAE of \GDPFirst{}. Adding BNZ, Westpac and Kiwi-GDP left six quarters, one a contraction. With the 2025Q4 substitution, \GDPFirst{} led on both measures. \GDPSecond{} was closest twice and ranked second on average but fifth by MAE because it understated the stronger expansions.

\takeaway[guide]{Why the rankings change without 2025Q4}{The \GDPFirst{} mean for 2025Q4 used later data and ranked first that quarter. Excluding it moved \GDPSecond{} from second to fourth among the seven forecasts (Table~\ref{tab:matchedranks}).}

\clearpage
\subsection{Mean ranks on matched quarters}
ANZ had the best mean rank over 13 quarters (Table~\ref{tab:matchedranks}). On the five quarters shared by seven forecasts, BNZ led by mean rank (3.30), followed by \GDPFirst{} and Kiwi-GDP (both 3.60). \GDPFirst{} had the lowest MAE because its smaller error in the only contraction more than offset BNZ's advantage across the four expansions.

{\renewcommand{\arraystretch}{1.00}
\exhibit{matchedranks}{Mean ranks by absolute error against Stats NZ's first GDP release}{lrrr}{Forecast & 13 quarters & 5 quarters & 2 quarters\\[-1pt]
\textcolor{secondary}{Mean rank $\downarrow$} & \textcolor{secondary}{4 forecasts} & \textcolor{secondary}{7 forecasts} & \textcolor{secondary}{9 forecasts}}{Compare ranks within columns. The smallest error ranks first. Ties share ranks. Bold marks the lowest mean rank. Dashes indicate exclusion. Issue dates varied. All columns exclude 2025Q4. The $p$-values use 99,999 permutations without multiplicity adjustment. See Appendix~\ref{app:ranks} for dates and uncertainty, Table~\ref{tab:ranktests} for sensitivity checks and p.~\pageref{sec:aiuse} for AI assistance with table preparation.}{%
ANZ & \focus{2.19} & 4.20 & 7.25\\
RBNZ MPS & 2.35 & 4.80 & 6.00\\
Proposed \GDPSecond{} & 2.46 & 3.80 & \focus{3.00}\\
Historical \GDPFirst{} & 3.00 & 3.60 & 3.50\\
\addlinespace[2.5pt]
BNZ & \textcolor{secondary}{---} & \focus{3.30} & 5.25\\
Kiwi-GDP & \textcolor{secondary}{---} & 3.60 & 4.00\\
Westpac (house) & \textcolor{secondary}{---} & 4.70 & 7.50\\
\addlinespace[2.5pt]
OECD & \textcolor{secondary}{---} & \textcolor{secondary}{---} & 3.50\\
Treasury & \textcolor{secondary}{---} & \textcolor{secondary}{---} & 5.00\\
\addlinespace[4pt]
Friedman $p$-value & 0.4094 & 0.9179 & 0.7655\\
}}

The proposed \GDPSecond{} placed third in both quarters shared by all nine forecasts, giving it the best mean rank without winning either quarter. None of the three Friedman tests found a significant difference at 5\%. The short samples leave considerable uncertainty about the ordering.

\subsection{Including forecasts with shorter histories}
For each quarter we calculated the share of available rivals each forecast beat. Averaging those shares let us retain all 14 quarters (Table~\ref{tab:field}).

{\renewcommand{\arraystretch}{1.05}\tighttable \exhibit{field}{Performance against available competitors as coverage changes}{lrrrrr}{Forecast & $n$ & Competitors beaten (\%) $\uparrow$ & Sole first & First incl.\ ties & MAE $\downarrow$}{We weighted quarters equally and gave half credit for ties. First-place ties count once per participant. MAE (pp) uses each row’s own quarters from 2023Q2. The star identifies the 2025Q4 retrospective mean.}{%
BNZ & 12 & 59.9 & 3 & 4 & 0.375\\
ANZ & 14 & 56.0 & 1 & 4 & 0.393\\
Kiwi-GDP & 6 & 53.0 & 0 & 0 & 0.400\\
OECD & 6 & 52.6 & 0 & 0 & 0.437\\
RBNZ MPS & 14 & 51.6 & 1 & 4 & 0.443\\
\addlinespace[2.5pt]
\GDPSecond{} & 14 & 50.2 & 1 & 1 & 0.440\\
Treasury & 2 & 50.0 & 1 & 1 & 0.800\\
Westpac (house) & 9 & 44.2 & 0 & 2 & 0.533\\
\GDPFirst{}$^{*}$ & 14 & 35.1 & 3 & 3 & 0.656\\
}}

BNZ led on this measure, followed by ANZ. The Skillings--Mack test accounted for changing coverage and found little evidence of systematic differences ($p=0.926$, Appendix~\ref{app:ranks}).
\clearpage
\section{What the indicators added at a fixed deadline}\label{sec:indicators}
\subsection{What did daily payments add to public data?}
To isolate the contribution of each indicator, we added one source at a time, ending the training sample for the first quarter-end forecast in 2021Q4 and evaluating the models over the next 14 quarters, from 2022Q1 to 2025Q2. We refitted each specification using the same forecast deadlines, GDP releases and estimation rule (Appendix~\ref{app:original}).

The public model combined the latest first estimate of GDP growth with the most recent published monthly change in seasonally adjusted nominal retail card spending. At quarter end that change covered only the second month, so we added the next-day national spending extract, which reached into the third. Any gain may reflect timeliness, merchant coverage or both \citep{payments}. Our original GDPLive study proposed adding port records \citep{gdpl}, and \citet{fan} studied payments and road counts. Building on those precedents, we tested trade activity, traffic and NZAC after adding spending.

\exhibit{inputloss}{Quarter-end errors and MAE reductions on 14 first releases, 2022Q1--2025Q2 (pp)}{lrrrrr}{Forecast & MAE $\downarrow$ & RMSE $\downarrow$ & Median $\downarrow$ & vs public $\uparrow$ & vs payments $\uparrow$}{Median is median absolute error. Gains subtract row MAE from the indicated benchmark MAE. The paired 95\% block interval for the bold payments gain, \PaymentBand{} pp, includes zero. Omitting 2022Q3 gave \OmitShock{} pp over 13 quarters. The median paired gain was \TypicalGain{} pp across all 14 quarters. The trade rows differ only in the assumed availability of container records. The combined model used the later timestamp. Traffic and the New Zealand Activity Index (NZAC) used revised histories with a 31-day lag.}{%
Zero growth & 0.693 & 0.896 & 0.650 & $-0.054$ & ---\\
Repeat last GDP release & 1.136 & 1.467 & 0.900 & $-0.497$ & ---\\
Public model & 0.639 & 0.959 & 0.347 & --- & ---\\
\addlinespace[2.5pt]
Public + payments & 0.523 & 0.664 & 0.478 & \focus{+0.116} & ---\\
\addlinespace[4pt]
\multicolumn{6}{@{}l}{\itshape Further additions to the public model with payments}\\
Trade activity (later timestamp) & 0.802 & 1.033 & 0.605 & $-0.163$ & $-0.279$\\
Trade activity (filename date) & 0.557 & 0.662 & 0.454 & $+0.082$ & $-0.034$\\
Add heavy and light traffic & 0.588 & 0.716 & 0.542 & $+0.051$ & $-0.065$\\
Add NZAC & 0.541 & 0.675 & 0.498 & $+0.098$ & $-0.018$\\
Add trade, traffic and NZAC & 0.784 & 0.972 & 0.663 & $-0.145$ & $-0.261$\\
}

\subsection{Did other indicators improve on payments?}
Daily payments lowered MAE from 0.639 to 0.523 pp (Table~\ref{tab:inputloss}), and together payments and traffic still reduced MAE by 0.051 pp relative to public data alone. Once the model included payments, however, adding traffic raised MAE by 0.065 pp, and adding NZAC to payments raised it by 0.018 pp.

Because we could not verify when the container records arrived, we tested two timing conventions; adding trade activity raised MAE to 0.802 pp when we used the later of the filename and modification timestamps, and to 0.557 pp when we used the filename date alone. Both calculations excluded the same repaired file (Appendix~\ref{app:port}). The paired 95\% intervals for the gain over payments alone were \TradeFileBand{} and \TradeNameBand{} pp, respectively (Appendix~\ref{app:uncertainty}). Only the first interval lay entirely below zero, whereas under the filename date RMSE fell slightly, from 0.664 to 0.662 pp.

\clearpage
\subsection{How much of the payments gain came from one quarter?}
\begin{figure}[!htbp]
  \centering
  \includegraphics[width=1\linewidth]{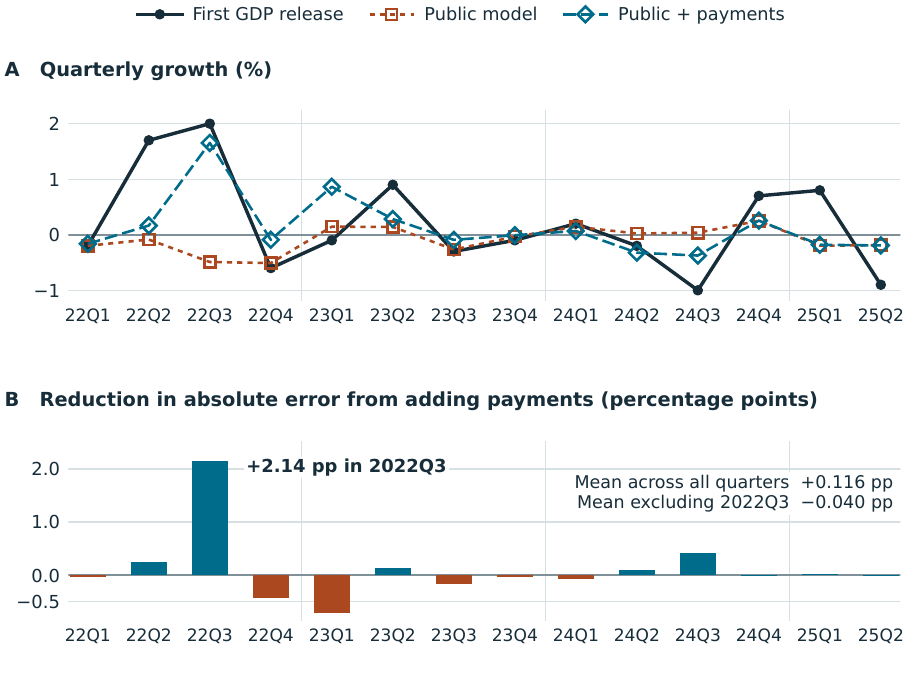}
  \caption{First GDP releases, quarter-end forecasts and the contribution of daily spending}\label{fig:payment}
  \tnote{Panel A shows quarterly growth in percent over 2022Q1--2025Q2. Each point represents one target quarter. Panel B subtracts the absolute error with payments from the absolute error of the public model. Positive bars indicate smaller errors with payments. We used unrounded forecasts for both means. The omission changed only which errors entered the average.}
\end{figure}

Adding payments reduced absolute error in eight of 14 quarters and cut the number of forecasts with the wrong sign from six to two (Figure~\ref{fig:payment}). In 2022Q3 the public model predicted a 0.49\% contraction, whereas payments moved the forecast to 1.65\% growth, close to the first release of 2.0\%, cutting absolute error by 2.14 pp in that single quarter.

The other 13 quarters together offset part of that gain. Excluding 2022Q3 from scoring while keeping the fitted forecasts fixed changed the average reduction from $+0.116$ to $-0.040$ pp. Across all 14 quarters the median reduction was 0.004 pp. The median absolute error of the payments model itself was higher, because comparing two medians need not give the median of the 14 paired differences.

The response varied across later contractions; payments pointed towards the fall in 2024Q3 yet barely changed the public forecast in 2025Q2.

\clearpage
\section{When during the quarter did payments help?}\label{sec:time}
\subsection{Five readings of each quarter}
For the same 14 quarters we compared forecasts with and without payments, then measured the contribution of the latest week. We scored on days 30, 45, 60 and 75 and at quarter end, fitting only to released GDP. To summarise performance across the window, we weighted the mean error at each pair of adjacent readings by the interval’s share of the window, giving each quarter equal weight.

{\tighttable \exhibit{schedule}{Payments at five deadlines over 14 quarters, 2022Q1--2025Q2 (pp)}{lrrrrrrr}{& \multicolumn{3}{c}{MAE $\downarrow$} & \multicolumn{2}{c}{Gain $\uparrow$} & \multicolumn{2}{c}{Paired 95\% intervals}\\\cmidrule(lr){2-4}\cmidrule(lr){5-6}\cmidrule(l){7-8}Deadline & Public & Payments & Proxy & Feed & Week & Feed & Week}{Feed gain is public MAE less payments MAE. Week gain is proxy MAE less payments MAE. The proxy replaced the last seven days with an earlier mean. The time average runs from day 30 to quarter end. We used unrounded errors for gains and circular four-quarter blocks for intervals, without adjusting for multiple deadlines (Appendix~\ref{app:uncertainty}).}{%
Day 30 & 0.801 & 0.803 & 0.802 & $-0.003$ & $-0.001$ & \band{-0.084}{+0.067} & \band{-0.012}{+0.009}\\
Day 45 & 0.698 & 0.745 & 0.756 & $-0.047$ & $+0.011$ & \band{-0.188}{+0.062} & \band{-0.015}{+0.038}\\
Day 60 & 0.671 & 0.616 & 0.679 & $+0.055$ & $+0.063$ & \band{-0.127}{+0.273} & \band{+0.011}{+0.153}\\
Day 75 & 0.734 & 0.672 & 0.672 & $+0.062$ & 0.000 & \band{-0.054}{+0.213} & \band{-0.007}{+0.005}\\
Quarter end & 0.639 & 0.523 & 0.507 & $+0.116$ & $-0.016$ & \band{-0.120}{+0.385} & \band{-0.060}{+0.025}\\
\addlinespace[4pt]
Time average & 0.705 & 0.671 & 0.687 & $+0.034$ & $+0.015$ & \band{-0.089}{+0.163} & \band{-0.003}{+0.042}\\
}}

Day 60 was the first of the five readings at which payments beat public data alone (Table~\ref{tab:schedule}), although error then rose on day 75 in both models. Over the full window, payments lowered MAE by 0.034 pp, whereas without 2022Q3 they raised it by 0.046 pp.

\subsection{How much did the latest week contribute?}
The extract normally covers the previous day's transactions. To isolate the information in the newest week, we replaced each eligible growth rate in the last seven days with the mean matched rate available a week earlier. This proxy left the fit, public inputs and available dates unchanged, whereas an actual delivery delay could also change which days were available.

The latest week saved 0.063 pp on day 60 and cost 0.016 pp at quarter end. Only on day 60 did the unadjusted interval for the gain exclude zero. Across the full window, the average gain was 0.015 pp (95\% block interval $-0.003$ to $+0.042$ pp). The quarter-end interval ran from $-0.060$ to $+0.025$ pp (Appendix~\ref{app:uncertainty}).

\subsection{How early did forecasts stay close to the release?}
For each quarter we counted days remaining at the first reading that stayed within tolerance through quarter end, recording zero if none qualified. At 0.50 pp, payments reduced the average lead from 18.6 to 15.4 days, whereas at 0.25 pp they increased it from 7.7 to 11.0 days, with only one and two quarters changing respectively. This measure can be calculated only after GDP is released.

\takeaway[result]{How often did the latest week help?}{On day 60 the observed week beat the proxy in 12 of 14 quarters. A sign test gave $p=0.013$ before adjustment and $p=0.065$ after allowing for five deadlines (Appendix~\ref{app:ranks}).}
\clearpage
\section{Did the indicator results carry over to the proposed model?}\label{sec:extension}
\subsection{A second test using the proposed regression}
Whereas the earlier experiment ended in 2025Q2 and included monthly card data from the outset, here we used the regression underlying \GDPSecond{} over 2023Q2--2026Q3, leaving out error correction, smoothing and amplification. Nine quarters overlapped the earlier experiment and informed development. The five later quarters were all expansions, and this design excluded 2022Q3.

We added four weeks of spending to lagged GDP, then tested each further input against that pair. Using an expanding sample from 2019Q1, we fitted weighted ridge with a penalised intercept, requiring four observed training values with two distinct readings for each addition. We flagged gaps and imputed the weighted mean, while requiring current values for every input in both forecasts.

{\tighttable \exhibit{effects}{MAE and gains from each additional indicator, 2023Q2--2026Q3 (pp)}{lrrrrrrr}{& & \multicolumn{2}{c}{MAE $\downarrow$} & \multicolumn{3}{c}{Gain $\uparrow$} & \\\cmidrule(lr){3-4}\cmidrule(lr){5-7}Change & $n$ & Base & With input & All & Early & Later & 95\% interval}{Gain is base minus augmented MAE before rounding. We computed full-period intervals using paired four-quarter blocks (Appendix~\ref{app:uncertainty}). Early covers nine quarters through 2025Q2. Later covers five, or four for each of the three trade rows. Both forecasts in each trade row excluded 2025Q4 as the latest records were 29 days old (limit seven). The NZAC interval includes zero (lower bound $-0.00013$ pp). We selected SEEK after examining other indicators.}{%
Add spending to lag & 14 & 0.515 & 0.474 & $+0.040$ & $+0.078$ & $-0.027$ & \band{-0.041}{+0.146}\\
\addlinespace[4pt]
\multicolumn{8}{@{}l}{\itshape Additions to lagged GDP and spending}\\
Transaction counts & 14 & 0.474 & 0.491 & $-0.017$ & $+0.008$ & $-0.061$ & \band{-0.042}{+0.005}\\
Import visits & 13 & 0.488 & 0.522 & $-0.034$ & $-0.033$ & $-0.036$ & \band{-0.069}{-0.001}\\
Export visits & 13 & 0.488 & 0.505 & $-0.017$ & $+0.002$ & $-0.058$ & \band{-0.105}{+0.072}\\
Trade activity (both) & 13 & 0.488 & 0.511 & $-0.023$ & $-0.002$ & $-0.070$ & \band{-0.124}{+0.086}\\
Public retail cards & 14 & 0.474 & 0.486 & $-0.012$ & $-0.002$ & $-0.029$ & \band{-0.027}{+0.003}\\
Filled jobs & 14 & 0.474 & 0.464 & $+0.010$ & $+0.008$ & $+0.015$ & \band{-0.008}{+0.028}\\
\addlinespace[4pt]
\multicolumn{8}{@{}l}{\itshape Additions using revised histories and assumed publication lags}\\
Heavy traffic & 14 & 0.474 & 0.472 & $+0.002$ & $+0.008$ & $-0.008$ & \band{-0.010}{+0.013}\\
NZAC & 14 & 0.474 & 0.459 & $+0.015$ & 0.000 & $+0.041$ & \band{0.000}{+0.031}\\
SEEK job ads & 14 & 0.474 & 0.443 & $+0.031$ & $-0.021$ & $+0.125$ & \band{-0.040}{+0.103}\\
}}

Spending reduced MAE by 0.040 pp overall using unrounded errors (Table~\ref{tab:effects}), saving 0.078 pp over the first nine quarters but costing 0.027 pp over the last five. By contrast, adding transaction counts to spending raised MAE by 0.017 pp.

\subsection{Trade activity and published card spending}
Adding import and export visits raised MAE by 0.023 pp on 13 matches. The 95\% interval for the gain includes zero ($[-0.124,+0.086]$ pp). For imports alone it lies just below zero, an exploratory result among several tests. Public cards likewise failed to improve on daily spending, though changing the sample and the order of entry prevents a direct estimate of the value of faster delivery.

\takeaway[result]{Two uses of trade activity}{Including both visit growth rates as predictors raised MAE from 0.488 to 0.511 pp. In \GDPSecond{}, trade activity instead helped determine how much weight to give new spending data.}

\clearpage
\subsection{How reliable were the gains from other indicators?}
\begin{figure}[!htbp]
  \centering
  \includegraphics[width=1\linewidth]{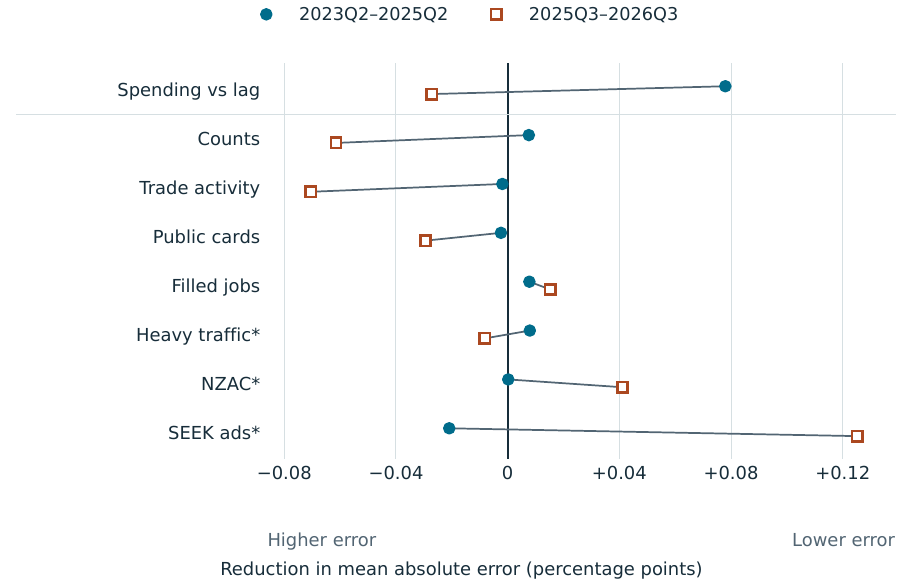}
  \caption{How the incremental value of a predictor changed between periods}\label{fig:increments}
  \tnote{Each symbol shows the average reduction in absolute error for the same eligible targets within a period. We first added daily spending to lagged GDP. In each subsequent comparison we added a predictor to that pair. Positive values favour the addition. Asterisks denote revised historical series with assumed lags. The means covered nine early and five later quarters, or four later quarters for trade activity (both directions).}
\end{figure}

Adding the three-month log change in filled jobs from dated releases saved 0.010 pp on average (Figure~\ref{fig:increments}), including a 0.061 pp reduction in the last quarter. Unlike filled jobs, the other series required assumptions about availability.

We assumed lags of 45 days for revised NZTA counts and 30 days for NZAC. Median annual growth in heavy traffic across sites saved 0.002 pp (helping in seven quarters and worsening seven), while NZAC saved 0.015 pp, with both intervals including zero. With an assumed 20-day lag, SEEK job advertisements saved 0.125 pp over the five expansions but cost 0.021 pp earlier. Because we selected this series from a later workbook after examining several candidates, its real-time value remains uncertain.

\subsection{Which measure of heavy traffic improved forecasts?}\label{sec:truck}
Annual growth can miss a recent turn in freight activity. We therefore compared two traffic measures in the full proposed \GDPSecond{}, including its daily adjustments. Adding the same NZTA measure reduced MAE from 0.440 to 0.434 pp. Using growth between successive three-month averages of ANZ's Heavy Traffic Index reduced it to 0.288 pp, improving 11 of 14 forecasts (Appendix~\ref{app:truck}).

The first nine quarters accounted for 90\% of the gain. The ANZ index covered one more month at each quarter end, and ending the calculation a month earlier raised MAE to 0.426 pp. The two measures also differ in road selection and seasonal adjustment. The comparison therefore cannot isolate the effect of timing (Section~\ref{sec:prospective}).
\clearpage
\section{How much did the GDP vintage change the result?}\label{sec:rescore}
To assess how GDP revisions affected the comparisons, we kept forecasts and dates fixed and varied only the GDP release used for scoring. Table~2 of the \dataref{nzdata}{Stats NZ revisions workbook} gives the first release, the next and the fourth subsequent release. We also used the final vintage in our sample, which allowed earlier quarters more time for revision.\footnote{Stats NZ published this vintage on 17 December 2026.}

From 2018Q3 to 2026Q2, Stats NZ revised 23 of 32 quarterly growth estimates at the next release. By the fourth subsequent release, 28 of the 29 eligible estimates had changed. The mean absolute revision, including unchanged estimates in each sample, was 0.191 pp after one release and 0.362 pp after four. Over the longer interval, the mean rose from 0.283 pp before 2020 to 0.563 pp during 2020--21 and fell back to 0.287 pp in 2022Q1--2025Q3. By the final vintage, three contractions had become expansions (2020Q4, 2022Q4 and 2023Q4), while only the first estimate was available for 2026Q3.

\exhibit{vintages}{How the scoring vintage changes measured forecast accuracy}{lrrrrr}{Comparison & $n$ & First & Next & Four later & Dec.\ 2026}{Panel A keeps forecasts and timing fixed on ten quarters with four subsequent releases. No retrospective mean enters. The bold difference is MPS MAE less \GDPSecond{} MAE, so a positive value favours \GDPSecond{}. Panel B subtracts MAE with payments from public-model MAE. The panels overlap. The last vintage remains subject to revision.}{%
\multicolumn{6}{@{}l}{\itshape A. Mean absolute error $\downarrow$ (pp), 2023Q2--2025Q3}\\
\GDPFirst{} cutoff & 10 & 0.842 & 0.972 & 0.802 & 0.752\\
\GDPSecond{} & 10 & 0.543 & 0.573 & 0.516 & 0.511\\
RBNZ MPS & 10 & 0.500 & 0.550 & 0.600 & 0.590\\
ANZ & 10 & 0.460 & 0.510 & 0.480 & 0.470\\
\addlinespace[2.5pt]
MPS less \GDPSecond{} $\uparrow$ & 10 & \focus{−0.043} & \focus{−0.023} & \focus{+0.084} & \focus{+0.079}\\
\addlinespace[4pt]
\multicolumn{6}{@{}l}{\itshape B. MAE reduction from payments $\uparrow$ (pp), 2022Q1--2025Q2}\\
All quarters & 14 & $+0.116$ & $+0.140$ & $+0.188$ & $+0.228$\\
Excluding 2022Q3 & 13 & $-0.040$ & $-0.014$ & $+0.038$ & $+0.080$\\
}

\topic{A change in ordering}
Across the ten matched quarters from 2023Q2 to 2025Q3 with four subsequent releases, the MPS led \GDPSecond{} by 0.043 pp at first release but trailed by 0.084 pp four releases later. Revising 2024Q4 growth from 0.7\% to zero favoured the 0.08\% \GDPSecond{} forecast over the 0.30\% MPS projection. That quarter and 2023Q3 explained 82\% of the shift, whereas on the other eight \GDPSecond{} led by 0.023 and 0.051 pp respectively. ANZ had the lowest MAE at all four vintages on the ten quarters, although forecast leads varied by institution.

\topic{A change in the apparent value of spending}
All 14 quarters in the earlier payments experiment qualified, and adding spending reduced MAE at every vintage, by 0.116 pp at first release and 0.188 pp four releases later. Without 2022Q3, however, the public model led at the first two releases whereas the payments model led at both later vintages. Measuring how revisions affect training would require refitting the models on different GDP histories.

\takeaway[result]{The estimated value of payments depends on the GDP vintage}{Across the 13 quarters excluding 2022Q3, payments raised MAE by 0.040 pp against first releases. Four releases later, the same comparison favoured payments by 0.038 pp.}
\clearpage
\begingroup
\linespread{1.015}\selectfont
\titlespacing*{\section}{0pt}{10pt}{5pt}
\titlespacing*{\subsection}{0pt}{8pt}{3pt}
\section{Discussion}\label{sec:discussion}
The strongest case for consulting GDPLive is to check whether an earlier projection still looks plausible. In 2025Q2, for example, the historical estimate switched from growth to contraction between its final two readings. Of the seven forecasts we compared, only \GDPFirst{} signalled a decline. The five institutional projections were three to 33 days older, and we cannot verify exactly when users saw the GDPLive update. The record therefore cannot establish who first detected the downturn (Section~\ref{sec:scorecard}).

Three apparently distinct findings hinge on that one contraction. Without 2025Q2, Kiwi-GDP took the lead from \GDPFirst{} on mean absolute error across the seven forecasts. The earlier transaction-count model also lost its quarter-end advantage over both the MPS and BNZ. Almost all the extra gain from amplifying downward revisions when filled jobs fell came from 2025Q2 (Appendix~\ref{app:count}). Because the tests share the same episode, treating them as independent would overstate the evidence for detecting downturns.

\subsection{Where the redesign helped}
A forecast can miss a rebound and still improve substantially on its predecessor. In 2024Q4, for instance, \GDPFirst{} predicted a contraction, whereas the proposed \GDPSecond{} stayed close to zero and missed most of the recovery, yet its error was much smaller. The longer record shows why less extreme forecasts warrant attention. On the 18 quarters with a usable historical reading, predicting zero growth gave a lower MAE than \GDPFirst{} (0.672 versus 0.828 pp).

On the 13 matched quarter ends, the weighted quarterly regression already accounted for 0.210 pp of the redesign's 0.233 pp gain (Table~\ref{tab:oldnew}). The three largest improvements together exceeded the net gain. At the same time, the model understated the rebounds in 2025Q3 and 2026Q1, consistent with excessive shrinkage towards zero. A weaker ridge penalty raised the 2025Q3 forecast, but at all four penalties \GDPSecond{} had lower MAE overall and higher MAE on the last four matches (Appendix~\ref{app:stress}).

A simple quarterly regression can respond every morning because new spending enters it directly. Across all 14 quarters, adding smoothing and amplification to the recent-error correction lowered MAE from 0.447 to 0.440 pp, a gain of 0.0076 pp before rounding (Table~\ref{tab:steps}). The gain over simple error correction fell short of 0.050 pp in both evaluation periods defined in Section~\ref{sec:stages}.

\subsection{Which GDP release should forecasters target?}
For a user awaiting the Stats NZ announcement, the first release defines success, whereas for an analyst reconstructing the business cycle, later estimates may be more relevant. As in the Finnish comparison by \citet{juvonen2025}, the preferred forecast depends on that choice. On ten common quarters the MPS was closer on average than \GDPSecond{} at first release, but four releases later their order reversed. Because the forecasts stayed fixed, we isolated the effect of revisions on scoring, leaving the effect of retraining on revised GDP open.

The value of daily payments depends on both the deadline and the target. Following \citet{payments}, whose targets were monthly Canadian releases, we varied the forecast date to see when spending added information; for quarterly New Zealand GDP, the latest week of spending helped on day 60 but hurt at quarter end. In the separate test against public data alone, 2022Q3 accounted for the gain, whereas across the other 13 quarters the same addition raised MAE by 0.040 pp at first release and lowered it by 0.038 pp four releases later (Table~\ref{tab:vintages}).

This benchmark covers only quarterly growth in national real production GDP. GDPLive also forecasts GDP by industry and region, estimates other macroeconomic indicators including inflation, and publishes a Taylor-rule benchmark for the Official Cash Rate \citep{launch,tracker}. Because errors across industries or regions can offset one another in the aggregate, each forecast needs a separate benchmark matched to its horizon and release date.

\clearpage
\linespread{1.075}\selectfont
\setlength{\parskip}{.4\baselineskip}
\subsection{What a traffic signal would need to add}
Annual growth across NZTA sites added little to the proposed \GDPSecond{}. By comparison, growth between successive three-month averages of ANZ's Heavy Traffic Index reduced MAE by 35\%. Moving the calculation back one month removed 91\% of the gain (Appendix~\ref{app:truck}). The latest month merits particular attention, although road selection, weighting and seasonal adjustment also differ between the two measures.

Larger revisions carry a particular risk when an analyst uses the sign of the forecast to flag a downturn. On the 14 mornings when new Truckometer issues became eligible, adding heavy traffic raised the mean absolute revision from 0.004 to 0.138 pp. In 2025Q3, for instance, the model signalled a slight contraction just as output rebounded. That large miss helps explain why RMSE rose from 0.443 to 0.520 pp in the final five quarters even as MAE fell. All five were expansions, so the later period tells us little about detecting the next downturn.

\subsection{A prospective test of the redesign and the traffic signal}\label{sec:prospective}
Reusing the same quarters for development and evaluation can overstate gains by an unknown amount. The paired 95\% interval for the MAE gain included zero for the redesign but excluded it for the addition of heavy traffic (Tables~\ref{tab:rankpairs} and~\ref{tab:truckmodels}). We held forecasts fixed in both calculations, so neither interval captured the effects of model selection or errors in reconstructing arrival dates, which could move the comparison in either direction.

We propose comparing \GDPSecond{}, the simpler error correction and operational GDPLive over 12 consecutive new quarters. The test would fix the rules, refitting schedule and fallback procedures in advance, archiving each forecast with its issue time, input vintages and model version. All 12 quarter ends, including fallbacks, would count against first releases, while earlier mornings would be scored separately. To pass, \GDPSecond{} would have to reduce MAE by at least 0.050 pp against each alternative, with both gains remaining positive after omitting any one quarter. Even 12 quarters, however, may offer limited statistical power.

A parallel experiment could test whether ANZ's Heavy Traffic Index adds information beyond a comparable measure constructed from NZTA counts. We would seasonally adjust heavy vehicle counts from a fixed panel of sites using only data available at each cutoff, then measure growth between successive three-month averages. Adding each measure separately and both together to \GDPSecond{} would allow us to compare forecast errors, missed contractions, false alarms and revision sizes at the same deadlines.

\clearpage
\linespread{1.12}\selectfont
\begingroup
\setlength{\parskip}{.58\baselineskip}
\setlength{\parindent}{0pt}
\section{Conclusion}
Eight years after its launch, GDPLive remains a credible, publicly accessible alternative to institutional forecasts of New Zealand's quarterly GDP growth. Its daily updates let users follow changes in the outlook between forecasts from the Reserve Bank and commercial banks. Historical \GDPFirst{} was competitive with these forecasts. On the five quarters common to all seven domestic forecasts, it tied Kiwi-GDP for second by mean rank behind BNZ. Its mean absolute error was the lowest of the seven, although that lead depended on a single contraction. The broader comparisons established neither a sustained accuracy advantage nor statistical equivalence.

Across the longer record of eligible quarter ends, a zero-growth forecast had a lower mean absolute error than \GDPFirst{}. The proposed \GDPSecond{} retained daily updates by using the latest card spending data in a model fitted directly to quarterly GDP growth. In retrospective tests on matched quarters, this experimental model reduced mean absolute error by about a third. The quarterly regression accounted for most of the gain. Once we corrected for recent errors, smoothing spending and amplifying persistent forecasts added little. A few quarters accounted for the overall gain, and \GDPFirst{} was closer on average in the later comparisons.

The contribution of daily spending varied with the forecast date and the GDP release used to judge accuracy. Adding heavy traffic data improved most quarter-end estimates in a separate test, although the model predicted a contraction during a rebound. A prospective test against first GDP releases would show whether the redesign improves on operational GDPLive and simple error correction. GDPLive's continuing value lies in providing a daily second opinion. A divergence from an earlier projection gives analysts a reason to revisit its assumptions while they await the official GDP figures.
\par\endgroup
\setlength{\parskip}{0pt}\par\bigskip
\phantomsection
\pdfbookmark[1]{Acknowledgements}{acknowledgements}\label{sec:aiuse}
\noindent{\large\bfseries Acknowledgements\par}
\smallskip
{\small\noindent I thank Professor Christoph Schumacher for initiating and co-leading GDPLive, for his advice and collaboration as we extended the platform, and for helping secure the stakeholder backing and resources to sustain it. I thank Peter Hwang for his continued support in maintaining the GDPLive web application. I am grateful to Massey University for helping fund the launch and for its continuing financial and institutional support. I also thank the data partners and project sponsors whose contributions over the years have made \href{https://www.gdplive.net/}{GDPLive} possible.\par}
\medskip
{\small\noindent I used generative AI tools to assist with the literature review, computational analysis, preparation of figures and tables, drafting and editing the manuscript, and checking the results. I take full responsibility for the report's findings and interpretations.\par}
\endgroup
\clearpage
\phantomsection
\pdfbookmark[1]{References}{references}
\markboth{References}{}
\begingroup
\small
\linespread{1.0}\selectfont
\setlength{\bibsep}{2.8pt}
\setlength{\bibhang}{1.5em}

\endgroup
\Needspace{10\baselineskip}
\pdfbookmark[1]{Data sources}{data}
\section*{Data sources}
\markboth{References and data sources}{}
\begingroup\small
\par\smallskip\noindent\hypertarget{data-nzdata}{\textit{New Zealand GDP and card spending.}}\enspace Stats NZ.
\href{https://www.stats.govt.nz/methods/understanding-the-pattern-of-revisions-to-gross-domestic-product-estimates-over-time/}{GDP revisions and vintage estimates}, \href{https://www.stats.govt.nz/assets/Methods/Understanding-the-pattern-of-revisions-to-gross-domestic-product-estimates-over-time/Download-data/gross-domestic-product-revisions-over-time-data-tables-17-december-2026-updates.xlsx}{17 December 2026 workbook}, Table~2, series SNEQ.SG01RSC00B01. GDP releases for \href{https://www.stats.govt.nz/information-releases/gross-domestic-product-june-2025-quarter/}{June 2025} and \hypertarget{data-latest}{\href{https://www.stats.govt.nz/information-releases/gross-domestic-product-september-2026-quarter/}{September 2026}}.
Electronic card transactions, historical release workbooks, including
\href{https://www.stats.govt.nz/information-releases/electronic-card-transactions-march-2020/}{March 2020} and
\href{https://www.stats.govt.nz/information-releases/electronic-card-transactions-june-2020/}{June 2020}.
\par\smallskip\noindent\hypertarget{data-traffic}{\textit{Traffic and private records.}}\enspace \href{https://www.nzta.govt.nz/resources/state-highway-traffic-volumes}{NZ Transport Agency Waka Kotahi}, national telemetry extracts of monthly average daily traffic by vehicle class. Daily national transaction spending, from settlement reports and historical extracts. Trade activity indicators are daily counts of import and export container visits at Auckland and Tauranga.
\par\smallskip\noindent\hypertarget{data-bank}{\textit{Reserve Bank forecasts.}}\enspace Reserve Bank of New Zealand, \href{https://www.rbnz.govt.nz/monetary-policy/monetary-policy-decisions}{Monetary policy decisions and statements}, including the \href{https://www.rbnz.govt.nz/-/media/project/sites/rbnz/files/publications/monetary-policy-statements/2025/may-0525/mps_report_may2025}{May 2025 MPS} and \href{https://www.rbnz.govt.nz/monetary-policy/monetary-policy-statement/monetary-policy-statements/2026/sep-0209/monetary-policy-statement-september-2026/web-version}{September 2026 MPS} (Table~6.1 in each). \href{https://www.rbnz.govt.nz/research-and-publications/research/our-research-and-analysis/kiwi-gdp-growth-nowcasts}{Kiwi-GDP growth nowcasts} (dashboard updated 18 December 2026) and \href{https://www.rbnz.govt.nz/-/media/project/sites/rbnz/files/statistics/econ/nowcast/nowcasttable.xlsx}{historical workbook}, sheets 2025q2 to 2026q3. Workbook dates identify the observations but cannot establish when users first had access.

\par\smallskip\noindent\textit{Banks and Treasury.}\enspace \href{https://www.anz.co.nz/content/dam/anzconz/documents/economics-and-market-research/2026/ANZ-Data-Wrap-20260918.pdf}{ANZ Weekly Data Wrap}, \href{https://www.bnz.co.nz/assets/markets/research/20260928_BNZMO.pdf}{BNZ Markets Outlook} (including \href{https://comms.bnz.co.nz/rs/326-KGQ-175/images/BNZMO_20250623.pdf}{selected issues} from December 2023 to June 2025) and \href{https://library.westpaciq.com.au/content/dam/public/westpaciq/secure/economics/documents/nz/2026/09/Weekly-Commentary_280926_report_28Sep26.pdf}{Westpac Weekly Economic Commentary}. The Treasury, \href{https://www.treasury.govt.nz/sites/default/files/2025-05/befu25-addinfo.pdf}{Budget Economic and Fiscal Update 2025}, additional information, and \href{https://www.treasury.govt.nz/sites/default/files/2026-05/befu26-suppinfo.pdf}{2026 Budget supplementary tables}.
\par\smallskip\noindent\hypertarget{data-jobs}{\textit{Employment.}}\enspace Stats NZ, \href{https://www.stats.govt.nz/information-releases/employment-indicators-april-2025/}{Employment indicators, April 2025}, and other dated monthly releases. \hypertarget{data-seek}{SEEK}, \href{https://nz.seek.com/about/news/article/employment-and-salary-data}{national job advertising index}, seasonally adjusted.

\par\smallskip\noindent\hypertarget{data-oecd}{\textit{OECD measures.}}\enspace OECD, \href{https://www.oecd.org/en/publications/oecd-economic-outlook/volume-2020/issue-2_39a88ab1-en/full-report/issue-note-1-the-oecd-weekly-tracker-of-activity-based-on-google-trends_f0706f14.html}{Weekly Tracker methodology}. \hypertarget{data-outlook}{Economic Outlook}, \href{https://www.oecd.org/en/publications/oecd-economic-outlook/volume-2023/issue-2_7a5f73ce-en.html}{November 2023}, \href{https://www.oecd.org/en/publications/2024/05/oecd-economic-outlook-volume-2024-issue-1_1046e564.html}{May 2024}, \href{https://www.oecd.org/en/publications/2024/12/oecd-economic-outlook-volume-2024-issue-2_67bb8fac.html}{December 2024}, \href{https://www.oecd.org/en/publications/oecd-economic-outlook-volume-2025-issue-1_83363382-en.html}{June 2025}, \href{https://www.oecd.org/en/publications/oecd-economic-outlook-volume-2025-issue-2_9f653ca1-en.html}{December 2025} and \href{https://www.oecd.org/en/publications/oecd-economic-outlook-volume-2026-issue-1_2d1956f0-en.html}{June 2026}. The supplement links each edition's archived GDPV series for New Zealand.
\endgroup
\clearpage
\appendix
\renewcommand{\thetable}{\thesection.\arabic{table}}
\renewcommand{\thefigure}{\thesection.\arabic{figure}}
\renewcommand{\theHtable}{app.\thesection.\arabic{table}}
\renewcommand{\theHfigure}{app.\thesection.\arabic{figure}}
\appendsection{Reconstruction and sensitivity}\label{app:methods}
\subsection{How the specification evolved}\label{app:design}
\topic{Measurement and estimation}
We tested terminal exposure, transaction counts and distributed spending lags, while a sharp revision when an old container count left the comparison window prompted us to test quarter-to-date visits. We assessed the weighting and the penalty on the intercept before introducing daily adjustments.

\topic{Initialisation}
The persistence adjustment could first apply on the seventh morning, when in 2026Q2 it accounted for almost all of that morning's 0.105 pp increase. Starting six mornings earlier reduced the change on the same date to less than 0.001 pp, while the effect at quarter end was below 0.00005 pp in all 14 quarters.

\subsection{Additional predictors in the extended panel}\label{app:extended}
For \GDPSecond{} and the additional indicator tests, we treated the record's creation date as the visit day, comparing the filename date with the local modification time and using the later timestamp to approximate availability, although neither date established actual receipt. At each cutoff we used the latest eligible version, pooling Auckland and Tauranga before matching days 364 days apart, which meant changes in the mix of ports could mimic growth because one port sufficed. On recorded days we assigned zero to an unreported direction of trade, whereas days with no records were treated as missing.

For each direction we took 100 times the log ratio of quarter-to-date sums over paired days. We required at least 85\% calendar coverage through the last observation, positive sums and a maximum age of seven days. Only the \GDPSecond{} filter also needed the value seven mornings earlier. At the 2025Q4 cutoff both series were 29 days old, a gap unrelated to the missing \GDPFirst{} forecast.

We used median annual percentage growth across at least ten matched sites for heavy traffic and annual growth for NZAC. We assumed release at 10:45 after 45 and 30 days respectively and capped age at 90 and 75 days. NZAC entered from 2020Q3, and because the morning cutoff required a lag of 31 calendar days (Appendix~\ref{app:monthly}), only February and November could qualify as second months at quarter end, while no second month qualified for heavy traffic. We used annual log growth for retail cards and three-month log changes for jobs and advertisements from dated \dataref{jobs}{employment releases} and a later \dataref{seek}{SEEK workbook} with a 20-day lag.

\subsection{Model selection and independent evaluation}
\takeaway[guide]{An independent test requires new quarters}{Several quarters used to measure accuracy also informed the choice of rules. Resampling those quarters cannot remove the effects of model selection. A prospective test would fix the rules in advance and record each forecast before the GDP release.}

\clearpage
\subsection{The original indicator regressions, 2022Q1--2025Q2}\label{app:original}
We matched horizons from 2019Q1 using only released GDP, so quarter-end fits grew from 12 to 25 observations. Each morning we used the latest unsuppressed S19S1 retail value from 80 dated releases.

For series $v$, the 28-day window ended on the cutoff date, leaving at most 27 pairs once that incomplete day was excluded. Let $J$ contain dates with positive available records both that day and 364 days earlier. The predictor is $100|J|^{-1}\sum_{a\in J}\log(v_a/v_{a-364})$, matching weekdays. We required 14 pairs for national nominal spending and five per direction for container visits at Auckland and Tauranga. For daily national spending, archived file timestamps served as proxies for availability. All 14 quarter ends included spending through the previous day, and records restored from bulk extracts entered only when the archive indicated eligibility, although spending can still reflect price and coverage changes.

We replaced missing predictors with training means, divided each column by its training root mean square and clipped to $[-3,3]$. Empty columns contributed zero, and we treated the current row identically. For design matrix $X$, $n$ released observations and target vector $y$, the original indicator models used the no-intercept estimate $\hat\beta=(X^\prime X+nI)^{-1}X^\prime y$. We trained on first releases, whereas the earlier count model followed a different vintage convention in Appendix~\ref{app:count}.

\subsection{Paired uncertainty intervals}\label{app:uncertainty}
We enumerated $14^4$ draws of four circular four-quarter blocks of paired loss differences with replacement, retaining 14 positions per draw. The 2.5th and 97.5th percentiles of the mean gain from payments were $-0.120$ and $+0.385$ pp. For the observed week against its proxy they were $[-0.003,+0.042]$ pp for the time average and $[-0.060,+0.025]$ pp at quarter end. For trade activity in Section~\ref{sec:extension} and the 13 matched GDPLive forecasts, we kept 14 calendar positions and omitted missing pairs within draws. Table~\ref{tab:rankpairs} reports intervals for at least 12 pairs, enough for three blocks. For BNZ we used 12 consecutive quarters and all $12^3$ draws, omitting intervals for shorter series. These descriptive intervals hold forecasts fixed, omit uncertainty from selection, input reconstruction and refitting, and are unadjusted for multiple comparisons.

\subsection{Reporting dates for the original trade indicators}\label{app:port}
We counted daily import and export container visits at Auckland and Tauranga, excluding domestic movements and requiring both ports to report each direction. Imports fell short of the minimum in 2022Q2 and 2022Q3, exports in 2022Q2. All 2,373 filenames carried a date three days after the visit, whereas for 589 reports the later timestamp fell more than seven days after the visit. Both calculations used the same visit counts and excluded one file repaired after the study window.\footnote{The visit was on 20 April 2023. The file dated 23 April 2023 was modified on 16 December 2026.} Neither timestamp established when the files arrived.

Using the filename date in place of the later timestamp for both past and current records reduced MAE from 0.802 to 0.557 pp. In 2023Q2, changing current inputs alone moved the forecast from 2.04\% to 2.02\%, while changing training history alone brought it to 1.29\%, compared with a first GDP release of 0.9\%.

\takeaway[guide]{Reporting dates affect the fitted model}{Changing only past report dates reduced MAE from 0.802 to 0.651~pp. Revising only the current quarter’s dates reduced it to 0.766~pp.}

\clearpage
\subsection{Road traffic and the activity index}\label{app:monthly}
For heavy and light traffic we used \dataref{traffic}{NZ Transport Agency} monthly counts at sites with positive values in the reference month and a year earlier, taking 100 times the log ratio of sums across matched sites; two quarter ends failed the 30-site minimum. For NZAC we took annual changes from one historical extract.\footnote{The NZAC extract is from May 2025.} For both series we used the latest month ending at least 31 days before the cutoff. This scenario relied on historical extracts because the release archives were incomplete.

The stand-alone counts differ from the ANZ Truckometer. ANZ distinguishes coincident heavy traffic from a potentially leading light traffic index \citep{truckometer}. NZAC already includes the two Truckometer indices and public electronic card transactions \citep{nzactech,nzac}. Overlapping information and the current-quarter horizon constrain what these results say about transport at longer leads.

\subsection{Sensitivity to the forecasting method}\label{app:lags}
Using the transformations in Appendix~\ref{app:original}, U-MIDAS applied the same no-intercept ridge with separate coefficients by window. The factor model centred the predictors (lagged GDP and retail cards in the public model) and took the first principal component. We fitted an AR(1) to adjacent scores, bounded its coefficient at $\pm0.98$ and set a floor of $10^{-6}$ on innovation and diagonal measurement variances. A scalar Kalman filter started at zero with stationary variance, propagated over gaps, and supplied the filtered state on which we regressed GDP with an intercept. Squared-error gradient boosting used 30 depth-one trees, learning rate 0.05, minimum leaf size three and seed 1812.

 An unrestricted MIDAS regression \citep{midas} with three successive 28-day spending windows reduced MAE from the public benchmark of 0.639 to 0.568 pp, though the gain reversed after deleting 2022Q3. A dynamic factor specification improved from 0.861 to 0.630 pp with payments, surviving each single deletion but starting from a weaker public forecast. Boosting improved from 0.984 to 0.871 pp, and the equal average of the four methods improved from 0.738 to 0.604 pp. Because these checks used the same 14 outcomes, their agreement in direction cannot supply independent confirmation.

\subsection{How we replaced the final week}
We first calculated mean matched payment growth at the cutoff seven days earlier. In the current window we retained eligible pairs and replaced only values from the most recent seven completed days. This preserved the observed pattern of missing days, which a user with a genuinely delayed feed might have had to predict. The effect is conditional on that pattern.

\subsection{Why the scoring periods differed}
For 2022Q1 the public model used 11 published outcomes from 2019Q1 to 2021Q3 on days 30, 45, 60 and 75. By quarter end, the 2021Q4 release brought the total to 12. Whereas the original indicator experiment ended in 2025Q2, the second used the predictor definitions of \GDPSecond{} and extended to 2026Q3. We reported the samples separately because the specifications differed.

\clearpage
\subsection{How much did shrinkage affect the result?}\label{app:stress}
In a post hoc sensitivity analysis, we multiplied the penalties on the intercept and slopes by $\lambda$. The intercept equals the weighted mean of the residuals calculated without the constant, divided by $1+\lambda$. We refitted the model and recomputed the correction and amplification at each penalty. The spending filter used no regression coefficients, so its input path stayed fixed. At $\lambda=1$ we reproduced all 392 daily estimates. For each penalty, we scored the quarter-end forecasts against the same 14 first releases.

{\renewcommand{\arraystretch}{1.06}
\exhibit{stress}{Quarter-end MAE by ridge penalty and updating rule (pp)}{lrrrrrr}{& \multicolumn{4}{c}{All 14 quarters, MAE $\downarrow$} & \multicolumn{2}{c}{Full rule, MAE $\downarrow$}\\\cmidrule(lr){2-5}\cmidrule(l){6-7}Penalty $\lambda$ & Raw & Corrected & Adaptive & Full rule & First nine & Last five}{Bold marks the original penalty. The raw fit included a penalised intercept. Correction, adaptive filtering and persistence followed in order. We used unrounded errors for differences. The first nine targets ended in 2025Q2.}{%
0.25 & 0.450 & 0.438 & 0.428 & 0.420 & 0.484 & 0.306\\
0.50 & 0.457 & 0.439 & 0.431 & 0.425 & 0.486 & 0.315\\
\focus{1.00} (original) & 0.474 & 0.447 & 0.447 & 0.440 & 0.503 & 0.326\\
2.00 & 0.498 & 0.464 & 0.464 & 0.461 & 0.531 & 0.335\\
}}

Reducing $\lambda$ from 1 to 0.25 lowered full-rule MAE by 0.019 pp, though the paired 95\% block interval includes zero ($-0.019$ to $+0.062$ pp, Appendix~\ref{app:uncertainty}). The 2025Q3 forecast rose from 0.192\% to 0.395\%, still short of 1.1\%. Across penalties, the mean gain from amplification ranged from 0.003 to 0.008 pp, and at no penalty did the full rule gain 0.050 pp over simple correction.

At $\lambda=1$, omitting the missing-value flag while retaining imputation changed the full model’s MAE by less than 0.0001 pp. All four gaps occurred in 2019, so this check provides little evidence about the effect of a future interruption to the feed. On the 13 matched endpoints, full-rule MAE ranged from 0.429 to 0.494 pp, and on the last four it ranged from 0.307 to 0.412, always above the historical 0.283.

\subsection{Which issue dates were sensitive to initialisation?}\label{app:boundary}
On the same targets and dates as Table~\ref{tab:same_date}, starting six mornings earlier raised issue-date MAE most on the three OECD dates (Table~\ref{tab:boundary}).

{\renewcommand{\arraystretch}{1.06}
\exhibit{boundary}{Issue-date \GDPSecond{} MAE after six extra mornings of initialisation (pp)}{lrrrrr}{Source & $n$ & Two-quarter lag & Original $\downarrow$ & Earlier start $\downarrow$ & Change}{Two-quarter lag counts dates before the previous quarter’s GDP release. Change is earlier-start MAE less original MAE. Bold marks the largest absolute change. Both apparent ties reflect rounding.}{%
ANZ & 14 & 1 & 0.448 & 0.450 & $+0.002$\\
BNZ & 12 & 3 & 0.431 & 0.433 & $+0.002$\\
Westpac (house) & 9 & 2 & 0.535 & 0.535 & 0.000\\
Kiwi-GDP & 6 & 0 & 0.444 & 0.444 & 0.000\\
\addlinespace[4pt]
OECD Outlook & 3 & 3 & 0.594 & 0.644 & \focus{+0.050}\\
}}

Each matched OECD forecast appeared 27 days before quarter end (Table~\ref{tab:outlook}). The extra history allowed filtering and persistence from the first scored morning. It could not supply the unreleased GDP lag, recreate continuous operation or recover the time of day at which an institution finalised its estimate.
\clearpage
\appendsection{National estimates and benchmark coverage}\label{app:records}
{\tighttable\renewcommand{\arraystretch}{1.15}
\exhibit{targets}{First GDP releases and national forecasts, quarterly growth (\%)}{lrrrrrrrrr}{Target & \textbf{GDP} & \GDPFirst{} & \GDPSecond{} & MPS & ANZ & BNZ & Westpac (house) & Kiwi & Budget}{Bold marks first-release production GDP. For \GDPFirst{} we used the preceding input date except for the starred retrospective mean. We reconstructed \GDPSecond{}. MPS is the official Reserve Bank projection. Kiwi is the latest earlier Kiwi-GDP workbook entry. Budget denotes Treasury. Dashes indicate no eligible record. Table~\ref{tab:outlook} gives OECD matches.}{%
2023Q2 & \focus{0.900} & 0.916 & 0.286 & $-0.200$ & 0.400 & --- & --- & --- & ---\\
2023Q3 & \focus{−0.300} & 0.653 & 0.096 & $-0.300$ & 0.300 & --- & --- & --- & ---\\
2023Q4 & \focus{−0.100} & 1.474 & 0.012 & 0.000 & 0.000 & $-0.200$ & --- & --- & ---\\
\addlinespace[4pt]
2024Q1 & \focus{0.200} & 0.622 & 0.015 & 0.300 & 0.200 & $-0.100$ & --- & --- & ---\\
2024Q2 & \focus{−0.200} & 0.482 & $-0.151$ & 0.100 & $-0.100$ & $-0.200$ & --- & --- & ---\\
2024Q3 & \focus{−1.000} & 0.496 & $-0.370$ & $-0.200$ & 0.000 & $-0.400$ & $-0.200$ & --- & ---\\
2024Q4 & \focus{0.700} & $-0.655$ & 0.078 & 0.300 & 0.200 & 0.200 & 0.300 & --- & ---\\
\addlinespace[4pt]
2025Q1 & \focus{0.800} & 0.127 & $-0.128$ & 0.600 & 0.600 & 0.300 & 0.400 & --- & ---\\
2025Q2 & \focus{−0.900} & $-0.123$ & 0.087 & 0.300 & 0.100 & 0.000 & 0.600 & 0.088 & 0.700\\
2025Q3 & \focus{1.100} & 0.630 & 0.192 & 0.300 & 0.500 & 0.700 & 0.600 & 0.664 & ---\\
2025Q4 & \focus{0.200} & 0.302$^{*}$ & 0.091 & 0.700 & 0.500 & 0.700 & 0.800 & 0.546 & ---\\
\addlinespace[4pt]
2026Q1 & \focus{0.800} & 0.709 & 0.486 & 1.100 & 0.800 & 0.900 & 0.800 & 0.604 & ---\\
2026Q2 & \focus{0.200} & $-0.058$ & 0.345 & 0.000 & $-0.200$ & $-0.200$ & $-0.100$ & 0.033 & 0.200\\
2026Q3 & \focus{0.300} & 0.612 & 0.456 & 0.500 & 0.500 & 0.500 & 0.600 & 0.565 & ---\\
}}
\subsection{What the recorded dates mean}\label{app:fields}
We averaged the archived \emph{Previous Quarter End GDP Percent Change} estimates for each of the 33 quarters and rounded each mean to three decimal places before scoring. The 66 retrospective estimates for 2025Q4 averaged 0.302\%.\footnote{The archive contains no entry dated 30 December 2025. Input dates for the mean ran from 22 January to 6 April 2026. Stats NZ first released GDP for that quarter on 19 March 2026.} Nineteen input dates fell on or after the first GDP release, while the other 47 gave a mean of 0.310\%; neither mean was available at quarter end.

Excluding input dates on or after the first release affected six of the last 14 quarters and 12 of all 33, giving MAEs of 0.500 pp and 0.985 pp respectively. Input dates alone cannot establish whether a forecast incorporated published GDP. On the 13 matched dates, the rolling growth estimate and the quarter-end forecast had similar MAEs (0.700 and 0.698 pp).

We used the latest eligible numerical forecast we could document for each quarter. For 2024Q4, we retained ANZ's last figure because the following issue placed GDP under review. For 2025Q4, Westpac published its house forecast alongside a model estimate for the preceding quarter. We used the house forecast and excluded unlabelled chart points and subsequent final estimates.

\subsection{Data availability}\label{app:availability}
The supplement provides forecasts and scoring code through 2026Q3, documents the model’s research basis and lists domestic issue dates and OECD editions. It also separates the persistence adjustment from each daily estimate. Re-estimation requires confidential inputs, and input dates cannot establish publication times.

\clearpage
\appendsection{An earlier model at publication dates}\label{app:count}
The earlier count model used transaction volumes and short-term momentum. It is distinct from both the historical system and the proposed spending-based successor, and its archive ends in 2025Q2.

{\tighttable \exhibit{comparison}{Errors of the earlier count model at issue dates and quarter ends (pp)}{lrrrrrr}{Forecast & MAE $\downarrow$ & RMSE $\downarrow$ & Median $\downarrow$ & Gain $\uparrow$ & Wins & Leave-one-out gain range}{\emph{Counts} denotes the earlier transaction-count model. Median denotes median absolute error. Gain is published MAE less row MAE, calculated before rounding. Wins count smaller absolute errors than the published forecast. The final column shows the minimum and maximum gain after omitting each target in turn. The range measures sensitivity to individual quarters.}{%
\multicolumn{7}{@{}l}{\textit{Reserve Bank MPS, 2023Q2--2025Q2, nine quarters}}\\
Published forecast & 0.467 & 0.632 & 0.300 & --- & --- & ---\\
Counts on issue date & 0.581 & 0.695 & 0.638 & $-0.114$ & 3 & $[-0.173, -0.050]$\\
Counts at quarter end & 0.424 & 0.561 & 0.474 & $+0.043$ & 5 & $[-0.020, +0.124]$\\
Zero growth & 0.567 & 0.661 & 0.700 & $-0.100$ & 3 & $[-0.150, -0.037]$\\
\addlinespace[4pt]
\multicolumn{7}{@{}l}{\textit{BNZ Markets Outlook, 2023Q4--2025Q2, seven quarters}}\\
Published forecast & 0.414 & 0.503 & 0.500 & --- & --- & ---\\
Counts on issue date & 0.461 & 0.568 & 0.635 & $-0.047$ & 3 & $[-0.082, -0.006]$\\
Counts at quarter end & 0.410 & 0.537 & 0.474 & $+0.005$ & 4 & $[-0.036, +0.056]$\\
Zero growth & 0.557 & 0.658 & 0.700 & $-0.143$ & 1 & $[-0.183, -0.100]$\\
}}

Both institutions had lower MAE on their issue dates, whereas by quarter end the count model had a small advantage. Omitting 2025Q2 reversed both rankings. Across the nine quarters from 2023Q2 to 2025Q2, MAE was 0.503 pp for \GDPSecond{} and 0.424 pp for the count model.

\subsection{How this earlier model was constructed}
Write $C_{k,d}$ for the sum of transactions over $k$ days through settlement date $d$. The model used the latest GDP lag, $x_{91,d}$ and $x_{28,d}-x_{91,d}$, where
\[
 x_{k,d}=100\left[(\log C_{k,d}-\log C_{k,d-91})
              -(\log C_{k,d-364}-\log C_{k,d-455})\right].
\]
Estimation began in 2012Q2. We matched the lead to quarter end and used the GDP vintage available at settlement, assuming an 83-day publication lag before the release calendar began. We scaled each column by its training root mean square with a floor of 0.1 and fitted ridge without an intercept, using the $nI$ penalty in Appendix~\ref{app:original}.

\subsection{Responding differently to rises and falls}\label{app:jobrule}
Let $F$ be this model at quarter end and $E$ its reading on the MPS morning. The upward adjustment was $0.5\max(F-E,0)$, and we added $0.5\min(F-E,0)$ when the latest newly available filled-jobs rate was negative and at most 62 days old. We chose these rules after seeing the outcomes.

Over 2023Q2--2025Q2, the upward adjustment lowered MAE from 0.424 to 0.395 pp, and the jobs rule lowered it further to 0.384 pp. It changed two forecasts, with 2025Q2 accounting for 98.7\% of the extra gain. Ignoring \dataref{jobs}{jobs releases} on MPS dates while retaining all nine quarters reduced the extra gain to less than 0.001 pp.
\clearpage
\begingroup\linespread{1.00}\selectfont
\titlespacing*{\subsection}{0pt}{8pt}{3pt}
\appendsection{Rank tests and forecast comparisons}\label{app:ranks}
\subsection{What the tests assume}
We ranked absolute errors at recorded precision, rounding to ten decimals to resolve ties. For $m$ available forecasts and midrank $r$, the share in Table~\ref{tab:field} is $(m-r)/(m-1)$. We used Friedman's test for complete panels and, for unequal coverage, the Skillings--Mack approach \citep{chatfield}. We summed centred ranks weighted by $\sqrt{12/(m+1)}$ and formed a quadratic statistic using the generalised inverse of their permutation covariance conditional on ties and coverage.

We permuted labels 99,999 times within quarters at fixed coverage, adding one to draws and exceedances (ties included). The tests assumed exchangeability and independent quarters, and a large $p$ does not establish equivalence.

The 13 matches in Table~\ref{tab:matchedranks} ran from 2023Q2 to 2026Q3, excluding 2025Q4. The five matches were 2025Q2, 2025Q3 and the first three quarters of 2026. Adding Treasury and the OECD left just 2025Q2 and 2026Q2. Holding the first ranking fixed and enumerating all $9!$ permutations of the second gave $p=0.7653$, close to the simulated value of $0.7655$.

\subsection{How often did \GDPSecond{} beat each alternative?}
{\tighttable \exhibit{rankpairs}{Paired MAE gains and two-sided tests against \GDPSecond{}}{lrrrrrrr}{Reference & $n$ & Wins & Gain $\uparrow$ & 95\% interval (4Q) & Sign & Flip & Flip (2Q)}{Wins count smaller \GDPSecond{} errors. Gain is reference MAE less \GDPSecond{} MAE (pp). The star substitutes the 2025Q4 retrospective mean. We used four-quarter blocks and omitted intervals below 12 pairs (Appendix~\ref{app:uncertainty}). Unadjusted $p$-values came from the exact binomial sign test excluding ties, sign flips of paired loss differences under symmetry and flips of adjacent two-quarter blocks from the first match.}{%
\GDPFirst{} & 13 & 8 & $+0.233$ & \band{-0.154}{+0.587} & 0.581 & 0.184 & 0.281\\
\GDPFirst{}$^{*}$ & 14 & 8 & $+0.216$ & \band{-0.131}{+0.580} & 0.791 & 0.184 & 0.297\\
\addlinespace[2.5pt]
ANZ & 14 & 7 & $-0.047$ & \band{-0.168}{+0.051} & 1.000 & 0.568 & 0.625\\
RBNZ MPS & 14 & 7 & $+0.003$ & \band{-0.121}{+0.107} & 1.000 & 0.971 & 0.969\\
BNZ & 12 & 4 & $-0.054$ & \band{-0.197}{+0.073} & 0.388 & 0.476 & 0.500\\
Westpac (house) & 9 & 5 & 0.000 & --- & 1.000 & 1.000 & 1.000\\
\addlinespace[2.5pt]
Kiwi-GDP & 6 & 4 & $-0.037$ & --- & 0.688 & 0.812 & 1.000\\
OECD & 6 & 4 & $+0.100$ & --- & 0.688 & 0.281 & 0.281\\
Treasury & 2 & 1 & $+0.234$ & --- & 1.000 & 1.000 & 1.000\\
}}

We tested the 13 matches separately from the 36 pairs with varying coverage, and none reached 5\% before adjustment. With $b$ nonzero block sums the two-sided floor is $2^{1-b}$; this equals 0.250, 0.0625 and 0.500 for Kiwi-GDP, Westpac (house) and Treasury respectively, and the same 0.500 floor applies to Sign and Flip for Treasury. The six OECD quarters lie in separate blocks, so both flip tests gave $18/64$. Excluding 2025Q4, \GDPSecond{} won eight of 13 against \GDPFirst{} ($p=0.581$ by sign and $0.184$ by loss difference), and the paired interval includes zero.

\clearpage
\subsection{How the choice of quarters affected the rankings}\label{app:ranksensitivity}
ANZ ranked first among the four forecasts under all three definitions of \GDPFirst{} (Table~\ref{tab:ranktests}). The seven-forecast comparison was more sensitive. With the retrospective mean for 2025Q4, \GDPFirst{} ranked first. Excluding 2025Q4 put BNZ first, while using retrospective means throughout left BNZ and \GDPSecond{} tied for first. None of the nine group tests rejected equal performance at 5\%.

{\renewcommand{\arraystretch}{1.05}\tighttable \exhibit{ranktests}{Sensitivity of mean ranks to coverage and the historical forecast}{lrlrrrr}{Panel and \GDPFirst{} series & $n$ & Leader & Best rank $\downarrow$ & \GDPSecond{} rank $\downarrow$ & $Q$ & $p$}{The four forecasts are both GDPLive versions, ANZ and the RBNZ MPS. Seven adds BNZ, Westpac and Kiwi-GDP. Nine adds the OECD and Treasury. Matched samples exclude 2025Q4. \emph{All means} denotes retrospective means throughout. Other rows use the mean only for 2025Q4 when present. The star marks a leader using this substitution. $n$ counts quarters, $Q$ is the tie-corrected Friedman statistic and $p$ is the unadjusted permutation probability for the group.}{%
Four, 2025Q4 mean & 14 & ANZ & 2.250 & 2.429 & 1.69 & 0.6501\\
Four, matched only & 13 & ANZ & 2.192 & 2.462 & 2.95 & 0.4094\\
Four, all means & 14 & ANZ & 2.179 & 2.571 & 1.20 & 0.7668\\
\addlinespace[2.5pt]
Four plus BNZ & 12 & BNZ & 2.625 & 3.083 & 2.89 & 0.5862\\
\addlinespace[2.5pt]
Seven, 2025Q4 mean & 6 & \GDPFirst{}$^{*}$ & 3.167 & 3.500 & 4.18 & 0.6775\\
Seven, matched only & 5 & BNZ & 3.300 & 3.800 & 2.21 & 0.9179\\
Seven, all means & 6 & \GDPSecond{}, BNZ & 3.500 & 3.500 & 3.74 & 0.7365\\
\addlinespace[2.5pt]
Four plus OECD & 6 & \GDPSecond{} & 2.333 & 2.333 & 1.92 & 0.7758\\
All nine & 2 & \GDPSecond{} & 3.000 & 3.000 & 5.86 & 0.7655\\
}}

\topic{Uncertainty in the rank difference}
Across the 13 matches, \GDPSecond{} improved on the mean rank of \GDPFirst{} by 0.54 places (historical minus proposed). The paired 95\% interval ran from $-0.91$ to $+1.64$ ranks and included zero. We applied the four-quarter block procedure in Appendix~\ref{app:uncertainty} to the within-quarter rank differences, keeping the 2025Q4 gap in the calendar. This descriptive interval holds the forecasts fixed and excludes uncertainty from model selection. The five- and two-quarter comparisons fell below our 12-pair minimum for block intervals.

\subsection{Other specifications and repeated testing}
\GDPSecond{} led the spending regression, recent-error correction and adaptive filter over 14 quarters (mean rank 2.29, $p=0.840$ for the group). On the nine earlier common quarters the count model ranked first among seven forecasts including \GDPSecond{}, the public and payments regressions, historical \GDPFirst{}, ANZ and the MPS ($p=0.259$). Spending with filled jobs led the five specifications using dated inputs and lagged GDP ($p=0.582$).

Three of 31 exploratory panels gave unadjusted $p<0.05$ (covering the count model at different dates versus the MPS, asymmetric updates and the original indicator models with two simple benchmarks), with a smallest Holm-adjusted probability of 0.211. The observed payments week beat its proxy on day 60 in 12 of 14 quarters, giving an unadjusted sign-test $p=0.013$. Holm correction gave $0.039$ for the three pairs on day 60 and $0.065$ for the same weekly contrast across the five deadlines. No pair survived Holm correction across 510 comparisons per test, summing $m_j(m_j-1)/2$ across 31 panels of sizes $m_j$ with repeated pairs counted separately.\par\endgroup
\clearpage
\appendsection{International GDP nowcasting systems}\label{app:systems}
The inventory covers national accounts tracking, factor models, mixed-frequency regressions and forecast combinations.\footnote{We checked this inventory in December 2026.} We prioritised active systems with dated forecasts and documented methods. We mark archives as unverified where we could not confirm public access to dated forecasts.

\begingroup
\newcommand{\inventoryentry}[4]{%
  \raisebox{\baselineskip}[0pt][0pt]{\hypertarget{system-#1}{}}%
  \hyperlink{accuracy-#1}{\textbf{#2}}\par
  \if\relax\detokenize{#3}\relax\else #3\par\fi
  \textit{#4}}
\footnotesize

\setlength{\tabcolsep}{3pt}
\renewcommand{\arraystretch}{1.04}
\noindent\begin{minipage}{\linewidth}
\captionsetup{type=table}\caption{Selected GDP nowcasting systems and related products}\label{tab:worldsystems}
\noindent\begin{tabular}{@{}>{\raggedright\arraybackslash}p{.171\textwidth}>{\raggedright\arraybackslash}p{.187\textwidth}>{\raggedright\arraybackslash}p{.374\textwidth}>{\raggedright\arraybackslash}p{.224\textwidth}@{}}
\toprule
\textbf{System} & \textbf{Target and update schedule} & \textbf{Method, inputs and missing releases} & \textbf{Public output and history}\\
\midrule
\addlinespace[3pt]\multicolumn{4}{@{}l}{\textit{Publicly reported GDP nowcasts}}\\*
\inventoryentry{gdplive}{\GDPFirst{}}{Massey University}{New Zealand} & Launched in 2018 \citep{gdpl}; public dashboard designed for daily updates. We scored national real production GDP growth against the first quarterly release. & The original ensemble combined linear-kernel ridge regression, XGBoost and LightGBM to estimate a daily GDP path. The later national system used a separate ridge ensemble to forecast quarter end (Section~\ref{sec:vone}). & \href{https://www.gdplive.net/Dashboard}{Dashboard} and \href{https://www.massey.ac.nz/about/news/new-massey-university-portal-tracks-gdp-in-real-time/}{launch account}. The archive identifies input dates but cannot verify issue times.\\\addlinespace[3.5pt]
\inventoryentry{atlanta}{GDPNow}{Atlanta Fed}{United States} & Real GDP q/q at a seasonally adjusted annual rate; BEA advance estimate. Updates on major data releases. & Bridge equations track 13 expenditure components. Factor and vector autoregression models fill unavailable monthly inputs. Components are chain-weighted; no judgemental adjustments. & \href{https://www.atlantafed.org/research-and-data/data/gdpnow}{Methods, paths and component workbook}; \href{https://alfred.stlouisfed.org/series?seid=GDPNOW}{ALFRED vintages}. Live and pre-launch histories differ.\\\addlinespace[3.5pt]
\inventoryentry{newyork}{Staff Nowcast}{New York Fed}{United States} & US real GDP quarterly growth at an annual rate; normally published Fridays. & Bayesian mixed-frequency dynamic factor model with Kalman filtering, stochastic volatility and outlier treatment. Monthly and quarterly surveys, labour, production and expenditure releases update the forecast as they arrive. & \href{https://www.newyorkfed.org/research/policy/nowcast/}{Weekly reports and paths} show release contributions and probability bands. The \href{https://www.newyorkfed.org/medialibrary/media/research/blog/2023/NYFed-Staff-Nowcast_technical-paper}{historical evaluation} used reconstructed forecasts (Table~\ref{tab:publishedaccuracy}).\\\addlinespace[3.5pt]
\inventoryentry{stlouis}{Economic News Index (ENI)}{St Louis Fed}{United States} & Quarterly US real GDP growth at an annual rate; changes when new releases enter. & Maps surprises in monthly indicators relative to market expectations to GDP growth. & \href{https://www.fedinprint.org/item/fedlrv/26012}{Method}; \href{https://fred.stlouisfed.org/series/STLENI}{FRED} and \href{https://alfred.stlouisfed.org/series?seid=STLENI}{ALFRED} distinguish final within-quarter readings and vintages.\\\addlinespace[3.5pt]
\inventoryentry{kiwi}{Kiwi-GDP}{RBNZ}{New Zealand} & Quarterly real production GDP growth. Friday updates; near-term target rolls on the GDP release. & Mixed-frequency dynamic factor model using 36 series including GDP. Monthly inputs include activity, labour, survey, public card-spending and financial indicators. The model informs the official projection \citep{bayar,kiwigdp}. & \href{https://www.rbnz.govt.nz/research-and-publications/research/our-research-and-analysis/kiwi-gdp-growth-nowcasts}{Public dashboard and dated workbook}. A later workbook cannot verify the original issue time.\\\addlinespace[3.5pt]
\inventoryentry{westpac}{Westpac GDP Nowcast}{}{New Zealand} & Quarterly GDP growth against the first print; model estimates in dated economic commentary. & Single monthly dynamic factor from 26 public monthly and quarterly hard, survey and price series. A Kalman filter handles staggered data and fills missing months before quarterly aggregation. & \href{https://library.westpaciq.com.au/content/dam/public/westpaciq/secure/economics/documents/nz/2024/12/Economic-Data_111224-GDP-Nowcast_bulletin_11Dec24.pdf}{Method}; \href{https://www.westpaciq.com.au/economics/2026/12/new-zealand-economic-commentary-18-dec-2026}{dated commentary}. Separate from the house forecasts scored here.\\\addlinespace[3.5pt]
\bottomrule
\end{tabular}
\end{minipage}\par
\clearpage
\noindent\begin{minipage}{\linewidth}
\noindent{\small\textbf{Table~\ref{tab:worldsystems}}\enspace\textit{Selected GDP nowcasting systems and related products (continued)}}\par\medskip
\noindent\begin{tabular}{@{}>{\raggedright\arraybackslash}p{.171\textwidth}>{\raggedright\arraybackslash}p{.187\textwidth}>{\raggedright\arraybackslash}p{.374\textwidth}>{\raggedright\arraybackslash}p{.224\textwidth}@{}}
\toprule
\textbf{System} & \textbf{Target and update schedule} & \textbf{Method, inputs and missing releases} & \textbf{Public output and history}\\
\midrule
\multicolumn{4}{@{}l}{\textit{Publicly reported GDP nowcasts}}\\*
\inventoryentry{westpacau}{Westpac-Now}{}{Australia} & Quarterly real GDP q/q. Published monthly in dated bulletins; model can update with incoming data. & A Kalman-filtered monthly activity factor combines conventional releases with an internal card tracker and transaction counts. Mixed-frequency regressions use available months to estimate quarterly growth; selected specifications are pooled. & \href{https://library.westpaciq.com.au/content/dam/public/westpaciq/secure/economics/documents/aus/2025/11/er20251125westpacnowcast.pdf}{Method and bootstrap bands}; \href{https://www.westpaciq.com.au/economics/2026/12/westpac-nowcast-bulletin-december-2026}{dated bulletin}. No complete issue archive verified.\\\addlinespace[3.5pt]
\inventoryentry{kof}{KOF Nowcasting Lab}{ETH Zurich}{Multi-country} & Current- and next-quarter real GDP; Switzerland, euro area and selected national economies. Daily runs. & The documented 2026 headline pool averages a mixed-frequency dynamic factor, bridge, MIDAS and unrestricted MIDAS models fitted excluding the pandemic period. Broad macroeconomic and financial predictors; published pool is mechanical. & \href{https://blognowcastinglab.wordpress.com/2026/04/29/behind-the-scenes-model-updates/}{2026 method update}; \href{https://nowcastinglab.org/assets/nowcastinglab_data_access_api-CgtH8fNE.pdf}{CSV/API guide}. Earlier model versions archived separately.\\\addlinespace[3.5pt]
\inventoryentry{mipred}{MIPred}{AIReF}{Spain} & Current-quarter volume GDP q/q and demand components. Updates follow releases. & Dynamic-factor estimates of GDP and components, reconciled with national-account relationships. Employment, industrial output, services turnover, real imports, tax-agency sales and wages, and quarterly accounts. & \href{https://www.airef.es/en/quarterly-gdp-forecast-spain/}{Forecast paths, evolution spreadsheets and quarterly closures}; \href{https://www.airef.es/en/document-center/working-papers/working-document-4-2015-integrated-model-of-short-term-prediction-of-the-spanish-economy-mipred-model/}{method}.\\\addlinespace[3.5pt]
\inventoryentry{niesr}{GDP Tracker}{NIESR}{United Kingdom} & Monthly output and quarterly GDP estimates. Normally released on the ONS monthly GDP release day. & Bottom-up aggregation of subsector projections, drawing on official activity data and surveys. The published tracker combines fixed-parameter methods with forecaster judgement. Experimental models may differ. & \href{https://niesr.ac.uk/publication-type/gdp-trackers}{Dated bulletins}; \href{https://niesr.ac.uk/publications/nowcasting-uk-gdp}{model description}.\\\addlinespace[3.5pt]
\inventoryentry{france}{GDP assessment}{Banque de France}{France} & Quarterly real GDP growth before the first INSEE release; assessment in monthly business surveys. & Combines its business survey with INSEE production and survey indicators and other timely information. The documented toolbox includes survey-based MIDAS, sectoral aggregation and a mixed-frequency factor model. & \href{https://www.banque-france.fr/en/publications-and-statistics/publications/monthly-business-survey-start-october-2026}{Dated assessment}; \href{https://www.banque-france.fr/en/publications-and-statistics/publications/mixed-frequency-factor-model-nowcasting-french-gdp}{toolbox}. The bulletin is not identified with a single model.\\\addlinespace[3.5pt]
\inventoryentry{finland}{GDP nowcast}{Bank of Finland}{Finland} & Current- and next-quarter Finnish GDP model estimates, updated with new releases. & Large Bayesian vector autoregression with nearly 50 monthly and quarterly series. Reports which incoming observations contribute to the change in the model forecast. & \href{https://www.suomenpankki.fi/en/research/forecasting-model/}{Model output, inputs and release contributions}. Distinct from the Bank's official forecast; complete issue archive not verified.\\\addlinespace[3.5pt]
\inventoryentry{danmarks}{Danmarks Nationalbank}{}{Denmark} & Danish quarterly real GDP and downturn risk. We verified weekly publication for 2020--21 only. & Two-factor mixed-frequency model combines monthly and quarterly indicators, with high-frequency models filling some late releases. Separate regime-switching model estimates turning-point probabilities. & \href{https://www.nationalbanken.dk/en/what-we-do/stable-prices-monetary-policy-and-the-danish-economy/nowcasting}{Official overview}; \href{https://www.nationalbanken.dk/media/ldcif2l0/economic-memo-nr-3-2021.pdf}{GDP method}; \href{https://www.nationalbanken.dk/media/wiwdg2oi/wp172.pdf}{turning-point model}. Not the official Statistics Denmark GDP release.\\\addlinespace[3.5pt]
\inventoryentry{urasawa}{Urasawa nowcast}{Tokyo Foundation}{Japan} & First preliminary real GDP, seasonally adjusted q/q. Normally twice monthly; up to two quarters beyond last release. & Dynamic factor model with GDP and monthly shipments, exports, jobs, services and consumption indicators. Fills selected missing official readings; a card-spending proxy was used for one input through August 2025. & \href{https://www.tkfd.or.jp/research/detail.php?id=3852}{Public dated updates, path and methods}. We could not confirm that the archive preserves every estimate as first issued.\\\addlinespace[3.5pt]
\bottomrule
\end{tabular}
\end{minipage}\par
\clearpage
\noindent\begin{minipage}{\linewidth}
\noindent{\small\textbf{Table~\ref{tab:worldsystems}}\enspace\textit{Selected GDP nowcasting systems and related products (continued)}}\par\medskip
\noindent\begin{tabular}{@{}>{\raggedright\arraybackslash}p{.171\textwidth}>{\raggedright\arraybackslash}p{.187\textwidth}>{\raggedright\arraybackslash}p{.374\textwidth}>{\raggedright\arraybackslash}p{.224\textwidth}@{}}
\toprule
\textbf{System} & \textbf{Target and update schedule} & \textbf{Method, inputs and missing releases} & \textbf{Public output and history}\\
\midrule
\multicolumn{4}{@{}l}{\textit{Publicly reported GDP nowcasts}}\\*
\inventoryentry{keio}{Keio JQGDP}{}{Japan} & Real and nominal GDP on the production side. Two estimates per quarter ahead of successive official preliminaries. & Estimates value added across 36 industries, deflating output and intermediate inputs separately; aggregates industry estimates with a translog index. & \href{https://kojin.org/jqgdp.html}{Dated estimates and reports}.\\\addlinespace[3.5pt]
\inventoryentry{peru}{Peru NowForecasting}{Independent}{Peru} & Current-quarter seasonally adjusted real GDP y/y; twice-monthly schedule. & Equal average of a monthly dynamic factor model, monthly Bayesian vector autoregression and bridge model using official sectoral activity. Displayed intervals use a revised-data pseudo-real-time evaluation. & \href{https://renatovassallo.github.io/nowcast/}{Public paths, contributions and downloads}. Not an official central-bank product.\\\addlinespace[3.5pt]
\addlinespace[3pt]\multicolumn{4}{@{}l}{\textit{Staff and commercial tools}}\\*
\inventoryentry{ecb}{GDP toolbox}{ECB staff}{Euro area} & Euro-area quarterly real growth against the first flash estimate. & Two supply-side bridge models use industrial production, services and construction; auxiliary mixed-frequency factor and autoregressive models fill missing data. Pools predictive distributions and separates data news, revisions and re-estimation. & \href{https://www.ecb.europa.eu/press/economic-bulletin/articles/2026/html/ecb.ebart202508_02~93ecd7cbc0.en.html}{Methods and biweekly operational example}; not a standalone public issue feed.\\\addlinespace[3.5pt]
\inventoryentry{england}{SC-MIDAS}{Bank of England}{United Kingdom} & First UK quarterly GDP estimate. Staff assessment across the release cycle. & Combines restricted and unrestricted MIDAS models in two stages. Relative weights shift through the quarter as ONS monthly GDP replaces earlier survey-based signals. & \href{https://www.bankofengland.co.uk/macro-technical-paper/2025/nowcasting-gdp-at-the-bank-of-england-a-staggered-combination-midas-approach}{Staff method and evaluation}; public policy projections are distinct.\\\addlinespace[3.5pt]
\inventoryentry{smart}{SMART}{Norges Bank}{Norway} & Mainland GDP. Published policy-report examples show q/q growth; model weighting targets four-quarter growth at a later vintage. & Performance-weighted combination of univariate, bridge, factor and autoregressive models using real-time releases of monthly and quarterly indicators. & \href{https://www.norges-bank.no/aktuelt/publikasjoner/Staff-Memo/20232/sm-7-2023-smart/}{Method}; \href{https://www.norges-bank.no/en/news-events/publications/Monetary-Policy-Report/2026/mpr-32026/web-report-mpr-32026}{dated policy-report examples}. Not a continuous public issue feed.\\\addlinespace[3.5pt]
\inventoryentry{nowcasting}{Now-Casting Economics}{}{Multi-country} & GDP growth (q/q and year-on-year) for the previous, current and following quarters. The provider reports release-driven updates for 34 economies. & Dynamic factors summarise staggered activity and survey releases; model interprets updates relative to expected values. & \href{https://now-casting.com/services.html}{Coverage}; \href{https://www2.now-casting.com/resources/methodology}{method}. The provider offers a commercial forecast archive.\\\addlinespace[3.5pt]
\inventoryentry{dbs}{DBS GDP Nowcasts}{}{Asia} & Quarterly real GDP growth for China, India, Indonesia and Singapore. Exact public issue schedule unverified. & Selects timely component proxies, extrapolates unreleased inputs with autoregressions, and maps smoothed standardised growth measures to GDP with regression weights. & \href{https://www.dbs.com.sg/corporate/aics/macro-analytics/gdp/}{Provider description}. Access to live outputs and complete vintages not verified.\\\addlinespace[3.5pt]
\bottomrule
\end{tabular}
\end{minipage}\par
\clearpage
\noindent\begin{minipage}{\linewidth}
\noindent{\small\textbf{Table~\ref{tab:worldsystems}}\enspace\textit{Selected GDP nowcasting systems and related products (continued)}}\par\medskip
\noindent\begin{tabular}{@{}>{\raggedright\arraybackslash}p{.171\textwidth}>{\raggedright\arraybackslash}p{.187\textwidth}>{\raggedright\arraybackslash}p{.374\textwidth}>{\raggedright\arraybackslash}p{.224\textwidth}@{}}
\toprule
\textbf{System} & \textbf{Target and update schedule} & \textbf{Method, inputs and missing releases} & \textbf{Public output and history}\\
\midrule
\multicolumn{4}{@{}l}{\textit{Staff and commercial tools}}\\*
\inventoryentry{codera}{Codera EconData}{}{South Africa} & Quarterly GDP. The original weekly public dashboard ran from May 2023 to November 2024. & Mixed-frequency dynamic factor model using a panel of real-time macroeconomic indicators. The public dashboard stopped after input series became unavailable. & \href{https://sebkrantz.github.io/Rblog/2026/01/29/releasing-dfms-1-0-fast-and-feature-rich-estimation-of-dynamic-factor-models-in-r/}{Developer account}; \href{https://www.econdata.co.za/}{commercial site}. Continuation of the public forecast stream not verified.\\\addlinespace[3.5pt]
\addlinespace[3pt]\multicolumn{4}{@{}l}{\textit{Related measurements and research}}\\*
\inventoryentry{fgv}{FGV IBRE GDP Monitor}{}{Brazil} & Monthly GDP volume and value, with rolling-quarter summaries; published monthly. & Temporally disaggregates quarterly national accounts using price and quantity indicators. Rebenchmarks estimates when official quarterly GDP arrives. & \href{https://portalibre.fgv.br/monitor-do-pib}{Dated reports and series}. A monthly measure of GDP, not a succession of forecasts for a fixed quarterly target.\\\addlinespace[3.5pt]
\inventoryentry{inegi}{INEGI IOAE}{}{Mexico} & Monthly national and sectoral activity indicators, not quarterly GDP; covers up to two unreleased months. & Partial least squares and factor modelling combine timely economic, financial and alternative indicators to estimate the official monthly activity index. & \href{https://www.inegi.org.mx/investigacion/ioae/}{Dated public estimates and intervals}; \href{https://www.inegi.org.mx/contenidos/saladeprensa/boletines/2026/ioae/IOAE2026_11.pdf}{technical notes}.\\\addlinespace[3.5pt]
\addlinespace[3pt]\multicolumn{4}{@{}l}{\textit{Proposed experimental model evaluated in this report}}\\*
\inventoryentry{candidate}{\GDPSecond{}}{This study}{New Zealand} & First release of quarterly NZ real production GDP growth. We reconstructed forecasts for the final 28 mornings of each of 14 quarters. & Weighted ridge regression on lagged GDP growth and daily spending, with a correction for recent errors and an adjustment for persistent forecasts. Container flows affected only the weight on new spending. & The model was never deployed. The supplement provides forecasts and scoring code. Re-estimation requires confidential inputs (Appendix~\ref{app:availability}).\\\addlinespace[3.5pt]
\bottomrule
\end{tabular}
\end{minipage}\par
\endgroup

\medskip\noindent GDPLive targets quarter-on-quarter growth, whereas annualised and year-on-year rates measure growth on different bases. Similarly, a dated forecast alone cannot establish which input vintages were available, and a reconstruction from historical vintages cannot establish what users saw.

The \href{https://doi.org/10.1787/6b9c7518-en}{OECD Weekly Tracker} estimates year-on-year changes in weekly activity from search data, whereas we derived the OECD quarterly projections from the Economic Outlook. \href{https://www.elibrary.imf.org/view/journals/001/2026/240/article-A001-en.xml}{IMFNow} is an open-source modelling framework. Official flash releases, such as \href{https://ec.europa.eu/eurostat/web/national-accounts/methodology/european-accounts/main-aggregates}{Eurostat's preliminary GDP estimate}, are early estimates by statistical authorities. The \href{https://www.iadb.org/en/blog/economic-analysis/how-can-latin-america-and-caribbean-take-pulse-their-economies-real-time}{Inter-American Development Bank's (IDB) 2026 survey} found operational or pilot frameworks in 19 of its 26 borrowing members, measuring institutional use, irrespective of public availability.
\clearpage
\subsection{Published benchmarks and evaluation boundaries}\label{sec:publishedaccuracy}
Table~\ref{tab:publishedaccuracy} records evidence for all 25 entries in the inventory and two closely related payments experiments. Where no comparable error measure was available, we summarised the evidence without imputing a score. MAE is mean absolute error, RMSE (also RMSFE) is root mean squared forecast error, and MSE is mean squared error. For source details and abbreviations see Appendix~\ref{app:sources}.

\begingroup
\newcommand{\inventoryentry}[4]{%
  \raisebox{\baselineskip}[0pt][0pt]{\hypertarget{accuracy-#1}{}}%
  \hyperlink{system-#1}{\textbf{#2}}\par
  \if\relax\detokenize{#3}\relax\else #3\par\fi
  \textit{#4}}
\small

\setlength{\tabcolsep}{3pt}
\renewcommand{\arraystretch}{1.04}
\noindent\begin{minipage}{\linewidth}
\captionsetup{type=table}\caption{Accuracy evidence for the systems in Table~\ref{tab:worldsystems}, plus two payments studies}\label{tab:publishedaccuracy}
\noindent\begin{tabular}{@{}>{\raggedright\arraybackslash}p{.175\textwidth}>{\raggedright\arraybackslash}p{.285\textwidth}>{\raggedright\arraybackslash}p{.505\textwidth}@{}}
\toprule
\textbf{System} & \textbf{Evaluation design and source} & \textbf{Reported accuracy and benchmark}\\
\midrule
\inventoryentry{gdplive}{\GDPFirst{}}{Massey University}{New Zealand} & This study, Tables~\ref{tab:horizon} and~\ref{tab:oldnew}; NZ first-release real production GDP q/q. & Cutoff proxy MAE \textbf{0.828} pp over 18 available quarter ends versus \textbf{0.672} for zero growth. Retrospective mean MAE \textbf{0.984} pp (33 quarters, 2018Q3--2026Q3), \textbf{0.572} excluding 2020--21; includes later inputs. The original paper reported simulations of past quarters, which we excluded from the live record \citep{gdpl}.\\\addlinespace[6pt]
\inventoryentry{candidate}{\GDPSecond{}}{This study}{New Zealand} & This study, Tables~\ref{tab:oldnew} and~\ref{tab:external}; retrospective quarter-end estimates scored against the first release of NZ production GDP growth. & 2023Q2--2026Q3: MAE \textbf{0.440}, RMSE \textbf{0.547} pp, versus zero-growth MAE \textbf{0.550}. On 13 pairs excluding the 2025Q4 substitution, MAE/RMSE \textbf{0.465/0.567} versus \GDPFirst{} \textbf{0.698/0.857}. On six Kiwi-GDP pairs, \GDPSecond{} MAE/RMSE \textbf{0.437/0.571} versus \textbf{0.400/0.487}.\\\addlinespace[6pt]
\inventoryentry{kiwi}{Kiwi-GDP}{RBNZ}{New Zealand} & \href{https://www.rbnz.govt.nz/-/media/project/sites/rbnz/files/publications/analytical-notes/2025/an_nowcasting-new-zealand-gdp-using-a-dynamic-factor-model.pdf\#page=10}{RBNZ AN2025-01, Fig. 6}; NZ real production GDP q/q, first release, 2009Q1--2024Q4. & Pseudo-real-time DFM RMSE \textbf{1.64} pp vs earlier judgement-informed MPS \textbf{0.76}; excluding 2020--22, \textbf{0.40} vs \textbf{0.33}. The DFM was read just before release. The MPS usually covered a completed quarter. Table~\ref{tab:scorecard} uses pre-end projections.\\\addlinespace[6pt]
\inventoryentry{westpac}{Westpac GDP Nowcast}{}{New Zealand} & \href{https://assets.dam.westpac.co.nz/is/content/wnzl/dist/all-of-bank/economic-reports/economic-data/Economic-Data_111224-GDP-Nowcast_bulletin.pdf\#page=5}{Gordon (2024), pp. 2--3, 5}; historical 2011--19, NZ q/q first release. & Model RMSE \textbf{0.34} pp vs published Westpac house forecasts \textbf{0.32}. Westpac usually fixes its house forecast 6--8 weeks before release. The model's exact cutoff is unverified. Our comparison used Westpac's published house forecasts.\\\addlinespace[6pt]
\inventoryentry{atlanta}{GDPNow}{Atlanta Fed}{United States} & \href{https://www.atlantafed.org/research-and-data/data/gdpnow}{Provider accuracy FAQ}; 2011Q3--2026Q3, final pre-release estimate vs BEA advance US real GDP, annualised q/q. & MAE \textbf{0.76}, RMSE \textbf{1.15} pp at annual rates. Tracking history includes pre-launch editions. \href{https://fraser.stlouisfed.org/title/working-papers-federal-reserve-bank-atlanta-8586/gdpnow-657082/fulltext}{Higgins (2014), Table 5}: stylised revised-data backtest, 2000Q1--2013Q4, RMSE \textbf{1.15} vs monthly-only \textbf{1.22} and mixed-frequency BVAR \textbf{1.73}. The Atlanta Fed does not claim superior accuracy over professional forecasts.\\\addlinespace[6pt]
\inventoryentry{newyork}{Staff Nowcast 2.0}{New York Fed}{United States} & \href{https://www.newyorkfed.org/medialibrary/media/research/blog/2023/NYFed-Staff-Nowcast_technical-paper\#page=12}{Almuzara et al. (2023), Table 2}; 2006Q2--2023Q1 reconstruction from input vintages, excluding 2020Q2--Q3 for the pooled score. & BEA advance US real GDP at annual rates: MSE \textbf{3.8}, \textbf{2.9} and \textbf{2.7} pp$^2$ two months, one month and one day before release, respectively. Last-day pre-pandemic MSE \textbf{1.3} vs legacy model \textbf{1.5}. Final MSE against the third GDP estimate was \textbf{3.5} over the shorter pooled sample.\\\addlinespace[6pt]
\bottomrule
\end{tabular}
\end{minipage}\par
\clearpage
\noindent\begin{minipage}{\linewidth}
\noindent{\small\textbf{Table~\ref{tab:publishedaccuracy}}\enspace\textit{Accuracy evidence and evaluation boundaries (continued)}}\par\medskip
\noindent\begin{tabular}{@{}>{\raggedright\arraybackslash}p{.175\textwidth}>{\raggedright\arraybackslash}p{.285\textwidth}>{\raggedright\arraybackslash}p{.505\textwidth}@{}}
\toprule
\textbf{System} & \textbf{Evaluation design and source} & \textbf{Reported accuracy and benchmark}\\
\midrule
\inventoryentry{stlouis}{Economic News Index (ENI)}{St Louis Fed}{United States} & \href{https://files.stlouisfed.org/files/htdocs/publications/review/2016/12/05/full-issue.pdf\#page=34}{Grover et al. (2016), Figs. 6--9}; 2010Q1--2015Q4 pseudo-out-of-sample; annualised US q/q, BEA advance and second releases. & Blue Chip usually had lower mean squared errors. Fixed-weight ENI was broadly comparable on median squared error for the advance print and often better on that metric for the second estimate. The study reports errors separately by release cutoff.\\\addlinespace[6pt]
\inventoryentry{westpacau}{Westpac-Now}{}{Australia} & \href{https://library.westpaciq.com.au/content/dam/public/westpaciq/secure/economics/documents/aus/2025/11/er20251125westpacnowcast.pdf\#page=3}{Bustamante (2025), p. 3}; retrospective out-of-sample quarterly real GDP q/q; scoring vintage not specified in the chart. & Approximate plotted component RMSEs: \textbf{0.37}, \textbf{0.35}, \textbf{0.35} and \textbf{0.34} pp using data through the prior quarter or through the first, second or third month of the target quarter. Rough ratios to AR(1): \textbf{1.00}, \textbf{0.94}, \textbf{0.94} and \textbf{0.92}. The chart gives no error estimate for the combined forecast.\\\addlinespace[6pt]
\inventoryentry{kof}{KOF Nowcasting Lab}{ETH Zurich}{Switzerland} & \href{https://www.research-collection.ethz.ch/server/api/core/bitstreams/fe26bc12-c781-48a9-82b8-417d1b3dba9f/content\#page=63}{Kronenberg et al. (2023), Table 13}; four 2021 quarters; archived Swiss q/q nowcasts one day before first release. & RMSFE \textbf{0.91} pp for the equal pool, \textbf{1.09} for random walk and \textbf{0.85} for ARIMA. The authors report a relative RMSFE of \textbf{0.84} against the random walk. These four quarters cannot establish current performance.\\\addlinespace[6pt]
\inventoryentry{mipred}{MIPred}{AIReF}{Spain} & \href{https://www.airef.es/wp-content/uploads/2017/09/DT_MIPred_final-1.pdf}{Cuevas et al. (2015), Section 4, Fig. 2}; 2014Q4--2015Q2, Spanish q/q volume GDP flash. & Three illustrative flash outcomes fall within the plotted bands of one forecast standard deviation either side of the estimate. The study's error table concerns GDP components; no comparable aggregate MAE or RMSE was verified.\\\addlinespace[6pt]
\inventoryentry{niesr}{GDP Tracker}{NIESR}{United Kingdom} & \href{https://www.aiece.org/files/jkm-theme/downloads/Reports\%20and\%20Presentations/2018_2Autumn/NIESR\%20GDP\%20Tracker_Kara.pdf\#page=16}{Kara (2018), slide 15}; 2016Q4--2018Q3, second month of target quarter. & Historical tracker and precursor MAE \textbf{0.19} pp versus first ONS quarterly print over eight targets. The slide gives no comparator error. \href{https://niesr.ac.uk/publications/nowcasting-uk-gdp}{NIESR Policy Paper 46 (2025)} evaluates monthly models separately from the 2018 quarterly comparison.\\\addlinespace[6pt]
\inventoryentry{france}{GDP assessment}{Banque de France}{France} & \href{https://www.banque-france.fr/system/files/2024-12/WP975_0.pdf\#page=30}{André and Bessec (2024), Table 2(a)}; 2010Q1--2023Q4 excluding 2020--21; French q/q first release; pseudo-real-time. & After surveys for months 1/2/3, RMSE was \textbf{0.179/0.174/0.172} pp for the factor model, \textbf{0.213/0.184/0.169} for MIBA and \textbf{0.186/0.173/0.166} for the equal combination. These are staff research estimates. In month 3, the combination's advantage over MIBA was statistically insignificant.\\\addlinespace[6pt]
\bottomrule
\end{tabular}
\end{minipage}\par
\clearpage
\noindent\begin{minipage}{\linewidth}
\noindent{\small\textbf{Table~\ref{tab:publishedaccuracy}}\enspace\textit{Accuracy evidence and evaluation boundaries (continued)}}\par\medskip
\noindent\begin{tabular}{@{}>{\raggedright\arraybackslash}p{.175\textwidth}>{\raggedright\arraybackslash}p{.285\textwidth}>{\raggedright\arraybackslash}p{.505\textwidth}@{}}
\toprule
\textbf{System} & \textbf{Evaluation design and source} & \textbf{Reported accuracy and benchmark}\\
\midrule
\inventoryentry{finland}{GDP nowcast}{Bank of Finland}{Finland} & \href{https://publications.bof.fi/server/api/core/bitstreams/c07b46c0-d380-422d-9d4e-775f0be69816/content\#page=15}{Juvonen and Lindblad (2025), Table 2}; stored Finnish BVAR q/q nowcasts, 2017Q4--2023Q4. & At flash date: BVAR/flash/equal average RMSE \textbf{0.7/0.5/0.4} pp vs first regular release, \textbf{0.8/1.0/0.8} vs GDP as at 14 March 2025. At quarter end BVAR error is \textbf{0.8} pp with either vintage. The preferred single forecast changes with the scoring vintage.\\\addlinespace[6pt]
\inventoryentry{danmarks}{Danmarks Nationalbank DFM}{}{Denmark} & \href{https://www.nationalbanken.dk/media/ldcif2l0/economic-memo-nr-3-2021.pdf\#page=5}{Schmith and Grenestam (2021), Charts 1--2}; out-of-sample Danish real GDP q/q, scored against latest GDP in the study. & The 2020 RMSFE was about \textbf{62\%} below a past-mean forecast; accuracy was similar without 2020. In the pre-2020 exercise the DFM's error was about \textbf{0.6} pp; the first official estimate used to predict later GDP was about \textbf{0.5}, a release-vintage comparison rather than an equal-cutoff forecast benchmark.\\\addlinespace[6pt]
\inventoryentry{urasawa}{Urasawa nowcast}{Tokyo Foundation}{Japan} & \href{https://www.tkfd.or.jp/research/detail.php?id=5006}{Urasawa (2026), first comparison figure}; final forecasts shortly before the first Japanese real GDP q/q print. & Urasawa plots the final estimates against first releases and reports that they generally compare favourably with the private consensus. We could not verify an aggregate MAE or RMSE at a common deadline.\\\addlinespace[6pt]
\inventoryentry{keio}{Keio JQGDP}{}{Japan} & \href{https://kojin.org/jqgdp.html}{Public report archive} gives dated estimates before first and second preliminary releases. & We could not verify an aggregate error estimate or a comparison with another model at the same deadline.\\\addlinespace[6pt]
\inventoryentry{peru}{Peru NowForecasting}{Independent}{Peru} & \href{https://renatovassallo.github.io/pdf/nowforecasting_methodology.pdf\#page=10}{Vassallo (2026), Table 2}; 2017Q1--2026Q3 excluding 2020--21; 31 GDP outcomes, 279 origins, real GDP y/y; latest-data expanding-window reconstruction. & Across origins RMSE \textbf{0.82} pp for the ensemble vs DFM \textbf{0.88} and random walk \textbf{1.51}. At 120/90/60/30/1 days before release, ensemble \textbf{1.16/1.10/0.76/0.45/0.34}. No combination significantly outperformed the DFM in this reconstruction using revised GDP.\\\addlinespace[6pt]
\inventoryentry{ecb}{GDP toolbox}{ECB staff}{Euro area} & \href{https://www.ecb.europa.eu/press/economic-bulletin/articles/2026/html/ecb.ebart202508_02~93ecd7cbc0.en.html}{Eraslan et al. (2025), Section 3.2, Chart 1}; 2022Q1--2025Q2, 12 biweekly origins, preliminary euro-area GDP flash. & Vintage-based MAE profiles: new models usually improve the older model, but judgement-informed staff projections have lower error overall. The ECB reports an earlier sample favouring the old model. The chart reports errors by horizon.\\\addlinespace[6pt]
\inventoryentry{england}{SC-MIDAS}{Bank of England}{United Kingdom} & \href{https://www.bankofengland.co.uk/-/media/boe/files/macro-technical-paper/2025/nowcasting-gdp-at-the-bank-of-england-a-staggered-combination-midas-approach.pdf}{Moreira (2025), Fig. 11 and Table 2}; first UK q/q release, recursive 2005Q1--2019Q4, two exceptional quarters omitted. & RMSE about \textbf{0.4/0.3/0.1} pp at 180/90/30 days before release. At 30 days, RMSE ratios are \textbf{0.34} vs DFM, \textbf{0.58} vs pooled MIDAS, and \textbf{0.98} vs bridge. These model estimates use historical vintages and a stylised release calendar. Policy projections are separate.\\\addlinespace[6pt]
\bottomrule
\end{tabular}
\end{minipage}\par
\clearpage
\noindent\begin{minipage}{\linewidth}
\noindent{\small\textbf{Table~\ref{tab:publishedaccuracy}}\enspace\textit{Accuracy evidence and evaluation boundaries (continued)}}\par\medskip
\noindent\begin{tabular}{@{}>{\raggedright\arraybackslash}p{.175\textwidth}>{\raggedright\arraybackslash}p{.285\textwidth}>{\raggedright\arraybackslash}p{.505\textwidth}@{}}
\toprule
\textbf{System} & \textbf{Evaluation design and source} & \textbf{Reported accuracy and benchmark}\\
\midrule
\inventoryentry{smart}{SMART}{Norges Bank}{Norway} & \href{https://www.norges-bank.no/aktuelt/publikasjoner/Staff-Memo/20232/sm-7-2023-smart/}{Bowe et al. (2023), Figs. 16, 21}; mainland GDP four-quarter growth in the benchmark exercise. & Staff publish RMSE profiles, mainly against the 12th GDP release, and an AR(4) first-vintage sensitivity over 2010Q2--2019Q4. We could not verify a first-release score for the quarterly growth rates in policy reports.\\\addlinespace[6pt]
\inventoryentry{nowcasting}{Now-Casting Economics}{}{Multi-country} & \href{https://now-casting.com/platform.html}{Commercial platform} describes a historical database. & We could not verify a public evaluation specifying the target, period, benchmark and forecast deadline together.\\\addlinespace[6pt]
\inventoryentry{dbs}{DBS GDP Nowcasts}{}{Asia} & \href{https://www.dbs.com.sg/corporate/aics/macro-analytics/gdp/}{Public method description}; forecast access may require registration. & No reproducible comparative MAE or RMSE series verified in the public product documentation.\\\addlinespace[6pt]
\inventoryentry{codera}{Codera EconData}{}{South Africa} & \href{https://sebkrantz.github.io/Rblog/2026/01/29/releasing-dfms-1-0-fast-and-feature-rich-estimation-of-dynamic-factor-models-in-r/}{Developer account} documents the 2023--24 public prototype and its performance displays. & The public dashboard closed in November 2024 when input series became unavailable. We could not verify comparable public scores or whether the service continued commercially.\\\addlinespace[6pt]
\inventoryentry{fgv}{FGV IBRE GDP Monitor}{}{Brazil} & \href{https://portalibre.fgv.br/sites/default/files/2020-03/metodologia-preliminar-monitor-do-pib-fgv-novembro-de-2015_0.pdf}{FGV IBRE (2015)}; Brazil monthly GDP estimates benchmarked to quarterly accounts. & We could not verify a quarterly MAE or RMSE at a fixed deadline against the same GDP vintage.\\\addlinespace[6pt]
\inventoryentry{inegi}{INEGI IOAE}{}{Mexico} & \href{https://doi.org/10.2478/jos-2022-0033}{Corona et al. (2022), Section 4.2 and Table 3}; Nov.\ 2017--Sep.\ 2020, pseudo-real-time monthly IGAE y/y. & MAE \textbf{0.80/0.86} pp for the first/second unreleased month. Omitting Google Trends yields \textbf{1.16/1.77} times these errors. The errors refer to monthly activity.\\\addlinespace[6pt]
\addlinespace[3pt]\multicolumn{3}{@{}l}{\textit{Related payments experiments}}\\*
\textbf{Danish payments MIDAS}\par\textit{Denmark} & \href{https://www.nationalbanken.dk/media/avtcprkc/dn-wp177.pdf\#page=15}{Bentsen and Gorea (2021), Tables 3 and 5}; retrospective fixed-window Danish real GDP q/q, full target quarter, single vintage. & For 2016--19 the minimum RMSE was \textbf{0.46} pp for interbank payments and \textbf{0.47} for industrial production. Reselecting within each group through 2020Q2 gives \textbf{1.79} and \textbf{1.71} pp.\\\addlinespace[6pt]
\textbf{Brazilian payments study}\par\textit{Brazil} & \href{https://www.bcb.gov.br/pec/wps/ingl/wps564.pdf\#page=25}{Gonçalves (2022), WP 564, Tables 1--2}; 2019Q3--2021Q3, nine real GDP q/q outcomes. & DFM with vs without retail payments: MAE \textbf{1.01} vs \textbf{1.46} pp just after quarter close, with full-quarter payments available, and \textbf{0.72} vs \textbf{0.92} about 15 days before publication. The study used real-time GDP and payments vintages and reconstructed the availability of other inputs.\\\addlinespace[6pt]
\bottomrule
\end{tabular}
\end{minipage}\par
\endgroup

\takeaway[guide]{How to interpret the Danish results}{The lowest error in each group comes from a separate model search in each sample. The change in ranking therefore cannot tell us how two fixed models performed as the pandemic began.}

\clearpage
\subsection{Sources for the international comparisons}\label{app:sources}
\begingroup\small\linespread{1.01}\selectfont\raggedright
In Table~\ref{tab:publishedaccuracy}, MIBA denotes Monthly Index of Business Activity nowcasting and IGAE denotes Mexico's \emph{Indicador Global de la Actividad Económica}. For \citet{bayar} and \citet{juvonen2025}, see the main references.
\setlength{\parskip}{3.5pt}
\par\noindent\hangindent=1.3em Gordon, M. (2024).
  \href{https://assets.dam.westpac.co.nz/is/content/wnzl/dist/all-of-bank/economic-reports/economic-data/Economic-Data_111224-GDP-Nowcast_bulletin.pdf}{{Westpac’s
  GDP tracker for New Zealand}}. Westpac NZ Economics, 11 December.
\par\noindent\hangindent=1.3em Federal Reserve Bank of Atlanta (n.d.).
  \href{https://www.atlantafed.org/research-and-data/data/gdpnow}{{GDPNow}}.
  Accuracy FAQ and tracking record, sample through 2026Q3.
\par\noindent\hangindent=1.3em Higgins, P. (2014).
  \href{https://fraser.stlouisfed.org/title/working-papers-federal-reserve-bank-atlanta-8586/gdpnow-657082/fulltext}{{GDPNow:
  A model for GDP “nowcasting”}}. Federal Reserve Bank of Atlanta, Working
  Paper 2014-7.
\par\noindent\hangindent=1.3em Almuzara, M., Baker, K., O’Keeffe, H. and
  Sbordone, A. (2023).
  \href{https://www.newyorkfed.org/medialibrary/media/research/blog/2023/NYFed-Staff-Nowcast_technical-paper}{{The
  New York Fed Staff Nowcast 2.0}}. Federal Reserve Bank of New York, June.
\par\noindent\hangindent=1.3em Grover, S. P., Kliesen, K. L. and McCracken, M.
  W. (2016). \href{https://doi.org/10.20955/r.2016.277-296}{{A macroeconomic
  news index for constructing nowcasts of U.S. real gross domestic product
  growth}}. Federal Reserve Bank of St. Louis Review, 98(4), 277--296.
\par\noindent\hangindent=1.3em Bustamante, P. (2025).
  \href{https://library.westpaciq.com.au/content/dam/public/westpaciq/secure/economics/documents/aus/2025/11/er20251125westpacnowcast.pdf}{{Westpac
  Nowcast: The upswing accelerates}}. Westpac Economics, Australia, 25
  November.
\par\noindent\hangindent=1.3em Kronenberg, P., Mikosch, H., Neuwirth, S.,
  Bannert, M. and Thöni, S. (2023).
  \href{https://www.research-collection.ethz.ch/server/api/core/bitstreams/fe26bc12-c781-48a9-82b8-417d1b3dba9f/content}{{The
  Nowcasting Lab: Live out-of-sample forecasting and model testing}}. KOF Swiss
  Economic Institute, ETH Zurich, 9 February.
\par\noindent\hangindent=1.3em Cuevas, Á., Pérez-Quirós, G. and Quilis, E.
  M. (2015).
  \href{https://www.airef.es/wp-content/uploads/2017/09/DT_MIPred_final-1.pdf}{{Integrated
  model of short-term forecasting of the Spanish economy (MIPred model)}}.
  AIReF, Working Paper DT/2015/4.
\par\noindent\hangindent=1.3em Kara, A. (2018).
  \href{https://www.aiece.org/files/jkm-theme/downloads/Reports\%20and\%20Presentations/2018_2Autumn/NIESR\%20GDP\%20Tracker_Kara.pdf}{{NIESR
  GDP Tracker}}. National Institute of Economic and Social Research,
  presentation, 16 November.
\par\noindent\hangindent=1.3em André, J. and Bessec, M. (2024).
  \href{https://www.banque-france.fr/system/files/2024-12/WP975_0.pdf}{{A
  mixed-frequency factor model for nowcasting French GDP}}. Banque de France,
  Working Paper 975.
\par\noindent\hangindent=1.3em Schmith, A. M. B. and Grenestam, E. (2021).
  \href{https://www.nationalbanken.dk/media/ldcif2l0/economic-memo-nr-3-2021.pdf}{{A
  factor model approach to nowcasting Danish GDP}}. Danmarks Nationalbank,
  Economic Memo 3.
\par\noindent\hangindent=1.3em Urasawa, S. (2026).
  \href{https://www.tkfd.or.jp/research/detail.php?id=5006}{{Real-time
  simulation of GDP using a nowcasting model}}. Tokyo Foundation, 21 July,
  Japanese, translated title.
\par\noindent\hangindent=1.3em Vassallo, R. (2026).
  \href{https://renatovassallo.github.io/pdf/nowforecasting_methodology.pdf}{{Real-time
  nowcasts, forecasts, conditional projections and the output gap for Peru}}.
  NowForecasting methodology note, 8 December.
\par\noindent\hangindent=1.3em Eraslan, S., Fabbri, A. and Saiz, L. (2025).
  \href{https://www.ecb.europa.eu/press/economic-bulletin/articles/2026/html/ecb.ebart202508_02~93ecd7cbc0.en.html}{{Short-term
  forecasting of euro area economic activity in an uncertain world}}. ECB
  Economic Bulletin, issue 8/2025.
\par\noindent\hangindent=1.3em Moreira, A. (2025).
  \href{https://www.bankofengland.co.uk/-/media/boe/files/macro-technical-paper/2025/nowcasting-gdp-at-the-bank-of-england-a-staggered-combination-midas-approach.pdf}{{Nowcasting
  GDP at the Bank of England: A staggered-combination MIDAS approach}}. Bank of
  England, Macro Technical Paper 2.
\par\noindent\hangindent=1.3em Bowe, F., Friis, I. N., Loneland, A., Njølstad,
  E. S., Meyer, S. S., Paulsen, K. S. and Robstad, Ø. (2023).
  \href{https://www.norges-bank.no/aktuelt/publikasjoner/Staff-Memo/20232/sm-7-2023-smart/}{{A
  SMARTer way to forecast}}. Norges Bank, Staff Memo 7/2023.
\par\noindent\hangindent=1.3em FGV IBRE (2015).
  \href{https://portalibre.fgv.br/sites/default/files/2020-03/metodologia-preliminar-monitor-do-pib-fgv-novembro-de-2015_0.pdf}{{Monitor
  do PIB-FGV. Metodologia do indicador (versão preliminar)}}. November.
\par\noindent\hangindent=1.3em Corona, F., González-Farías, G. and
  López-Pérez, J. (2022).
  \href{https://doi.org/10.2478/jos-2022-0033}{{Timely estimates of the monthly
  Mexican economic activity}}. Journal of Official Statistics, 38(3), 733--765.
\par\noindent\hangindent=1.3em Bentsen, K. N. and Gorea, D. (2021).
  \href{https://www.nationalbanken.dk/media/avtcprkc/dn-wp177.pdf}{{Nowcasting
  and forecasting economic activity in Denmark using payment system data}}.
  Danmarks Nationalbank, Working Paper 177.
\par\noindent\hangindent=1.3em Gonçalves, R. N. C. (2022).
  \href{https://www.bcb.gov.br/pec/wps/ingl/wps564.pdf}{{Nowcasting Brazilian
  GDP with electronic payments data}}. Banco Central do Brasil, Working Paper
  564, August.
\par\noindent\hangindent=1.3em Inter-American Development Bank (2026).
  \href{https://www.iadb.org/en/blog/economic-analysis/how-can-latin-america-and-caribbean-take-pulse-their-economies-real-time}{{How
  can Latin America and the Caribbean take the pulse of their economies in real
  time?}}\space Economic Analysis, 7 December.
\par\endgroup
\clearpage
\appendsection{The ANZ Truckometer experiment}\label{app:truck}
\begingroup

\subsection{Adding traffic to the full proposed model}
\noindent Could recent changes in freight traffic help predict production after accounting for payments? We added one predictor to the proposed \GDPSecond{}, using growth in the ANZ Heavy Traffic Index as the primary test, and compared both forecasts at the same quarter ends. We chose this comparison after observing all 14 GDP outcomes but before calculating forecast errors for the traffic models. The institutional rankings retain the original \GDPSecond{} forecasts.

\topic{Constructing the signal}
Let $H_m$ denote the seasonally adjusted heavy traffic index for the latest month $m$ in the most recent eligible \href{https://www.anz.co.nz/about-us/economic-markets-research/truckometer/}{ANZ Truckometer report}. We took all six levels from that issue and calculated
\[
 h_m=100\log\!\left(\frac{H_m+H_{m-1}+H_{m-2}}{H_{m-3}+H_{m-4}+H_{m-5}}\right).
\]
For 2024Q3 we used the September issue to compare June--August with March--May. For light traffic we ended the same calculation six months earlier, consistent with its suggested lead (Section~\ref{sec:trafficlogic}). The annual alternative used ANZ's published year-on-year change in the three-month heavy traffic average.

\topic{Holding the forecasting procedure fixed}
We reproduced all 392 baseline estimates for the final 28 mornings of each quarter. Each variant kept the original spending filter and trade confirmation rule. We refitted weighted ridge with the extra inputs, recomputed the correction from its last four released quarterly errors and applied the same seven-day rule (Sections~\ref{sec:fit}--\ref{sec:rule}). The earlier regression alone gave 0.474 pp without traffic and 0.472 pp with NZTA (Table~\ref{tab:effects}). Table~\ref{tab:truckmodels} compares the completed forecasts.

{\tighttable
\exhibit{truckmodels}{Traffic added to \GDPSecond{} at 14 quarter ends, 2023Q2--2026Q3}{lrrrrrrrr}{Additional input & MAE & RMSE & Bias & Gain & 95\% interval & Wins & Hits & False}{Errors, bias (forecast less first release) and MAE gain over the baseline are in percentage points. The interval is for the gain, computed from unrounded paired errors using Appendix~\ref{app:uncertainty}. Wins count smaller absolute errors. Hits and false alarms count negative forecasts in five contractions and nine expansions, respectively. Bold identifies the primary comparison. For NZTA we used revised site data with an assumed 45-day lag.}{%
None (baseline) & 0.440 & 0.547 & $-0.086$ & --- & --- & --- & 2 & 1\\
\addlinespace[3pt]
NZTA annual growth & 0.434 & 0.539 & $-0.088$ & $+0.005$ & \band{-0.003}{+0.015} & 6 & 3 & 1\\
ANZ heavy, annual & 0.411 & 0.507 & $-0.079$ & $+0.029$ & \band{+0.006}{+0.055} & 12 & 2 & 1\\
ANZ light, lagged & 0.434 & 0.541 & $-0.075$ & $+0.006$ & \band{-0.005}{+0.024} & 6 & 2 & 1\\
\textbf{ANZ heavy} & 0.288 & 0.443 & $-0.065$ & $+0.152$ & \band{+0.046}{+0.276} & 11 & 3 & 1\\
ANZ heavy and light & 0.280 & 0.439 & $-0.050$ & $+0.160$ & \band{+0.048}{+0.282} & 11 & 3 & 1\\
\addlinespace[3pt]
NZTA and ANZ heavy & 0.289 & 0.439 & $-0.067$ & $+0.151$ & \band{+0.048}{+0.272} & 11 & 3 & 1\\
NZTA and both ANZ indices & 0.281 & 0.435 & $-0.051$ & $+0.158$ & \band{+0.048}{+0.278} & 10 & 3 & 1\\
}}

\noindent Annual growth in the heavy index helped in 12 quarters but saved only 0.029 pp on average. Adding light traffic to the three-month heavy measure lowered MAE a further 0.008 pp overall but raised it by 0.002 pp in the last five quarters, while NZTA counts added little beyond ANZ heavy traffic. \par The 95\% interval for the primary gain is $[+0.046,+0.276]$ pp. The interval treats the forecasts as fixed and omits uncertainty from model selection, refitting and data reconstruction.

\clearpage
\subsection{Which quarters accounted for the improvement?}
\noindent Adding heavy traffic reduced MAE by 0.152 pp (34.5\%), a gain that survived every single-quarter deletion across all 14 quarters, with a minimum of 0.117 pp. On the 13 dates with a matching historical \GDPFirst{} forecast, MAE fell from 0.465 to 0.297 pp. Both experimental forecasts were available for 2025Q4, which lacked a matching historical quarter-end forecast.

\definecolor{truckplus}{HTML}{00766E}
\definecolor{truckminus}{HTML}{AD442A}
\newcommand{\truckzero}{\textcolor{secondary}{\rule[-4pt]{.4pt}{14pt}}}
\newcommand{\truckgain}[1]{\makebox[34pt][r]{}\truckzero\makebox[80pt][l]{\textcolor{truckplus}{\rule[.7pt]{#1pt}{5pt}}}}
\newcommand{\truckloss}[1]{\makebox[34pt][r]{\textcolor{truckminus}{\rule[.7pt]{#1pt}{5pt}}}\truckzero\makebox[80pt][l]{}}
\exhibit{truckquarters}{First-release growth and quarter-end forecasts with and without ANZ heavy traffic}{lrrrrl}{Quarter & GDP (\%) & \GDPSecond{} (\%) & With heavy (\%) & Gain (pp) & \makebox[34pt][r]{Worse\enspace}\makebox[80pt][l]{\enspace Better}}{Gain equals the absolute error of \GDPSecond{} less that of the model with heavy traffic, before rounding. Bars share a zero line and a common scale. Positive values favour the addition. Each quarter had equal weight.}{%
\multicolumn{6}{@{}l}{\itshape First nine quarters}\\
2023Q2 & $+0.900$ & $+0.286$ & $+0.602$ & $+0.315$ & \truckgain{40.341}\\
2023Q3 & $-0.300$ & $+0.096$ & $+0.086$ & $+0.010$ & \truckgain{1.241}\\
2023Q4 & $-0.100$ & $+0.012$ & $-0.045$ & $+0.057$ & \truckgain{7.263}\\
2024Q1 & $+0.200$ & $+0.015$ & $+0.102$ & $+0.088$ & \truckgain{11.225}\\
2024Q2 & $-0.200$ & $-0.151$ & $-0.077$ & $-0.074$ & \truckloss{9.443}\\
2024Q3 & $-1.000$ & $-0.370$ & $-0.972$ & $+0.603$ & \truckgain{77.123}\\
2024Q4 & $+0.700$ & $+0.078$ & $+0.422$ & $+0.343$ & \truckgain{43.950}\\
2025Q1 & $+0.800$ & $-0.128$ & $+0.385$ & $+0.513$ & \truckgain{65.711}\\
2025Q2 & $-0.900$ & $+0.087$ & $+0.035$ & $+0.052$ & \truckgain{6.638}\\
\addlinespace[2pt]\midrule
\multicolumn{6}{@{}l}{\itshape Last five quarters}\\
2025Q3 & $+1.100$ & $+0.192$ & $-0.048$ & $-0.240$ & \truckloss{30.689}\\
2025Q4 & $+0.200$ & $+0.091$ & $+0.026$ & $-0.065$ & \truckloss{8.376}\\
2026Q1 & $+0.800$ & $+0.486$ & $+0.771$ & $+0.286$ & \truckgain{36.547}\\
2026Q2 & $+0.200$ & $+0.345$ & $+0.233$ & $+0.112$ & \truckgain{14.335}\\
2026Q3 & $+0.300$ & $+0.456$ & $+0.271$ & $+0.127$ & \truckgain{16.202}\\
}

\noindent The first nine quarters accounted for 89.7\% of the total reduction in absolute error, with MAE falling from 0.503 to 0.291 pp and RMSE from 0.597 to 0.393 pp. Heavy traffic helped in eight quarters, particularly during the 2024Q3 contraction and the subsequent rebound. It identified three of five contractions, one more than \GDPSecond{} (with 2023Q4 supplying the extra correct call), although both forecasts missed the decline in 2025Q2.

By contrast, the last five quarters were all expansions, over which MAE fell from 0.326 to 0.283 pp while RMSE rose from 0.443 to 0.520 pp. In 2025Q3 the traffic model signalled a slight contraction ($-0.048\%$) when the first release showed growth of 1.1\%. Omitting 2026Q1 reversed the MAE comparison, leaving the traffic model 0.017 pp worse.

\topic{Decision rule}
The experiment required a reduction of at least 0.050 pp in MAE in each period, no increase in RMSE, no loss of contraction detection and a positive gain after any single deletion. The later period failed the MAE, RMSE and deletion criteria. With no contractions in this period we cannot assess whether the extra signal would still help detect a downturn.

\clearpage
\subsection{How did the choice of reference month affect accuracy?}
\noindent At each quarter end, ANZ covered the second month of the quarter, whereas the assumed NZTA lag left only the first. Because a publication delay changes when the report becomes usable while moving the calculation back a month changes the observations it contains, we tested these changes separately (Table~\ref{tab:truckchecks}).

\topic{Reconstructing availability}
The archive covered all 14 quarter ends and contained 73 dated issues, including 56 reports and 17 tables from earlier issues. Reports became eligible the calendar day after publication and expired 75 days after the latest reference month ended. We used publication dates because actual receipt times were unknown. For the four gaps in training (2019Q2, 2019Q3, 2021Q1 and 2022Q4) we used the weighted training mean and a missing-value flag, without filling gaps from later issues. Each predictor required four or more observed training values, at least two distinct.

\exhibit{truckchecks}{Release timing and historical coverage in the traffic experiment}{lrrrrrrr}{& \multicolumn{3}{c}{MAE (pp)} & \multicolumn{4}{c}{All 14 quarters}\\\cmidrule(lr){2-4}\cmidrule(l){5-8}Traffic input & All & First 9 & Last 5 & RMSE & Wins & Hits & False}{RMSE is in percentage points. Wins, hits and false alarms follow Table~\ref{tab:truckmodels}. Seven extra days and the restriction to issues from 2022 were planned checks. The older reference month, exclusion of 2020--21 issues and 15-day NZTA lag were follow-up checks. Both NZTA lags were hypothetical. All 14 NZTA versions used with the 45-day lag postdated the forecast cutoffs.}{%
No traffic & 0.440 & 0.503 & 0.326 & 0.547 & --- & 2 & 1\\
\textbf{ANZ heavy} & 0.288 & 0.291 & 0.283 & 0.443 & 11 & 3 & 1\\
\addlinespace[3pt]
ANZ heavy, seven extra days & 0.306 & 0.320 & 0.281 & 0.457 & 11 & 2 & 1\\
ANZ heavy, issues from 2022 & 0.300 & 0.307 & 0.287 & 0.447 & 11 & 3 & 1\\
\addlinespace[3pt]
ANZ heavy, one month earlier & 0.426 & 0.477 & 0.335 & 0.527 & 6 & 2 & 2\\
ANZ heavy, omit 2020--21 issues & 0.347 & 0.377 & 0.293 & 0.473 & 11 & 3 & 0\\
\addlinespace[3pt]
NZTA, 45-day lag & 0.434 & 0.494 & 0.328 & 0.539 & 6 & 3 & 1\\
NZTA, 15-day lag & 0.409 & 0.466 & 0.307 & 0.546 & 10 & 4 & 3\\
NZTA, 15-day lag and ANZ heavy & 0.304 & 0.298 & 0.317 & 0.447 & 10 & 4 & 1\\
}

\noindent Delaying ANZ by another week left most of the gain intact. Moving both three-month windows back one month within each issue aligned the comparison with the latest eligible NZTA month on all 14 dates, removing 91\% of the MAE gain. Shortening the assumed NZTA lag to 15 days matched ANZ's newer month in 13 quarters, but it also produced three false contraction signals.

\subsection{Revisions within the quarter}
\noindent On the 14 mornings when the model first used a new ANZ report, the mean absolute daily change rose from 0.004 to 0.138 pp, compared with rises from 0.007 to 0.008 pp on 350 other mornings without a GDP release and from 0.115 to 0.122 pp on the 14 mornings following GDP releases.

Across the 28 mornings per quarter, mean absolute error fell from 0.456 to 0.378 pp overall but rose from 0.381 to 0.400 pp in the last five quarters. Because repeated forecasts of one outcome provide no additional independent quarters, a prospective test should record both quarter-end accuracy and the size of revisions when the index arrives.
\par\endgroup
\clearpage

\begin{thebibliography}{99}
\bibitem[Abiry et~al.(2026)]{abiry2026}
Abiry, R., Hurley, J., Labonne, P., Latto, D., Li, H., Moreira, A., Oyegoke, J.
  and Singh, S. (2026).
  \href{https://www.bankofengland.co.uk/macro-technical-paper/2026/learning-from-forecast-errors-the-banks-enhanced-approach-to-forecast-evaluation}{{Learning
  from forecast errors: the Bank's enhanced approach to forecast evaluation}}.
  Bank of England Macro Technical Paper No.~6.
\bibitem[Akepanidtaworn and Akepanidtaworn(2025)]{akepan}
Akepanidtaworn, K. and Akepanidtaworn, K. (2025).
  \href{https://doi.org/10.5089/9798229033626.001}{{GDP nowcasting performance
  of traditional econometric models vs machine-learning algorithms: Simulation
  and case studies}}. IMF Working Paper 25/252.
\bibitem[Aladangady et~al.(2026)]{cards}
Aladangady, A., Duque Gabriel, R. and Wix, C. (2026).
  \href{https://doi.org/10.17016/FEDS.2026.071}{{Measuring consumption with
  credit card data: Benchmarking and beyond}}. Federal Reserve Board, FEDS
  2026-071.
\bibitem[Andersen et~al.(2022)]{weekday}
Andersen, A.~L., Hansen, E.~T., Johannesen, N. and Sheridan, A. (2022).
  \href{https://doi.org/10.1111/sjoe.12512}{{Consumer responses to the COVID-19
  crisis: Evidence from bank account transaction data}}. \emph{Scandinavian
  Journal of Economics}, 124, 905--929.
\bibitem[ANZ Research(2019)]{truck2019}
ANZ Research (2019).
  \href{https://www.anz.co.nz/content/dam/anzconz/documents/economics-and-market-research/2019/ANZ-Truckometer-20191112.pdf\#page=2}{{Hanging
  in there}}. \emph{ANZ NZ Truckometer}, 12 November. ANZ Bank New Zealand.
\bibitem[ANZ Research(2024)]{truckometer}
ANZ Research (2024).
  \href{https://www.anz.co.nz/content/dam/anzconz/documents/economics-and-market-research/2024/ANZ-Truckometer-20240514.pdf}{{Mixed
  messages}}. \emph{ANZ NZ Truckometer}, 14 May. ANZ Bank New Zealand.
\bibitem[ANZ Research(2025)]{truckweights}
ANZ Research (2025).
  \href{https://www.anz.co.nz/content/dam/anzconz/documents/economics-and-market-research/2025/ANZ-Truckometer-20250212.pdf}{{A
  busier January for truckies}}. \emph{ANZ NZ Truckometer}, 12 February. ANZ
  Bank New Zealand.
\bibitem[Arro-Cannarsa and Scheufele(2024)]{swiss}
Arro-Cannarsa, M. and Scheufele, R. (2024).
  \href{https://www.snb.ch/en/publications/research/working-papers/2024/working_paper_2024_06}{{Nowcasting
  GDP: What are the gains from machine learning algorithms?}}\space Swiss
  National Bank Working Paper 2024-06.
\bibitem[Askitas and Zimmermann(2011)]{toll}
Askitas, N. and Zimmermann, K. F. (2011).
  \href{https://docs.iza.org/dp5522.pdf}{{Nowcasting business cycles using toll
  data}}. IZA Discussion Paper 5522.
\bibitem[Babii et~al.(2022)]{babii}
Babii, A., Ghysels, E. and Striaukas, J. (2022).
  \href{https://doi.org/10.1080/07350015.2021.1899933}{{Machine learning time
  series regressions with an application to nowcasting}}. \emph{Journal of
  Business \& Economic Statistics}, 40(3), 1094--1106.
\bibitem[Ba\'nbura et~al.(2013)]{flow}
Ba\'nbura, M., Giannone, D., Modugno, M. and Reichlin, L. (2013).
  \href{https://www.ecb.europa.eu/pub/pdf/scpwps/ecbwp1564.pdf}{{Now-casting
  and the real-time data flow}}. ECB Working Paper 1564.
\bibitem[Ba\'nbura and Saiz(2020)]{news}
Ba\'nbura, M. and Saiz, L. (2020).
  \href{https://www.ecb.europa.eu/press/economic-bulletin/articles/2020/html/ecb.ebart202002_02~47da9ba4f7.en.html}{{Short-term
  forecasting of euro area economic activity at the ECB}}. \emph{ECB Economic
  Bulletin}, Issue 2.
\bibitem[Bayarmagnai(2025)]{bayar}
Bayarmagnai, G. (2025).
  \href{https://www.rbnz.govt.nz/-/media/project/sites/rbnz/files/publications/analytical-notes/2025/an_nowcasting-new-zealand-gdp-using-a-dynamic-factor-model.pdf}{{Nowcasting
  New Zealand GDP using a dynamic factor model}}. Reserve Bank of New Zealand
  Analytical Note AN2025-01.
\bibitem[Bok et~al.(2017)]{bok}
Bok, B., Caratelli, D., Giannone, D., Sbordone, A.~M. and Tambalotti, A.
  (2017).
  \href{https://www.newyorkfed.org/research/staff_reports/sr830}{{Macroeconomic
  nowcasting and forecasting with big data}}. Federal Reserve Bank of New York
  Staff Report 830.
\bibitem[Bordalo et~al.(2020)]{bordalo}
Bordalo, P., Gennaioli, N., Ma, Y. and Shleifer, A. (2020).
  \href{https://doi.org/10.1257/aer.20181219}{{Overreaction in macroeconomic
  expectations}}. \emph{American Economic Review}, 110, 2748--2782.
\bibitem[Bragoli et~al.(2014)]{brazil}
Bragoli, D., Metelli, L. and Modugno, M. (2014).
  \href{https://www.federalreserve.gov/econresdata/feds/2014/files/201494pap.pdf}{{The
  importance of updating: Evidence from a Brazilian nowcasting model}}. Federal
  Reserve Board, FEDS 2014-94.
\bibitem[Cascaldi-Garcia et~al.(2024)]{calendar}
Cascaldi-Garcia, D., Ferreira, T. R. T., Giannone, D. and Modugno, M. (2024).
  \href{https://doi.org/10.1016/j.ijforecast.2023.04.005}{{Back to the present:
  Learning about the euro area through a now-casting model}}.
  \emph{International Journal of Forecasting}, 40, 661--686.
\bibitem[Chapman and Desai(2022)]{chapman}
Chapman, J. and Desai, A. (2022).
  \href{https://www.bankofcanada.ca/2022/03/staff-working-paper-2022-10/}{{Macroeconomic
  predictions using payments data and machine learning}}. Bank of Canada Staff
  Working Paper 2022-10.
\bibitem[Chen and Guestrin(2016)]{xgboost}
Chen, T. and Guestrin, C. (2016).
  \href{https://doi.org/10.1145/2939672.2939785}{{XGBoost: A scalable tree
  boosting system}}. \emph{Proceedings of the 22nd ACM SIGKDD International
  Conference on Knowledge Discovery and Data Mining}, 785--794.
\bibitem[Chatfield and Mander(2009)]{chatfield}
Chatfield, M. and Mander, A. (2009).
  \href{https://doi.org/10.1177/1536867X0900900208}{{The Skillings--Mack test
  (Friedman test when there are missing data)}}. \emph{Stata Journal}, 9(2),
  299--305.
\bibitem[Clark and McCracken(2007)]{clark}
Clark, T.~E. and McCracken, M.~W. (2007).
  \href{https://www.federalreserve.gov/PUBS/FEDS/2007/200741/200741pap.pdf}{{Forecasting
  with small macroeconomic VARs in the presence of instabilities}}. Federal
  Reserve Board, FEDS 2007-41.
\bibitem[Clements and Hendry(1996)]{hendry}
Clements, M.~P. and Hendry, D.~F. (1996).
  \href{https://ideas.repec.org/a/jae/japmet/v11y1996i5p475-94.html}{{Intercept
  corrections and structural change}}. \emph{Journal of Applied Econometrics},
  11, 475--494.
\bibitem[Conway(2025)]{conway}
Conway, P. (2025).
  \href{https://www.rbnz.govt.nz/-/media/project/sites/rbnz/files/publications/speeches/2025/paul-conway-speech-forecasting-at-the-rbnz-april-2025.pdf}{{Forecasting
  at the RBNZ. Charting the path forward}}. Reserve Bank of New Zealand, 15
  April.
\bibitem[D'Agostino and Schnatz(2012)]{spf}
D'Agostino, A. and Schnatz, B. (2012).
  \href{https://www.ecb.europa.eu/pub/pdf/scpwps/ecbwp1455.pdf}{{Survey-based
  nowcasting of US growth: A real-time forecast comparison over more than 40
  years}}. ECB Working Paper 1455.
\bibitem[Degiannakis and Krompas(2026)]{degiannakis2026}
Degiannakis, S. and Krompas, I. (2026).
  \href{https://doi.org/10.52903/wp2026374}{{A survey of macroeconomic
  nowcasting applications}}. Bank of Greece Working Paper 374.
\bibitem[Durbin and Koopman(2012)]{durbin}
Durbin, J. and Koopman, S.~J. (2012).
  \href{https://doi.org/10.1093/acprof:oso/9780199641178.003.0002}{{Time series
  analysis by state space methods}}, 2nd ed., Ch.~2. Oxford University Press.
\bibitem[Fan(2019)]{fan}
Fan, J. (2019). \href{https://hdl.handle.net/10179/15628}{{Real-time GDP
  nowcasting in New Zealand: An ensemble machine learning approach}}. MPhil
  thesis, Massey University.
\bibitem[Federal Reserve Bank of New York(2023)]{nyreturn}
Federal Reserve Bank of New York (2023).
  \href{https://www.newyorkfed.org/newsevents/news/research/2023/20230908}{{New
  York Fed relaunches Staff Nowcast}}. 8 September.
\bibitem[Foroni et~al.(2015)]{midas}
Foroni, C., Marcellino, M. and Schumacher, C. (2015).
  \href{https://doi.org/10.1111/rssa.12043}{{Unrestricted mixed data sampling
  (MIDAS): MIDAS regressions with unrestricted lag polynomials}}. \emph{Journal
  of the Royal Statistical Society, Series A}, 178, 57--82.
\bibitem[Fosten and Gutknecht(2020)]{mono}
Fosten, J. and Gutknecht, D. (2020).
  \href{https://doi.org/10.1080/07350015.2018.1458623}{{Testing nowcast
  monotonicity with estimated factors}}. \emph{Journal of Business \& Economic
  Statistics}, 38, 107--123.
\bibitem[Galbraith and Tkacz(2018)]{payments}
Galbraith, J. W. and Tkacz, G. (2018).
  \href{https://doi.org/10.1016/j.ijforecast.2016.10.002}{{Nowcasting with
  payments system data}}. \emph{International Journal of Forecasting}, 34(2),
  366--376.
\bibitem[Giannone et~al.(2008)]{grs}
Giannone, D., Reichlin, L. and Small, D. (2008).
  \href{https://doi.org/10.1016/j.jmoneco.2008.05.010}{{Nowcasting: The
  real-time informational content of macroeconomic data}}. \emph{Journal of
  Monetary Economics}, 55, 665--676.
\bibitem[Hartigan and Rosewall(2024)]{hartigan}
Hartigan, L. and Rosewall, T. (2024).
  \href{https://www.rba.gov.au/publications/rdp/2024/2024-04/full.html}{{Nowcasting
  quarterly GDP growth during the COVID-19 crisis using a monthly activity
  indicator}}. Reserve Bank of Australia Research Discussion Paper 2024-04.
\bibitem[Higgins(2021)]{atlerrors}
Higgins, P. (2021).
  \href{https://www.atlantafed.org/research-and-data/publications/policy-hub-macroblog/2021/05/06/how-has-gdpnow-performed-during-pandemic}{{How
  has GDPNow performed during the pandemic?}}\space Federal Reserve Bank of
  Atlanta, \emph{Policy Hub: Macroblog}, 6 May.
\bibitem[Hoerl and Kennard(1970)]{ridge}
Hoerl, A.~E. and Kennard, R.~W. (1970).
  \href{https://doi.org/10.1080/00401706.1970.10488634}{{Ridge regression:
  Biased estimation for nonorthogonal problems}}. \emph{Technometrics}, 12,
  55--67.
\bibitem[Juvonen and Lindblad(2025)]{juvonen2025}
Juvonen, P. and Lindblad, A. (2025).
  \href{https://publications.bof.fi/items/b28e7be9-c03b-470f-baaf-71efb36683ae}{{Nowcasting
  in real time: Large Bayesian vector autoregression in a test}}. Bank of
  Finland Research Discussion Papers 6/2025.
\bibitem[Ke et~al.(2017)]{lightgbm}
Ke, G., Meng, Q., Finley, T., Wang, T., Chen, W., Ma, W., Ye, Q. and Liu, T.-Y.
  (2017).
  \href{https://proceedings.neurips.cc/paper_files/paper/2017/hash/6449f44a102fde848669bdd9eb6b76fa-Abstract.html}{{LightGBM:
  A highly efficient gradient boosting decision tree}}. \emph{Advances in
  Neural Information Processing Systems}, 30.
\bibitem[Koenig et~al.(2003)]{koenig}
Koenig, E. F., Dolmas, S. and Piger, J. (2003).
  \href{https://doi.org/10.1162/003465303322369768}{{The use and abuse of
  real-time data in economic forecasting}}. \emph{Review of Economics and
  Statistics}, 85, 618--628.
\bibitem[Lenza and Primiceri(2022)]{lenza}
Lenza, M. and Primiceri, G.~E. (2022).
  \href{https://doi.org/10.1002/jae.2895}{{How to estimate a vector
  autoregression after March 2020}}. \emph{Journal of Applied Econometrics},
  37, 688--699.
\bibitem[Liebermann(2014)]{liebermann}
Liebermann, J. (2014). \href{https://doi.org/10.1111/obes.12047}{{Real-time
  nowcasting of GDP: A factor model vs. professional forecasters}}.
  \emph{Oxford Bulletin of Economics and Statistics}, 76, 783--811.
\bibitem[Massey University(2018)]{launch}
Massey University (2018).
  \href{https://www.massey.ac.nz/about/news/new-massey-university-portal-tracks-gdp-in-real-time/}{{New
  Massey University portal tracks GDP in real time}}. 10 December.
\bibitem[Massey University(2023)]{tracker}
Massey University (2023).
  \href{https://www.massey.ac.nz/about/news/academics-launch-trailblazing-inflation-tracker/}{{Academics
  launch trailblazing inflation tracker}}. 3 March.
\bibitem[Mincer and Zarnowitz(1969)]{mincer}
Mincer, J. and Zarnowitz, V. (1969).
  \href{https://www.nber.org/books-and-chapters/economic-forecasts-and-expectations-analysis-forecasting-behavior-and-performance/evaluation-economic-forecasts}{{The
  evaluation of economic forecasts}}. In J.~Mincer (ed.), \emph{Economic
  forecasts and expectations: Analysis of forecasting behavior and
  performance}, Ch.~1. NBER.
\bibitem[Modugno et~al.(2016)]{turkey}
Modugno, M., Soybilgen, B. and Yazgan, E. (2016).
  \href{https://www.federalreserve.gov/econresdata/feds/2016/files/2016044pap.pdf}{{Nowcasting
  Turkish GDP and news decomposition}}. Federal Reserve Board, FEDS 2016-044.
\bibitem[Národná banka Slovenska(2020)]{nbs}
Národná banka Slovenska (2020).
  \href{https://nbs.sk/_img/documents/_monthlybulletin/2020/mb0520en.pdf\#page=33}{{Monthly
  Bulletin}}, May, pp.~33--34.
\bibitem[Ollivaud et~al.(2016)]{oecd}
Ollivaud, P., Pionnier, P.-A., Rusticelli, E., Schwellnus, C. and Koh, S.-H.
  (2016). \href{https://doi.org/10.1787/5jlv2jj4mw40-en}{{Forecasting GDP
  during and after the Great Recession: A contest between small-scale bridge
  and large-scale dynamic factor models}}. OECD Economics Department Working
  Papers 1313.
\bibitem[Pendered(2025)]{atlchange}
Pendered, D. (2025).
  \href{https://www.atlantafed.org/research-and-data/2025/07/02/gdpnow-and-the-gold-factor}{{GDPNow:
  The nowcast that drew attention to significant gold imports}}. Federal
  Reserve Bank of Atlanta, 2 July.
\bibitem[Ranchhod(2002)]{ranchhod}
Ranchhod, S. (2002).
  \href{https://www.rbnz.govt.nz/-/media/project/sites/rbnz/files/publications/bulletins/supporting-info/forecast-performance/0133050.pdf}{{GDP
  forecast errors}}. Reserve Bank of New Zealand memorandum, Tables~2.1--2.3.
\bibitem[Reserve Bank of New Zealand(n.d.)]{kiwigdp}
Reserve Bank of New Zealand (n.d.).
  \href{https://www.rbnz.govt.nz/research-and-publications/research/our-research-and-analysis/kiwi-gdp-growth-nowcasts}{{Kiwi-GDP:
  Real GDP growth nowcasts}}. Accessed 18 December 2026.
\bibitem[Richardson et~al.(2018)]{nz18}
Richardson, A., van Florenstein Mulder, T. and Vehbi, T. (2018).
  \href{https://ssrn.com/abstract=3256578}{{Nowcasting New Zealand GDP using
  machine learning algorithms}}. CAMA Working Paper 47/2018.
\bibitem[Richardson et~al.(2021)]{nz21}
Richardson, A., van Florenstein Mulder, T. and Vehbi, T. (2021).
  \href{https://doi.org/10.1016/j.ijforecast.2020.10.005}{{Nowcasting GDP using
  machine-learning algorithms: A real-time assessment}}. \emph{International
  Journal of Forecasting}, 37, 941--948.
\bibitem[Sharma and Kathuria(2025)]{sharma2025}
Sharma, M. and Kathuria, V. (2025).
  \href{https://doi.org/10.1007/s40953-024-00421-x}{{Macroeconomic nowcasting:
  What can central banks learn from a structured literature review?}}\space
  \emph{Journal of Quantitative Economics}, 23, 333--388.
\bibitem[Spelta et~al.(2026)]{ports}
Spelta, A., Pagnottoni, P. and Pecora, N. (2026).
  \href{https://doi.org/10.1093/jrsssa/qnae157}{{Big brothering the economy:
  Nowcasting and forecasting with port satellite images}}. \emph{Journal of the
  Royal Statistical Society, Series A}, 189, 463--496.
\bibitem[Stats NZ(n.d.)]{nzac}
Stats NZ (n.d.).
  \href{https://www.stats.govt.nz/indicators/new-zealand-activity-index/}{{New
  Zealand activity index}}. Indicator definition, sources and monthly series.
  Accessed 19 December 2026.
\bibitem[Stats NZ(2025)]{statsnzdec2024}
Stats NZ (2025). {Gross domestic product: December 2024 quarter}. 20 March.
  \href{https://www.stats.govt.nz/information-releases/gross-domestic-product-december-2024-quarter/}{Official
  release}.
\bibitem[Stats NZ(2026a)]{statsnzjun2026}
Stats NZ (2026a). {Gross domestic product: June 2026 quarter}. 17 September.
  \href{https://www.stats.govt.nz/information-releases/gross-domestic-product-june-2026-quarter/}{Official
  release}.
\bibitem[Stats NZ(2026b)]{statsnzpreview2026}
Stats NZ (2026b). {2026 preview of national accounts improvements and updates}.
  6 November.
  \href{https://www.stats.govt.nz/methods/2026-preview-of-national-accounts-improvements-and-updates/}{Methods
  paper}.
\bibitem[Stats NZ(2026c)]{statsnzsep2026}
Stats NZ (2026c). {Gross domestic product: September 2026 quarter}. 17
  December.
  \href{https://www.stats.govt.nz/information-releases/gross-domestic-product-september-2026-quarter/}{Official
  release}.
\bibitem[Stundziene et~al.(2024)]{stundziene2024}
Stundziene, A., Pilinkiene, V., Bruneckiene, J., Grybauskas, A., Lukauskas, M.
  and Pekarskiene, I. (2024). \href{https://doi.org/10.1111/joes.12579}{{Future
  directions in nowcasting economic activity: A systematic literature review}}.
  \emph{Journal of Economic Surveys}, 38, 1199--1233.
\bibitem[Susnjak and Schumacher(2018)]{gdpl}
Susnjak, T. and Schumacher, C. (2018).
  \href{https://gdp-live.s3-ap-southeast-2.amazonaws.com/GDP_Live_Working_Paper.pdf}{{Nowcasting:
  Towards real-time GDP prediction}}. GDPLive working paper, Knowledge Exchange
  Hub, Massey University.
  \href{https://doi.org/10.33217/keh/gdplive/001/12.2018}{doi:10.33217/keh/gdplive/001/12.2018}.
\bibitem[The Treasury(2020)]{nzactech}
The Treasury (2020).
  \href{https://www.treasury.govt.nz/sites/default/files/2020-06/nzac-tech-note-30jun20.pdf}{{New
  Zealand Activity Index (NZAC): Technical note}}. Wellington, 30 June.
\bibitem[Theodorakopoulos et~al.(2026)]{theodorakopoulos2026}
Theodorakopoulos, L., Theodoropoulou, A., Klavdianos, C., Garmpis, S. and
  Garmpis, A. (2026).
  \href{https://doi.org/10.3389/fdata.2026.1729674}{{Payment and transaction
  big data for economic nowcasting and decision support: A systematic review of
  predictive performance and real-time evaluation}}. \emph{Frontiers in Big
  Data}, 9, 1729674.
\bibitem[Trigg and Leach(1967)]{trigg}
Trigg, D.~W. and Leach, A.~G. (1967).
  \href{https://doi.org/10.1057/jors.1967.5}{{Exponential smoothing with an
  adaptive response rate}}. \emph{Operational Research Quarterly}, 18, 53--59.
\bibitem[Van Ness et~al.(2023)]{missing}
Van Ness, M., Bosschieter, T.~M., Halpin-Gregorio, R. and Udell, M. (2023).
  \href{https://doi.org/10.1145/3580305.3599911}{{The missing indicator method:
  From low to high dimensions}}. \emph{Proceedings of the 29th ACM SIGKDD
  Conference on Knowledge Discovery and Data Mining}.
\end{thebibliography}
\end{document}